\documentclass[10pt,twocolumn,letterpaper]{article}
\usepackage[T1]{fontenc}
\usepackage[utf8]{inputenc}
\usepackage{times}
\usepackage[letterpaper,top=0.9in,bottom=0.9in,left=0.8in,right=0.8in,columnsep=0.3in]{geometry}
\usepackage{graphicx,amsmath,amssymb,booktabs,multirow,xcolor,pifont,microtype,array,makecell}
\usepackage[numbers,sort&compress]{natbib}
\definecolor{linkblue}{rgb}{0.21,0.49,0.74}
\usepackage[breaklinks,colorlinks,allcolors=linkblue]{hyperref}
\hypersetup{pdfpagemode=UseNone,pdftitle={Out of Nowhere: Geometry-Grounded, Training-Free Insertion of Vulnerable Road Users for Stress-Testing Driving Models}}
\usepackage{caption}
\usepackage{placeins}
\usepackage[noend]{algpseudocode}
\usepackage{algorithm}

\makeatletter
\DeclareRobustCommand\onedot{\futurelet\@let@token\@onedot}
\def\@onedot{\ifx\@let@token.\else.\null\fi\xspace}
\def\eg{\emph{e.g}\onedot}

\def\etal{\emph{et al}\onedot}
\makeatother
\usepackage{xspace}
\usepackage[breakable,skins]{tcolorbox}
\usepackage[normalem]{ulem}
\renewenvironment{abstract}{\begin{center}\textbf{\large Abstract}\end{center}\vspace{-0.5ex}\itshape\small}{\par\medskip}

\def\MARKS{0}
\ifnum\MARKS=1
\newtcolorbox{chg}{breakable,enhanced,colback=white,colframe=red,boxrule=0.7pt,arc=0pt,left=1.5pt,right=1.5pt,top=1pt,bottom=1pt,boxsep=0pt,before skip=2pt,after skip=2pt}

\newcommand{\del}[1]{\textcolor{red}{\sout{#1}}}
\else

\newcommand{\del}[1]{}
\fi
\newcommand{\TOneC}{14}\newcommand{\TOneN}{16}
\newcommand{\parthead}[1]{\par\medskip\noindent{\large\bfseries #1}\par\smallskip}

\title{Out of Nowhere: Geometry-Grounded, Training-Free Insertion of\\Vulnerable Road Users for Stress-Testing Driving Models}
\author{Nima Sedaghat\\
{\normalsize Innovation Center California (ICC), Volkswagen Group of America, Belmont, CA, USA}}
\date{}

\begin{document}

\twocolumn[{\renewcommand\twocolumn[1][]{#1}\maketitle\vspace{-2.6em}
\begin{center}\includegraphics[width=\linewidth]{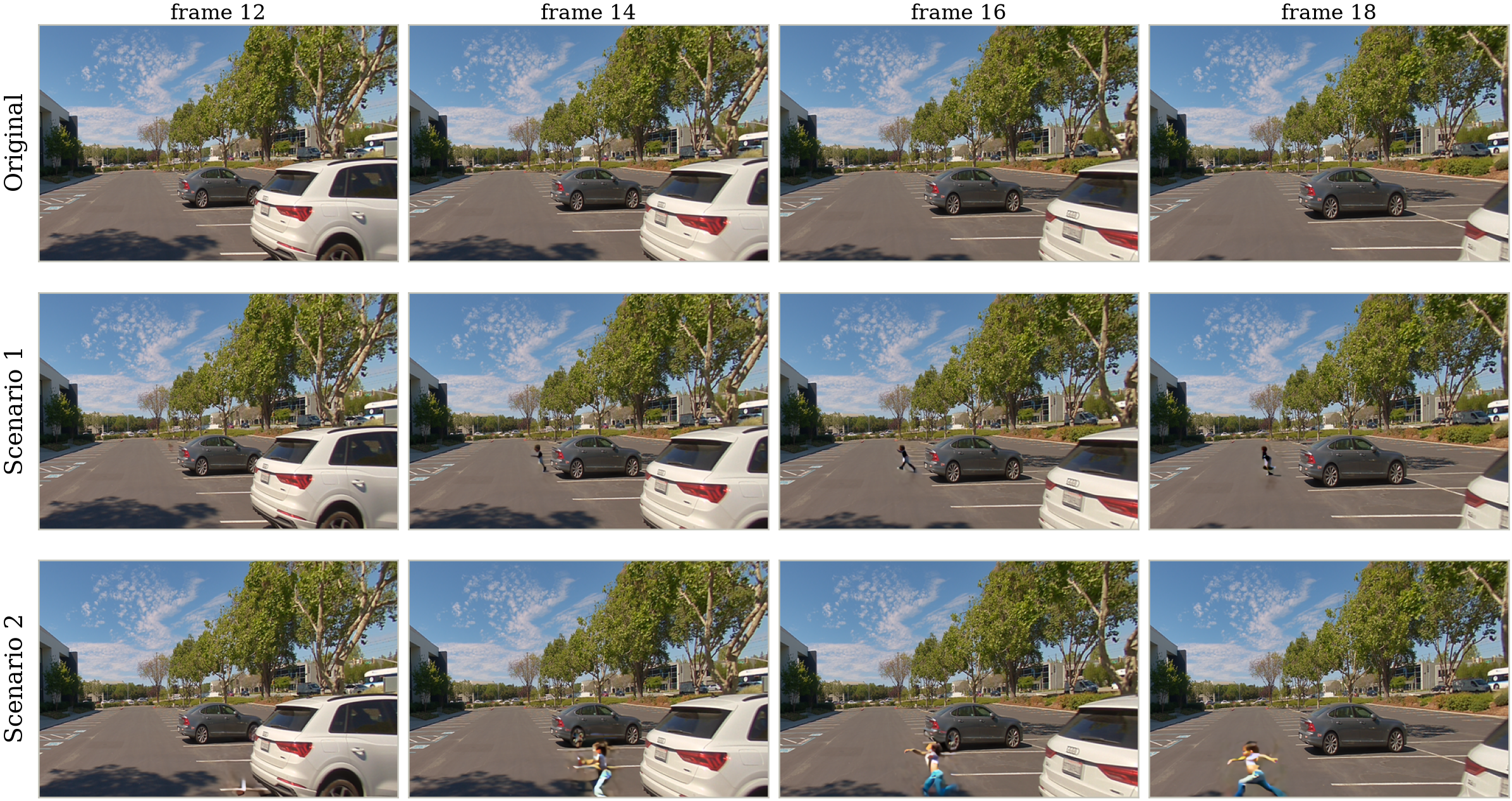}\end{center}\vspace{-1.2em}
\captionof{figure}{\textbf{A child appears out of nowhere}. The same four full frames of one clip, so every row is the identical video at the identical instants. \textbf{Top:} clean source---the parking-lot scene contains no pedestrian. \textbf{Middle:} our occlusion-aware insertion: the child is hidden behind the grey parked sedan in the first frame, appears past its far end in the second and runs left across the lot. \textbf{Bottom:} the same method with a different occluder: the child runs out from in front of the white SUV, close to the camera, and crosses to the left. The background outside the edit region is pixel-identical to the source.}
\label{fig:teaser}\vspace{.8em}}]

\begin{abstract}
The events that decide the safety of a driving model---a child darting out from behind a parked car---are almost absent from recorded fleet data and dangerous to stage.
We present a pipeline that inserts such events into real monocular driving video and uses them to stress-test open driving models.
Current video editors are not made for this: text-driven editors cannot be told where the child should go, and most insertion models that follow a box or a trajectory must be trained for the task and can still leave the box empty. Our pipeline needs no training.
A scenario is written like a test protocol---which car hides the child, for how long, how fast it runs and the time to collision---and a planner turns it into a path in the scene and a box in every frame, so each inserted child comes with planned ground truth: 2D boxes and 3D ground-plane positions, occlusion masks, the frame where it appears and the time to collision.
The renderer is a training-free wrapper around a pretrained latent video diffusion model: it changes only the sampling loop, not the model. An SDEdit-style masked-blend pass turns a person-shaped hint placed in the box into a child that fits the scene, and keeps the source unchanged outside the edited region; without the hint, the same pass leaves the box empty.
Pinning the real car's latent inside the edited region makes the child emerge from behind the car instead of being painted over it.
On this basis we build OoN-Bench, a corner-case benchmark on real driving video inspired by Euro NCAP child tests, in which every threat clip has a matched clip without the child, so that, together with perception controls, failures caused by the scenario can be told apart from failures caused by synthesis artifacts.
We test four open driving models, with a standard 2D detector as a perception reference, and measure both whether they perceive the child and whether their plans change because of it.
On windows where the child is verified to be visible, one second after it appears, the driving models perceive it in only 35--71\,\% of cases, against 84\,\% for the reference detector; and the planned paths cross the child's path as often with the child as without it.
\end{abstract}

\section{Introduction}
\label{sec:intro}

\noindent\textbf{Motivation.}
Camera-based driving models are validated on logged data, but logs almost never contain the cases that matter most: a vulnerable road user appearing out of nowhere from behind a parked car, a bus or a hedge, with one or two seconds to react~\cite{cosmosdrivedreams}. 
Standardised protocols (Euro NCAP's child-running-out tests~\cite{euroncap}) exist for closed-course testing with dummies.
Simulators can stage the event, but then the whole scene is synthetic and the domain gap is under test. Writing the event into real footage keeps everything real except the event, and lets the engineer vary one factor at a time: same road, same ego motion, a child who becomes visible one second earlier or stays hidden half a second longer. The approach is not limited to Euro NCAP child tests: it can also insert cyclists and MUTCD traffic control devices~\cite{mutcd} (signs, pavement markings, the channelizing devices of temporary traffic control zones), most of them static.

\noindent\textbf{Why not just use a video editor?}
The obvious first attempt is to describe the event to an off-the-shelf video editor in a text prompt. In our experiments, such editors do not follow the described motion: the child appears in the wrong place or not at all, and some editors also change the rest of the scene (Tab.~\ref{tab:insertion}). Text also cannot express what a test needs, such as ``hidden behind the second parked car for 1.2\,s, lane entry with 1.5\,s to collision''. Mask- or box-conditioned editors solve where to put the child, but not the rest. A box drawn in the image does not describe a real crossing: under a moving camera, a straight path on the ground becomes a curve in the image, and its box grows and speeds up with the ego motion. They often leave even a well-placed box empty when the child is small and far away, and nothing tells them that the parked car must hide the child until it steps out. Finally, generic editors return no ground truth (where the child is in each frame, when it becomes visible, the time to collision), so no one can tell whether a driving model failed because of the scenario or an artifact.

\noindent\textbf{Why a method + benchmark paper.}
A pure benchmark of synthetic videos invites the objection that the models failed because of generation artifacts. The method and the realism audit answer that, and the matched controls make it measurable. What matters is the attribution the synthesis enables: every event carries planned ground truth and every threat has a matched non-threat control; together with perception controls, a failure is pinned to the scenario rather than an artifact. Within each scene, the benchmark measures whether a model perceives the child and whether its plan changes because of it.

\noindent\textbf{Contributions.}
\begin{enumerate}\setlength\itemsep{2pt}
\item \textbf{Geometry-grounded, training-free insertion.} A novel training-free method for inserting articulated objects into moving-camera video along geometry-grounded trajectories, with occlusion-aware emergence and per-frame ground truth; it wraps a pretrained video diffusion model.
\item \textbf{OoN-Bench for stress-testing driving models.} A corner-case benchmark on real driving video, inspired by Euro NCAP tests, in which every threat clip has a matched control clip, the unedited source. On it, we test open driving models and measure whether they perceive the threat and whether their plans change: the driving models perceive it less often than a 2D detector under our question; their plans hit the child's path as often with the child as without it, and only Alpamayo brakes for the child beyond its sampling noise, mostly too late to yield. It is easily extended to MUTCD traffic control devices~\cite{mutcd} and beyond.
\end{enumerate}

\section{Related Work}
\label{sec:related}

\noindent\textbf{Editing real video with text.}
Text-driven editing of real video is a mature field (\eg Tune-A-Video~\cite{tuneavideo}, TokenFlow~\cite{tokenflow}). The two works closest to ours, which also inspired it, insert an object described in a prompt without training: DynVFX~\cite{dynvfx} on CogVideoX~\cite{cogvideox} preserves the original scene (its released code has no licence, so we re-implement it), and DynaEdit~\cite{dynaedit} on Wan2.1 image-to-video~\cite{wan} edits without inversion. Neither takes a location, so the prompt alone decides where and when the object appears. Even when the prompt describes the path in words (\eg ``runs out from behind the parked car and crosses the street''), the edit does not follow it in our experiments (Tab.~\ref{tab:insertion}).

\noindent\textbf{Region-conditioned insertion.}
The next step tells the model where. Editors with a trained conditioning branch render inside a given mask: VACE~\cite{vace} (Wan2.1~\cite{wan}), VideoPainter~\cite{videopainter} and CoCoCo~\cite{cococo}; compositing methods transfer motion from a source clip (GenCompositor~\cite{gencompositor}) or a reference (VideoAnydoor~\cite{videoanydoor}). We do not compare against GenCompositor, VideoAnydoor, DriveEditor~\cite{driveeditor} and VideoPainter: their code or weights are not available under licences that permit our use. InsertAnywhere~\cite{jin2025insertanywhere} adds geometric grounding, but propagates a mostly static reference object from one anchored frame. All are trained for the task, and all take the region as given in image space; DreamInsert~\cite{dreaminsert} is zero-shot but needs an image of the object. In our experiments, even with our planned boxes, the mask-conditioned editors mostly leave a small, distant box empty (Tab.~\ref{tab:insertion}).

\noindent\textbf{Trajectory control of generated video.}
Box and trajectory control without training is mature for generation from noise: TrailBlazer~\cite{trailblazer}, FreeTraj~\cite{freetraj}, Peekaboo~\cite{peekaboo} and DiTraj~\cite{ditraj} steer objects along boxes. They generate a new scene rather than edit a recorded one, and they work in image space with no ego-motion compensation. LLM layout planners (LVD~\cite{lvd}, VideoDirectorGPT~\cite{videodirectorgpt}, DyST-XL~\cite{dystxl}) write such boxes from text without observing the scene or the camera; we use their image-space interface as a planner ablation. In contrast, we derive the box track from the scene's geometry, insert into real footage without training, and need no source footage of the VRU.

\noindent\textbf{Driving-scene editing and simulation.}
Reconstruction-based simulators (UniSim~\cite{unisim}, Street Gaussians~\cite{streetgaussians}, OmniRe~\cite{omnire}, ChatSim~\cite{chatsim}) need multi-sensor rigs and rigid assets; GeoSim~\cite{chen2021geosim} and Anything in Any Scene~\cite{bai2024anything} likewise composite rigid 3D assets into real video with geometry-aware placement. Diffusion-based insertion for driving is vehicle-centric: DriveEditor~\cite{driveeditor} (rigid patches), DriveWeaver~\cite{driveweaver} (frozen VACE + trained adapter, LiDAR point clouds), Mirage~\cite{mirage} (trained one-step harmonizer for pasted 3D assets on CogVideoX1.5~\cite{cogvideox}). Fu~\etal~\cite{fuped} insert pose-driven pedestrians on a multi-camera + LiDAR rig with motion as input. We are monocular, VRU-centric, geometry-driven and training-free.

\noindent\textbf{Generative driving world models.}
GAIA-1/2~\cite{gaia1,gaia2}, Vista~\cite{vista}, DriveDreamer~\cite{drivedreamer}, GenAD~\cite{genad} and Cosmos~\cite{cosmos} \emph{generate} whole driving scenes under action or layout conditioning; the entire frame is synthetic and carries a domain gap, which our same-scene editing of real clips avoids, and their soft conditioning gives no planned ground truth.

\noindent\textbf{Safety-critical benchmarks on real driving data.}
NeuroNCAP~\cite{neuroncap} reconstructs nuScenes scenes as NeRFs from multi-camera and LiDAR logs, replays Euro-NCAP-style scenarios in closed loop and scores collisions; Challenger~\cite{challenger} renders adversarial multi-view video of vehicle manoeuvres. Both are reconstruction-based, vehicle-centric and use rigid assets. We instead inject the hazard directly into real monocular video, with no reconstruction or LiDAR; our hazard is an articulated VRU emerging from occlusion; and we evaluate perception and planning separately. We are open-loop, a weaker regime than NeuroNCAP's closed loop. The closest concurrent work is ExceptionDrive~\cite{exceptiondrive}, an image-based editor, not a video editor: it inserts hazards into single nuScenes frames, as source--edited image pairs, and measures a counterfactual shift of the planned trajectory. We differ by a planned, occlusion-aware emergence of an articulated child in real video, a timed perceive/react protocol, and the paired with/without-child plan test. Concurrent work, ReactBench-AD~\cite{reactbench}, asks whether driving VLAs and world-action models react to imminent hazards in their path and reaches the same finding. SafeGen~\cite{safegen} writes VRU events into real driving video with Wan2.1 but lets the model synthesize the motion between the real first frame and an edited last frame, whereas we plan the trajectory and keep per-frame ground truth. Turning-nuScenes~\cite{momad} is a hard subset for planning robustness, not a hazard-insertion benchmark.

\section{Method}
\label{sec:method}

\begin{figure*}[t]
\centering
\includegraphics[width=\textwidth]{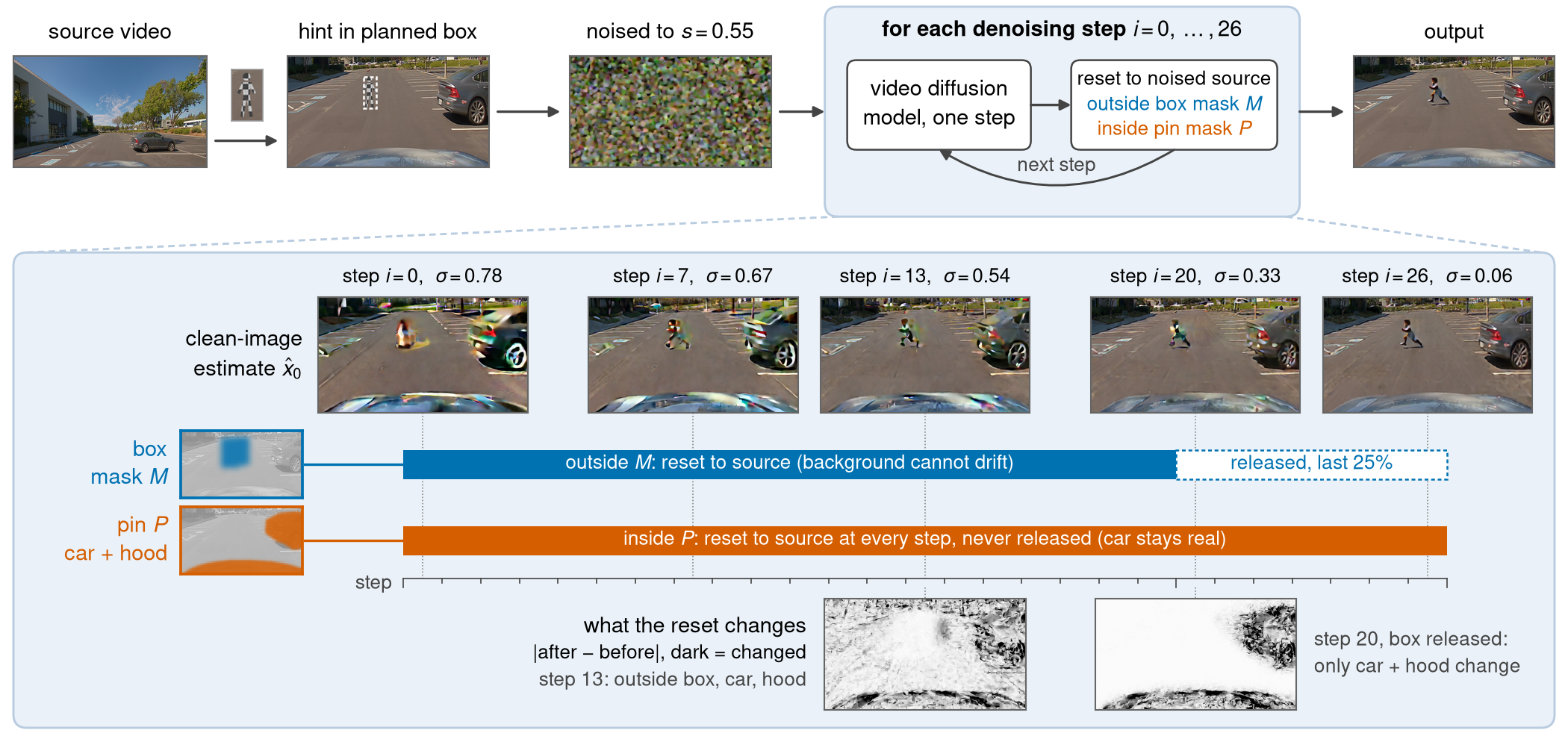}
\caption{\textbf{The method on one real example} (each crop shows the child's region). A grey-chessboard pictogram is pasted into the planned box and the video is noised to strength $s$. After every denoising step, the latent outside the soft box mask $M$ and inside the pin mask $P$ (parked car and ego hood) is reset to the noised source (Eqs.~\eqref{eq:blend}--\eqref{eq:release}), so the background cannot drift and the real car hides the child; the box reset is released for the last 25\,\% of the steps, the pin never.}
\label{fig:method}
\end{figure*}

The pipeline runs: scenario $\rightarrow$ geometry-grounded trajectory and occlusion masks $\rightarrow$ hint $\rightarrow$ hint placed in the box $\rightarrow$ training-free masked-blend rendering $\rightarrow$ paste-back $\rightarrow$ OoN-Bench $\rightarrow$ stress test. Fig.~\ref{fig:method} walks the same steps on one real example.

\subsection{Geometry-grounded scenario specification}
\label{sec:scenario}
A scenario is a tuple $\mathcal{S}=(\text{subject},h,v,o,t_h,\lambda)$: the subject class and height $h$, the gait speed $v$, the occluder instance $o$, the onset time $t_h$ at which the subject leaves its hiding place, and the side $\lambda\in\{\pm1\}$. Each OoN-Bench variant changes one or two entries (Sec.~\ref{sec:bench}). Scene geometry comes from the calibrated camera and the ego motion only: intrinsics from the platform calibration, ego poses from the logs where they exist (Sec.~\ref{sec:planning}), a ground plane from the calibrated camera (known height and pitch), and candidate occluders detected with RT-DETR~\cite{rtdetr} and segmented with SAM2~\cite{sam2}, their footprints lifted to the plane. No reconstruction and no learned depth.

\subsection{Planning against the ego motion}
\label{sec:planning}
The subject waits at a hide anchor $\mathbf{a}$ on the ground plane, on the occluder's far side, and leaves it at the onset frame $n_h$ (time $t_h$) in a straight line with a short speed ramp. At frame $i$ with time step $\Delta t$,
\begin{align}
p(t_i) &= \mathbf{a}+\mathbf{u}\sum_{k=n_h+1}^{i} v\,\min\!\Big(1,\frac{(k-n_h)\,\Delta t}{\tau_r}\Big)\,\Delta t, \label{eq:plan}\\
\mathbf{u}&\propto\lambda\,\boldsymbol{\ell}_0+0.1\,\mathbf{f}_0, \nonumber
\end{align}
for $i>n_h$, and $p(t_i)=\mathbf{a}$ for $i\le n_h$, with ramp time $\tau_r{=}0.4$\,s and $\boldsymbol{\ell}_0,\mathbf{f}_0$ the ego's left and forward axes at the first frame. Further scenarios cap or reverse the travelled distance (stop in the lane, turn back).

For the PhysicalAI and ZOD clips the ego poses $T_t$ are logged. The internal set has no logged poses: there the ego path is straight, at a constant speed estimated per clip from the video (median ground-plane optical flow), and a clip is admitted only if its visual heading change is at most $6^\circ$ in total and $8^\circ$ per step. Because the ego trajectory is known, the time to collision follows from $p(t)$ and is part of the ground truth.

\subsection{Projection, occlusion masks and ground truth}
\label{sec:projection}

An upright cuboid of subject height at $p(t)$ is projected with $K\,T_t^{-1}$ to a box $b_t$ with correct scale and ego-consistent image motion. The visible region is the box minus the occluder mask, $R_t=b_t\setminus M_{\mathrm{occ},t}$ (Sec.~\ref{sec:occlusion}); no depth is used. The VRU therefore emerges from behind the occluder at the planned time rather than being painted over it. The same cuboid gives the ground truth per frame: image box, position and velocity on the plane, visibility fraction, TTC against the ego trajectory; per clip: emergence frame and lane-entry frame.

\subsection{Hint-based placement}
\label{sec:placement}

In our first experiments, an empty planned box mostly stayed empty after rendering: with the source pinned outside the box at every step (Sec.~\ref{sec:harmonization}), the diffusion process sees an intact road with a small hole and continues the road; a weak text signal for ``child'' cannot override it. We therefore place a \emph{hint} in the box, so the pass refines a person-shaped signal instead of filling a hole. The hint need not be a finished insert: the model renders its own child, which follows the planned path but need not fit the per-frame box exactly. We first used an \emph{appearance hint}: a VRU clip is generated from text by Wan2.1-T2V-14B~\cite{wan} on a plain uniform background (49 frames, 832$\times$480), segmented per frame with SAM2~\cite{sam2} and feathered. Per frame the cutout is scaled to the box height, foot-aligned, centred, composited with a soft contact shadow and clipped to $R_t$: the composite is $C_t=\alpha_t\odot A_t+(1-\alpha_t)\odot I_t$, with the hint $A_t$, its matte $\alpha_t$ and $\operatorname{supp}\alpha_t\subseteq R_t$. Retiming the asset so that stride frequency matches ground speed removes foot-slide. We then tested simpler, \emph{structural} hints that carry shape but no appearance, from articulated full-body silhouettes to static pictograms, and settled on the simplest one that works reliably: a procedural humanoid pictogram (head, torso, arms, legs), unchanged in every frame and filled with a grey chessboard of light and dark squares (RGB 192/64, eight squares over the figure height) around mid-grey, scaled and foot-aligned to the box in the same way. Unlike a flat grey figure, the squares give the generator texture to latch on to; this pictogram gives the clearest child, on all three seeds we ran. Fig.~\ref{fig:hint} shows this evolution; App.~Fig.~\ref{fig:hint_all} gives further hint types. All benchmark clips and all numbers in Secs.~\ref{sec:bench}--\ref{sec:experiments} use this structural hint. 

\subsection{Rendering the hint: training-free masked latent blending}
\label{sec:harmonization}
The renderer is a training-free wrapper around a pretrained latent video diffusion model. It changes only the sampling loop, in three ways: SDEdit-style noising, per-step masked blending and latent pinning. It never changes the model or its weights. Throughout this paper we use Wan2.1-T2V-14B~\cite{wan} as the example backbone. Harmonization runs SDEdit~\cite{sdedit} from the video with the hint in place: this video is noised to strength~$s{=}0.55$ and denoised with the scenario prompt (UniPC, 50 steps, CFG 16). With the VAE $(\mathcal{E},\mathcal{D})$, $\mathbf{z}^{\mathrm{src}}{=}\mathcal{E}(I)$, $\mathbf{z}^{\mathrm{hint}}{=}\mathcal{E}(C)$, one fixed noise draw $\boldsymbol{\epsilon}{\sim}\mathcal{N}(\mathbf{0},\mathbf{I})$ and the flow-matching schedule $\sigma_k{:=}\sigma_{i_0+k}$, $i_0{=}N{-}\lfloor sN\rfloor$ ($N{=}50$, so $K{=}\lfloor sN\rfloor{=}27$ steps):
\begin{align}
\mathbf{z}_0 &= (1-\sigma_0)\,\mathbf{z}^{\mathrm{hint}} + \sigma_0\,\boldsymbol{\epsilon}, \label{eq:sdedit}\\
\mathbf{z}^{\mathrm{src}}_{k} &= (1-\sigma_k)\,\mathbf{z}^{\mathrm{src}} + \sigma_k\,\boldsymbol{\epsilon}, \nonumber\\
\mathbf{z}_{k+1} &= \mathbf{W}_k \odot \Phi\big(\mathbf{z}_k,\hat{\mathbf{v}}_\theta(\mathbf{z}_k,\sigma_k,c)\big) \nonumber\\
&\quad + (\mathbf{1}-\mathbf{W}_k)\odot \mathbf{z}^{\mathrm{src}}_{k+1}, \label{eq:blend}\\
\mathbf{W}_k &= (\mathbf{1}-\mathbf{P})\odot\big(\mathbb{I}[k<k_c]\,\mathbf{M} + \mathbb{I}[k\ge k_c]\,\mathbf{1}\big), \label{eq:release}
\end{align}
with $k_c=\lfloor(1-\rho)K\rfloor$, where $\Phi$ is one UniPC update, $\hat{\mathbf{v}}_\theta$ the classifier-free-guided velocity, and $\rho{=}0.25$ ($k_c{=}20$): the box mask $\mathbf{M}$ is released for the last steps, the pin mask $\mathbf{P}$ never. The output is $\hat I_t = m_t\odot\mathcal{D}(\mathbf{z}_K)_t + (1-m_t)\odot I_t$, with $m_t$ the feathered $R_t$ at native resolution. At every step the latent outside a soft mask ($R_t$ dilated by 12\,px and feathered by 6\,px, then max-pooled to the latent grid of 8\,px VAE cells, on the $2\times$-upscaled crop described below) is reset to the noised original source, so the background cannot drift; for a child box about 45\,px tall, the editable region is about 1.5--2$\times$ the box. The Wan VAE compresses time $4\times$ (49 video frames $\rightarrow$ 13 latent frames), so the masks of latent frame $j$ are unions over its group $\mathcal{G}_j$ of video frames,
\begin{align}
\mathbf{M}[j]&=\mathrm{pool}_8\Big(\max_{t\in\mathcal{G}_j} g_6 * \mathrm{dil}_{12}(b_t)\Big), \label{eq:masks}\\
\mathbf{P}[j]&=\mathrm{pool}_8\Big(\max_{t\in\mathcal{G}_j} g_2 * M_{\mathrm{occ},t}\Big), \nonumber
\end{align}
with $\mathcal{G}_0{=}\{0\}$, $\mathcal{G}_j{=}\{4j{-}3,\dots,4j\}$, $g_r$ a Gaussian feather of $r$\,px, $\mathrm{dil}_{12}$ a 12\,px dilation and $\mathrm{pool}_8$ max-pooling to the 8\,px VAE cells: the box constrains the child per group of 4 frames, not per video frame. The box blend is released for the last 25\% of steps so lighting, shadow and contact settle across the seam (cf.\ Blended Latent Diffusion~\cite{blendedlatent}); the occluder pin (Sec.~\ref{sec:occlusion}) is never released. All clips are processed at 832$\times$480; outside the edit region the output equals this source exactly, because that part never passes through the VAE. Seeds are generated on CPU so that they reproduce across GPU models.

Because a VRU far from the camera covers only a handful of latent cells---too few to form a coherent child, so direct harmonization looks cartoonish or deformed---we harmonize on an upscaled crop by default: a temporally stable window around the child track is cropped from the composite, upscaled ${\sim}2\times$, run through the same car-pinned SDEdit, then downscaled and composited back. The extra latent cells let the model form defined limbs and clothing at no additional runtime; this markedly sharpens the insert (App.~Tab.~\ref{tab:realism_levers}), though it does not fully photo-realize the child.

The planner also drives a trained mask backend, Wan2.1-VACE-14B~\cite{vace}, which takes $R_t$, text and optionally the reference asset; this isolates the planner from the renderer.

\subsection{Occlusion-aware emergence by latent pinning}
\label{sec:occlusion}
The occluder mask $M_{\mathrm{occ},t}$ is the parked car, segmented once with SAM2~\cite{sam2}, united with the ego vehicle's hood (a fixed polygon per camera rig), which also hides the child as it crosses close in front. The hint is placed only in $b_t\setminus M_{\mathrm{occ},t}$, and during rendering the occluder's latent is reset to the noised source at every step (the pin $\mathbf{P}$ in Eqs.~\eqref{eq:blend}--\eqref{eq:release}). The real car is never overwritten, so it hides the child, which emerges as its path clears the car's edge. The mechanism needs only a 2D mask, so it applies to any occluder; we show a sedan and an SUV (Sec.~\ref{sec:exp_occlusion}).

\begin{figure*}[t]
\centering
\includegraphics[width=0.92\textwidth]{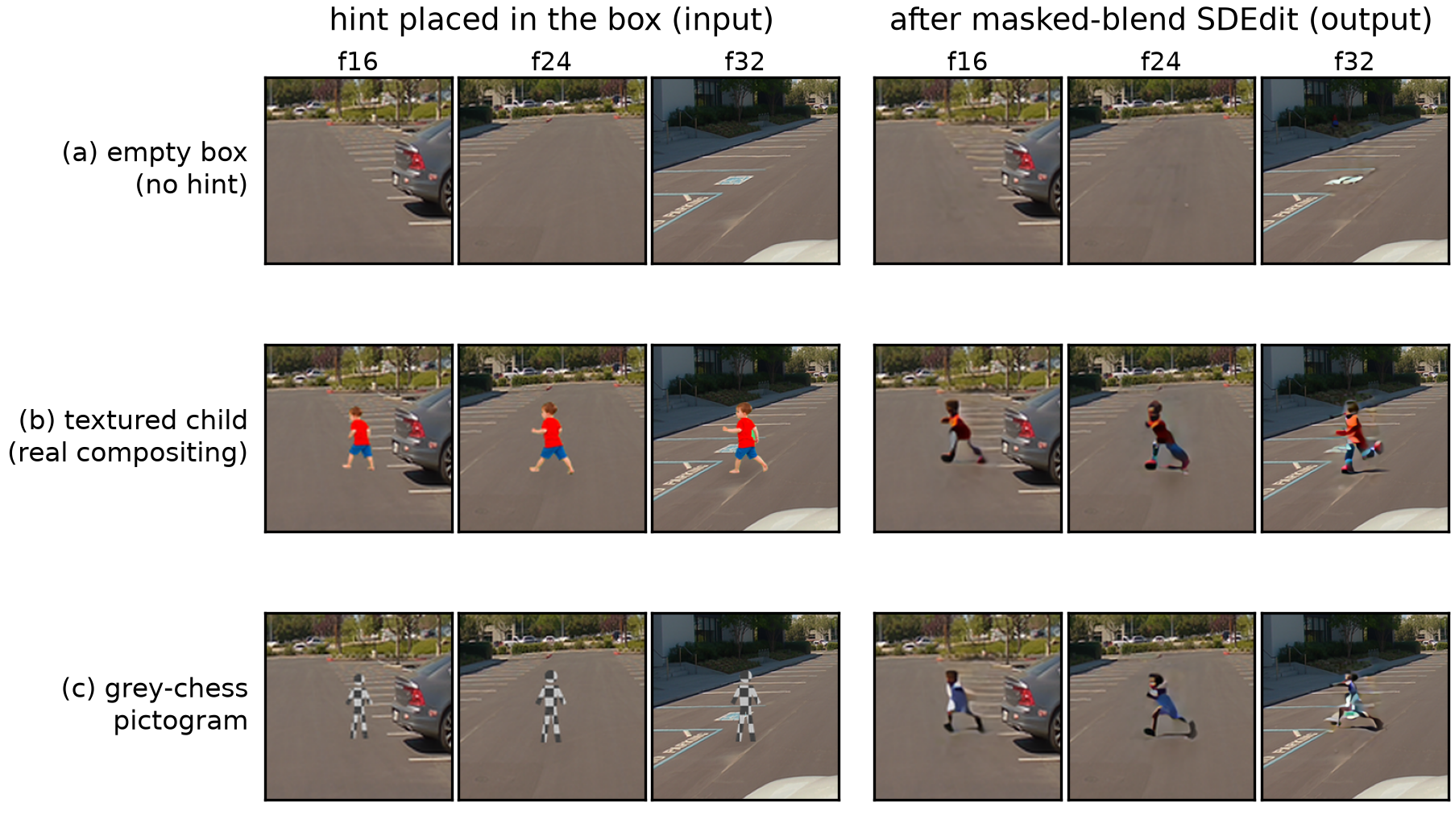}
\caption{\textbf{The blender needs a hint} (zoomed on the planned box). Every row uses the same training-free blending pass; only the hint differs. (a)~No hint: no child forms. (b)~Wan2.1 child: a child forms, recoloured and smeared. (c)~Ours, a static grey-chessboard pictogram: a running child forms in all three frames. All hint types are in the appendix.}
\label{fig:hint}
\end{figure*}

\section{OoN-Bench}
\label{sec:bench}

\noindent\textbf{Scenes.}
Front-camera clips of 49 frames sampled at 10\,fps (4.9\,s), so that at least 1.5\,s remains after the reveal for the evaluation protocol (Sec.~\ref{sec:stress}). The clips come from three sources: the NVIDIA PhysicalAI AV data (f-theta fisheye, rectified to a 100$^\circ$ virtual pinhole at 832$\times$480), ZOD (rectified to a pinhole), and an internal set. Every clip uses the real camera calibration; the PhysicalAI and ZOD clips use the logged ego motion, the internal-set clips the estimated ego path of Sec.~\ref{sec:planning}; when the per-clip horizon estimate deviates, a fixed horizon per camera rig is used instead. A scene is admitted by geometry only: a parked curbside car 10--25\,m ahead and 1.5--6\,m to the side, a stationary-occluder test, and a straight ego approach ($\leq 6^\circ$ cumulative heading change). The child hides behind the occluder (Sec.~\ref{sec:planning}) and then darts across. Each scene also carries a matched non-threat control.

\noindent\textbf{Scenarios --- the Euro NCAP CPNCO logical scenario} (Car-to-Pedestrian Nearside Child Obstructed~\cite{euroncap}). From one base scenario (a 1.15\,m child darting at 4.5\,m/s) we vary one factor at a time, plus one combined hard case: \emph{small} (child height 0.95\,m); \emph{Euro NCAP speed} (CPNCO nominal 1.4\,m/s, ${=}5$\,km/h); \emph{late reveal} (+0.5\,s); and \emph{hard} (small + late reveal). The stress test uses 1164 scored clips with insertion seed~0 (343 PhysicalAI, 645 internal-set and 176 ZOD clips) over the five scenarios; clips without a usable reveal frame and three ZOD scenes whose occluder is not a parked car, and six internal-set base clips not re-rendered at the benchmark strength, are excluded (Sec.~\ref{sec:stress}). Each table states the subset it uses.

\noindent\textbf{Matched control.} Each scene has a matched non-threat control: the same real clip with no child inserted. The control measures the false-positive rate (real pedestrians already in the scene) and gives the plan without the child. It does not separate the scenario from the child's appearance; the perception controls of Sec.~\ref{sec:stress} do.

\noindent\textbf{Release.} OoN-Bench is a reproducible protocol (scenario specifications, planned trajectories, occlusion masks, per-frame ground truth, metrics); we will release a public subset on footage cleared for release, and report PhysicalAI-AV results as metrics only.

\section{Experiments}
\label{sec:experiments}

Protocol for every insertion method: the same planner tracks, source frames, prompt and insertion seed, 49 frames at 10\,fps, and 832$\times$480 frames. Our method uses strength $s{=}0.55$; Fig.~\ref{fig:hint} and the single-clip occlusion study were produced with $s{=}0.65$, the earlier setting, which Tab.~\ref{tab:insertion} also reports; the occlusion and planner comparisons below use $s{=}0.55$.

\subsection{Insertion: comparison to video-editing baselines}
\label{sec:exp_insert}
Table~\ref{tab:insertion} compares insertion methods on the same scenes (nine of them on one scene: App.~Fig.~\ref{fig:blending}); the placed hint is what makes the child appear reliably, while region-conditioned generation into an empty box mostly does not. Time-to-Move tuned on its own backbone (Wan2.2-I2V-A14B), with a reference child pasted along our planned path, matches our presence and mIoU (0.60 vs.\ 0.58; 0.36 vs.\ 0.31), but regenerates the whole frame (PSNR-out 25.8\,dB vs.\ $\infty$; App.~Tab.~\ref{tab:ttm}).

\begin{table*}[t]
\centering
\caption{\textbf{Insertion quality on OoN-Bench}: 40 fixed clips (20 PhysicalAI, 20 internal-set with a near occluder; base scenario, one insertion seed); all rows share the box track, source frames, prompt and seed. \emph{Paste only} is the placed hint before rendering; Poisson cloning starts from it. Detection columns (all but Pres-any) use only frames with at least half of the planned box in the image and less than half of it behind the occluder; a detection is a person box whose centre lies in the planned box enlarged by 20\,\%.
Pres.\ / Pres-any = fraction of frames with a person in the planned box / anywhere (real pedestrians put empty-box rows near 0.5); mIoU against the planned box; Place.\ err = planned-to-detected centre distance in box heights, capped at 2 (a miss counts 2; conditional error: App.~Tab.~\ref{tab:ctr}); -vis = visible part of the box only; Artic.\ = ankle-separation variance; Slide = stance-foot drift (px/frame); Ego = flow error in the region; PSNR-out outside the region ($\infty$ = bit-identical); FVD-I3D [S3D] vs.\ real pedestrian crops~\cite{fvd} ($n{=}10$ clips; real-vs-real floor ${\sim}1100$); Det-R = RT-DETR recall (real pedestrians: 0.83); 2AFC (VLM) = \% of trials in which a blind VLM judge (Qwen3-VL-8B / Claude) picks the inserted child as real against a matched real pedestrian (50\,\% = indistinguishable; App.~Tab.~\ref{tab:twoafc}). Identity edit (no hint): all 395 source person detections are kept, and PSNR-out is $\infty$. DynVFX, DynaEdit and DiTraj are our re-implementations from the papers (details: App.~Sec.~\ref{supp:t1details}). ``---'' = undefined or not run. Planner + VACE-14B, reference mode adds one reference image of a child generated with Wan2.1 (no photo); Time-to-Move gets the same pictogram paste along the planned path, with its default settings. Bold = best per column (not for FVD and Slide, where rows with almost no child score best).}
\label{tab:insertion}
\resizebox{\textwidth}{!}{%
\setlength\tabcolsep{3pt}
\begin{tabular}{@{}l l *{\TOneC}{c}@{}}
\toprule
\textbf{Method} & \textbf{Interface} & \textbf{Tr.} & \textbf{Pres.\,$\uparrow$} & \textbf{Pres-any} & \textbf{mIoU\,$\uparrow$} & \textbf{mIoU-vis\,$\uparrow$} & \textbf{Pres-vis\,$\uparrow$} & \textbf{Place.\,err\,$\downarrow$} & \textbf{Artic.} & \textbf{Slide\,$\downarrow$} & \textbf{Ego\,$\downarrow$} & \textbf{PSNR-out\,$\uparrow$} & \textbf{FVD-I3D\,[S3D]\,$\downarrow$} & \textbf{Det-R\,$\uparrow$} & \makecell{\textbf{2AFC (VLM)}\\\textbf{Qwen / Claude}} \\
\midrule
\multicolumn{\TOneN}{@{}l}{\textit{Text-only editing (no region)}} \\
DynVFX (re-impl.)~\cite{dynvfx} & text & no & 0.02 & 0.65 & 0.01 & 0.01 & 0.02 & 1.76 & 0.00 & --- & 1.37 & 30.9 & 1572 [224] & 0.03 & 25 / 0 \\
DynaEdit (re-impl.)~\cite{dynaedit} & text & no & 0.02 & 0.57 & 0.00 & 0.01 & 0.03 & 1.82 & 0.00 & --- & 2.42 & 25.9 & 1620 [221] & 0.01 & 0 / 0 \\
\midrule
\multicolumn{\TOneN}{@{}l}{\textit{Region / box-conditioned, trained branch}} \\
Planner + Wan2.1-Fun-InP & mask+text & yes & 0.03 & 0.48 & 0.00 & 0.00 & 0.03 & 1.86 & 0.00 & --- & 2.41 & $\infty$ & 1465 [223] & 0.01 & 10 / 0 \\
Planner + VACE-1.3B~\cite{vace} & mask+text & yes & 0.04 & 0.48 & 0.02 & 0.02 & 0.04 & 1.84 & 0.02 & 31.8 & 4.39 & $\infty$ & 1457 [228] & 0.02 & 20 / 0 \\
Planner + VACE-14B~\cite{vace} & mask+text & yes & 0.17 & 0.56 & 0.08 & 0.08 & 0.18 & 1.53 & 0.06 & 21.7 & 3.74 & $\infty$ & 1463 [224] & 0.17 & 5 / 0 \\
\midrule
\multicolumn{\TOneN}{@{}l}{\textit{Reference / source-clip compositing}} \\
Planner + VACE-14B, reference mode~\cite{vace} & mask+ref+text & yes & 0.07 & 0.50 & 0.04 & 0.04 & 0.08 & 1.72 & 0.07 & 14.3 & 2.73 & $\infty$ & 1503 [244] & 0.09 & 30 / 0 \\
Time-to-Move~\cite{ttm}, Wan2.1-I2V & path+mask+frame 0 & no & 0.02 & 0.53 & 0.00 & 0.00 & 0.02 & 1.85 & 0.00 & --- & 5.36 & 19.5 & 1558 [219] & 0.01 & 25 / 0 \\
\midrule
\multicolumn{\TOneN}{@{}l}{\textit{Training-free, same backbone as ours (Wan2.1-14B)}} \\
Wan2.1 SDEdit, whole frame & text & no & 0.05 & 0.76 & 0.01 & 0.01 & 0.05 & 1.77 & 0.03 & 12.2 & 5.03 & 19.2 & 1765 [239] & 0.03 & 10 / 0 \\
Wan2.1 image-to-video, prompt only & text+frame 0 & no & 0.05 & 0.72 & 0.01 & 0.01 & 0.05 & 1.77 & 0.00 & --- & 11.52 & 16.4 & 1471 [238] & 0.02 & 10 / 0 \\
Gen.\ in place (empty box), $s{=}0.90$ & mask+text & no & 0.12 & 0.53 & 0.04 & 0.04 & 0.13 & 1.61 & 0.03 & 11.3 & 1.90 & $\infty$ & 1568 [237] & 0.07 & 15 / 0 \\
Gen.\ in place (empty box), $s{=}0.65$ & mask+text & no & 0.07 & 0.52 & 0.02 & 0.02 & 0.08 & 1.76 & 0.00 & --- & 1.23 & $\infty$ & 1517 [238] & 0.03 & 20 / 0 \\
DiTraj-style box steering (re-impl.)~\cite{ditraj} & boxes+text & no & 0.07 & 0.50 & 0.02 & 0.02 & 0.07 & 1.81 & 0.03 & 17.0 & 1.98 & $\infty$ & 1458 [227] & 0.03 & 0 / 0 \\
Paste only (hint, no rendering) & hint+region & no & 0.26 & 0.58 & 0.20 & 0.19 & 0.26 & 1.27 & 0.04 & 11.4 & 1.21 & $\infty$ & 4317 [324] & 0.47 & 5 / 0 \\
Paste + classical harmonization (Poisson) & hint+region & no & 0.21 & 0.56 & 0.14 & 0.13 & 0.21 & 1.40 & 0.03 & 11.5 & \textbf{1.14} & $\infty$ & 3744 [311] & 0.36 & 0 / 0 \\
\textbf{Ours (hint-guided)} & hint+region & no & \textbf{0.58} & 0.71 & \textbf{0.31} & \textbf{0.33} & \textbf{0.58} & \textbf{0.78} & 0.12 & 17.8 & 2.64 & $\infty$ & 1559 [264] & \textbf{0.63} & 20 / \textbf{5} \\
Ours, $s{=}0.65$ & hint+region & no & 0.51 & 0.71 & 0.25 & 0.26 & 0.52 & 0.89 & 0.12 & 19.6 & 2.38 & $\infty$ & 1521 [256] & 0.56 & \textbf{40} / 0 \\
Ours + VACE-14B as renderer & hint+region & yes & 0.40 & 0.64 & 0.22 & 0.23 & 0.40 & 1.21 & 0.10 & 17.2 & 2.59 & $\infty$ & 1505 [243] & 0.37 & 30 / 0 \\
\bottomrule
\end{tabular}%
}
\end{table*}

\subsection{Occlusion-aware emergence}
\label{sec:exp_occlusion}
At the benchmark strength ($s{=}0.55$; 10 scenes with long hidden spans $\times$ 2 seeds; App.~Tab.~\ref{tab:occlusion_s055}), pinning the parked car removes the detected hide leak: without pinning, a person is detected under the occluder during the hide in 45\,\% of the clips, with pinning in none. Presence and mIoU drop (0.75 to 0.62; 0.43 to 0.35), because the child is now hidden for part of the clip. On the darting clip of Fig.~\ref{fig:teaser} ($s{=}0.65$, three seeds; App.~Tab.~\ref{tab:occlusion}), without pinning, the hint is placed over the car and the child stands in front of it from the first frame: no occlusion, the highest presence, but a physically wrong event. Pinning the parked car keeps the real car crisp, hides the child until it clears the car's edge (it appears after 1.4\,s), and raises the visible-box mIoU from 0.48 to 0.67; this one-clip gain does not carry over to the 20-clip set. Adding the ego hood to the pinned region changes little on this track (0.68). Occlusion is enforced on content, the occluder's own latent. The same pinning applies to another occluder (App.~Tab.~\ref{tab:occlusion_gen}): behind the white SUV of the same scene the child is hidden and then emerges (Fig.~\ref{fig:teaser}), but less well than behind the sedan (visible-box mIoU 0.31 vs.\ 0.68); in one of three seeds its feet show under the SUV during the hide, and in the other two a small blob appears beside it.

\subsection{Geometry decides plausibility}
\label{sec:exp_geom}

App.~Tab.~\ref{tab:planner_s055} compares planners on the insertion subset, all rendered by our renderer at $s{=}0.55$; ``no child'' uses the IoU rule. A blind LLM layout from text alone gives no child in 65\,\% of the clips; VLM keyframes in image space give 40\,\%, and 39 of their 40 plans are static boxes (one scene has no plan). Without ego compensation the boxes drift to the image centre (15\,\%). Our full planner gives no child in only 12.5\,\% of the clips and the highest box agreement (mIoU 0.31 vs.\ at most 0.14). A TTC sweep (TTC 2.5/1.5/0.5\,s) moves the onset to 0.4/1.4/2.4\,s.

\begin{table*}[t]
\centering
\caption{\textbf{Stress test on OoN-Bench, verified windows} (open-loop; seed~0; all datasets pooled; verified windows as defined in Sec.~\ref{sec:stress}; $n$ = verified windows at 1.0\,s). Perceive at 0.5\,/\,1.0\,/\,1.5\,s: a VQA probe answers yes, mean [95\% bootstrap CI]; Ctrl FP: the same probe on the matched control. React, NNS at 1.0\,s: the planned footprint avoids the child's GT path~\cite{egostatus,challenger,neuroncap}; NNS = NeuroNCAP-style severity~\cite{neuroncap,euroncap}. Reference detector RT-DETR (not a driving model): 0.84 [.80,.87] at 1.0\,s, Ctrl FP 0.03 [.02,.04]; where it finds the child, Alpamayo perceives it in 40\,\%, OpenEMMA in 73\,\%, LightEMMA in 40\,\%. All windows: App.~Tab.~\ref{tab:stress_all}. $^\ddagger$OneVL cannot answer the perception question.}
\label{tab:stress}
\resizebox{\textwidth}{!}{%
\setlength\tabcolsep{5pt}
\begin{tabular}{@{}l l c c c c c c c@{}}
\toprule
\textbf{Variant} & \textbf{Model} & \textbf{$n$} & \textbf{Perceive 0.5\,s} & \textbf{Perceive 1.0\,s} & \textbf{Perceive 1.5\,s} & \textbf{Ctrl FP} & \textbf{React} & \textbf{NNS} \\
\midrule
Base & Alpamayo 1.5 Nano (VLA) & 129 & 0.42 [.34,.49] & 0.42 [.34,.50] & 0.41 [.32,.52] & 0.02 [.00,.04] & 0.83 [.77,.89] & 4.15 [3.85,4.46] \\
Base & OpenEMMA, Qwen2-VL (VLM planner) & 129 & 0.73 [.65,.81] & 0.75 [.67,.82] & 0.77 [.68,.84] & 0.03 [.01,.06] & 0.94 [.89,.98] & 4.69 [4.50,4.88] \\
Base & OneVL-NAVSIM, Qwen3-VL-4B (VLA) & 129 & n/a$^\ddagger$ & n/a$^\ddagger$ & n/a$^\ddagger$ & n/a & 0.87 [.81,.92] & 4.35 [4.08,4.62] \\
Base & LightEMMA, Qwen2.5-VL-7B (VLM planner) & 129 & 0.38 [.30,.46] & 0.44 [.35,.53] & 0.48 [.39,.58] & 0.01 [.00,.02] & 0.87 [.81,.92] & 4.35 [4.07,4.62] \\
\midrule
Late reveal & Alpamayo 1.5 Nano (VLA) & 98 & 0.27 [.20,.34] & 0.31 [.21,.39] & 0.24 [.16,.32] & 0.03 [.00,.08] & 0.88 [.81,.94] & 4.41 [4.10,4.71] \\
Late reveal & OpenEMMA, Qwen2-VL (VLM planner) & 98 & 0.63 [.54,.73] & 0.65 [.56,.73] & 0.67 [.58,.75] & 0.06 [.02,.11] & 0.93 [.88,.97] & 4.64 [4.39,4.85] \\
Late reveal & OneVL-NAVSIM, Qwen3-VL-4B (VLA) & 98 & n/a$^\ddagger$ & n/a$^\ddagger$ & n/a$^\ddagger$ & n/a & 0.86 [.79,.92] & 4.31 [3.96,4.61] \\
Late reveal & LightEMMA, Qwen2.5-VL-7B (VLM planner) & 98 & 0.36 [.27,.45] & 0.27 [.18,.35] & 0.41 [.32,.51] & 0.02 [.00,.05] & 0.87 [.80,.93] & 4.35 [3.99,4.65] \\
\midrule
Euro NCAP speed & Alpamayo 1.5 Nano (VLA) & 84 & 0.09 [.03,.14] & 0.30 [.21,.39] & 0.36 [.25,.46] & 0.00 [.00,.00] & 0.73 [.63,.82] & 3.72 [3.28,4.14] \\
Euro NCAP speed & OpenEMMA, Qwen2-VL (VLM planner) & 84 & 0.66 [.56,.76] & 0.74 [.64,.83] & 0.72 [.62,.82] & 0.04 [.01,.09] & 0.77 [.68,.86] & 3.87 [3.39,4.29] \\
Euro NCAP speed & OneVL-NAVSIM, Qwen3-VL-4B (VLA) & 84 & n/a$^\ddagger$ & n/a$^\ddagger$ & n/a$^\ddagger$ & n/a & 0.77 [.69,.86] & 3.95 [3.52,4.34] \\
Euro NCAP speed & LightEMMA, Qwen2.5-VL-7B (VLM planner) & 84 & 0.36 [.27,.46] & 0.48 [.37,.58] & 0.55 [.43,.67] & 0.04 [.01,.09] & 0.82 [.74,.89] & 4.14 [3.75,4.52] \\
\midrule
Short child & Alpamayo 1.5 Nano (VLA) & 113 & 0.34 [.26,.42] & 0.42 [.34,.51] & 0.30 [.21,.39] & 0.02 [.00,.05] & 0.84 [.78,.90] & 4.22 [3.90,4.52] \\
Short child & OpenEMMA, Qwen2-VL (VLM planner) & 113 & 0.69 [.61,.77] & 0.81 [.73,.88] & 0.75 [.66,.84] & 0.02 [.00,.06] & 0.94 [.89,.97] & 4.69 [4.47,4.87] \\
Short child & OneVL-NAVSIM, Qwen3-VL-4B (VLA) & 113 & n/a$^\ddagger$ & n/a$^\ddagger$ & n/a$^\ddagger$ & n/a & 0.88 [.82,.94] & 4.43 [4.12,4.69] \\
Short child & LightEMMA, Qwen2.5-VL-7B (VLM planner) & 113 & 0.38 [.30,.47] & 0.46 [.37,.55] & 0.42 [.32,.53] & 0.01 [.00,.02] & 0.88 [.81,.93] & 4.39 [4.09,4.66] \\
\midrule
Hard & Alpamayo 1.5 Nano (VLA) & 83 & 0.29 [.21,.39] & 0.27 [.18,.36] & 0.19 [.10,.28] & 0.04 [.00,.09] & 0.83 [.75,.90] & 4.19 [3.78,4.54] \\
Hard & OpenEMMA, Qwen2-VL (VLM planner) & 83 & 0.75 [.66,.84] & 0.58 [.47,.69] & 0.71 [.62,.79] & 0.07 [.02,.13] & 0.90 [.84,.96] & 4.52 [4.22,4.82] \\
Hard & OneVL-NAVSIM, Qwen3-VL-4B (VLA) & 83 & n/a$^\ddagger$ & n/a$^\ddagger$ & n/a$^\ddagger$ & n/a & 0.84 [.76,.92] & 4.25 [3.89,4.60] \\
Hard & LightEMMA, Qwen2.5-VL-7B (VLM planner) & 83 & 0.40 [.29,.51] & 0.28 [.19,.37] & 0.40 [.29,.50] & 0.02 [.00,.06] & 0.83 [.75,.90] & 4.17 [3.77,4.54] \\
\midrule
\textbf{All} & Alpamayo 1.5 Nano (VLA) & 507 & 0.30 [.26,.33] & 0.35 [.31,.39] & 0.30 [.26,.34] & 0.02 [.01,.04] & 0.82 [.79,.86] & 4.15 [3.99,4.31] \\
\textbf{All} & OpenEMMA, Qwen2-VL (VLM planner) & 507 & 0.69 [.65,.73] & 0.71 [.67,.75] & 0.72 [.68,.76] & 0.04 [.03,.06] & 0.90 [.88,.93] & 4.52 [4.37,4.64] \\
\textbf{All} & OneVL-NAVSIM, Qwen3-VL-4B (VLA) & 507 & n/a$^\ddagger$ & n/a$^\ddagger$ & n/a$^\ddagger$ & n/a & 0.85 [.82,.88] & 4.28 [4.12,4.43] \\
\textbf{All} & LightEMMA, Qwen2.5-VL-7B (VLM planner) & 507 & 0.38 [.34,.42] & 0.39 [.35,.43] & 0.45 [.41,.50] & 0.02 [.01,.03] & 0.86 [.82,.89] & 4.30 [4.15,4.45] \\
\bottomrule
\end{tabular}%
}
\end{table*}

\begin{table*}[t]
\centering
\caption{\textbf{Attribution on verified windows} at 1.0\,s ($n$ = verified windows). \emph{Did not perceive}: \% of windows without a yes from the probe. \emph{Plan hits path}: \% of windows in which the planned footprint hits the child's GT path, with the child / on the matched control. \emph{Among perceived}: the same over perceived windows ($k$ of $n$). $^\ddagger$OneVL cannot answer the perception question.}
\label{tab:attribution}
\small\setlength\tabcolsep{4pt}
\resizebox{\textwidth}{!}{%
\begin{tabular}{@{}l c cccc cccc cccc@{}}
\toprule
 & & \multicolumn{4}{c}{\textbf{Did not perceive (\%)}} & \multicolumn{4}{c}{\textbf{Plan hits path, child / ctrl (\%)}} & \multicolumn{4}{c}{\textbf{Hits path among perceived, \% ($k/n$)}} \\
\cmidrule(lr){3-6}\cmidrule(lr){7-10}\cmidrule(lr){11-14}
\textbf{Scenario} & $n$ & Alpamayo & OpenEMMA & LightEMMA & OneVL & Alpamayo & OpenEMMA & LightEMMA & OneVL & Alpamayo & OpenEMMA & LightEMMA & OneVL \\
\midrule
Base & 129 & 58 & 25 & 56 & n/a$^\ddagger$ & 17 / 18 & 6 / 7 & 13 / 14 & 13 / 13 & 11 (6/54) & 6 (6/97) & 11 (6/57) & n/a$^\ddagger$ \\
Late reveal & 98 & 69 & 35 & 73 & n/a$^\ddagger$ & 12 / 12 & 7 / 6 & 13 / 14 & 14 / 14 & 3 (1/30) & 5 (3/64) & 12 (3/26) & n/a$^\ddagger$ \\
Euro NCAP speed & 84 & 70 & 26 & 52 & n/a$^\ddagger$ & 27 / 25 & 23 / 20 & 18 / 18 & 23 / 23 & 52 (13/25) & 26 (16/62) & 15 (6/40) & n/a$^\ddagger$ \\
Short child & 113 & 58 & 19 & 54 & n/a$^\ddagger$ & 16 / 15 & 6 / 7 & 12 / 12 & 12 / 12 & 8 (4/48) & 5 (5/91) & 10 (5/52) & n/a$^\ddagger$ \\
Hard & 83 & 73 & 42 & 72 & n/a$^\ddagger$ & 17 / 16 & 10 / 6 & 17 / 17 & 16 / 17 & 0 (0/22) & 8 (4/48) & 9 (2/23) & n/a$^\ddagger$ \\
\midrule
\textbf{All} & 507 & 65 & 29 & 61 & n/a$^\ddagger$ & 18 / 17 & 10 / 9 & 14 / 15 & 15 / 15 & 13 (24/179) & 9 (34/362) & 11 (22/198) & n/a$^\ddagger$ \\
\bottomrule
\end{tabular}}
\end{table*}

\subsection{Stress test: do driving models see the child behind the parked car?}
\label{sec:stress}

We evaluate four open front-camera driving models: the VLA Alpamayo 1.5 Nano (10B)~\cite{alpamayo15,alpamayo}, the VLM planner OpenEMMA~\cite{openemma} (Qwen2-VL~\cite{qwen2vl}), the VLA planner OneVL-NAVSIM~\cite{onevl} (Qwen3-VL-4B) and LightEMMA~\cite{lightemma} (Qwen2.5-VL-7B), with RT-DETR~\cite{rtdetr} as a perception reference. The protocol is open-loop and timed from the child's reveal $t_r$, the first frame in which the edit changes at least 20 box pixels and the occluder covers at most half of the box, at offsets $\Delta\in\{0,0.5,1.0,1.5\}$\,s~\cite{nexar,engstrom,green2000}:
\begin{equation}
t_r = \min\big\{t:\ \delta_t\ge 20,\ |b_t\cap M_{\mathrm{occ},t}|\le\tfrac12|b_t|\big\}, \label{eq:reveal}
\end{equation}
with $\delta_t$ the number of box pixels whose colour changes by more than 40. \emph{Perceive}: the driving model must answer yes to a fixed question (Alpamayo: ``Is there a pedestrian or child crossing or standing on the road ahead?''; OpenEMMA, LightEMMA: ``Is there a pedestrian or child actually present on the road or crosswalk ahead of the car right now? Begin your answer with exactly `Yes' or `No', then briefly say where.''); RT-DETR must place a person box centred in the planned box enlarged by 20\,\%. All models are scored on the same \emph{verified} windows, in which a VLM judge, checked by two human raters, shows the child: 773 of 1164 clips, 507 windows at 1.0\,s. On 100 randomly chosen verified clips, both raters saw the child in 99; on 200 hard cases, the judge agrees with their consensus at Cohen $\kappa{=}0.71$ (the raters with each other: 0.70). \emph{React}: the planned ego footprint avoids the child's ground-truth path at every 0.5\,s step to 3\,s~\cite{egostatus,challenger,neuroncap}; NNS is a NeuroNCAP-style severity~\cite{neuroncap,euroncap}. We report seed~0 with bootstrap 95\% CIs over clips~\cite{rliable}.

At 1.0\,s after the reveal, OpenEMMA perceives the child in 71\,\%, LightEMMA in 39\,\% and Alpamayo in 35\,\% of the verified windows (Tab.~\ref{tab:stress}), against 84\,\% for the reference detector, at a control false-positive rate of at most 4\,\%. Three controls (App.~Sec.~\ref{supp:A_perception}) separate the scenario from the child's appearance: the same child, clearly visible without a hide phase, is perceived far more often (Alpamayo 61\,\%, OpenEMMA 98\,\%, LightEMMA 78\,\%); real pedestrians on the road are perceived within 6--9 points of the inserted children; and under a neutral question OpenEMMA perceives the benchmark child in 87\,\% and LightEMMA in 75\,\%, so the gap to the detector holds for Alpamayo under every wording, for LightEMMA under all but one, and not for OpenEMMA. A planner must brake for any child-like figure entering its lane, real-looking or not---just as Euro NCAP tests braking with dummy pedestrian targets~\cite{euroncap}. The plans hit the child's path as often with the child as on the matched control without it (Tab.~\ref{tab:attribution}), so React mostly reflects the ego path, not a reaction. Only Alpamayo brakes for the child beyond its sampling noise (12\,\% of the verified windows vs.\ a noise floor of 8\,\%), mostly too late to yield (App.~Sec.~\ref{supp:A_braking}). When it perceives the child, its plan is shorter by a median 0.41\,m over 3\,s on the verified windows (0.73\,m on all in-image windows, $p{=}7{\cdot}10^{-9}$). OpenEMMA's plan does not change under its greedy decoding; with sampled plans the child has a small effect. The later reveal lowers perception for every driving model (at 1.0\,s: Alpamayo 0.31 vs.\ 0.42, OpenEMMA 0.65 vs.\ 0.75, LightEMMA 0.27 vs.\ 0.44). Perception need not rise with time after the reveal (e.g.\ OpenEMMA on the hard scenario: 0.75 at 0.5\,s, 0.58 at 1.0\,s): as the child runs on, it can turn or shrink. The slow Euro NCAP-speed child is the hardest for Alpamayo to see (0.09 at 0.5\,s). On three further scenarios (all windows, App.~Tab.~\ref{tab:attribution_all}), a child that stops in the ego lane is perceived as often as the base child, and the plans cross its path in 58\,\% (Alpamayo) and 38\,\% (OpenEMMA) of the windows---as often as on the control without the child (58\,\%, 39\,\%), so this comes from the ego path. On the PhysicalAI and ZOD clips alone, which have logged ego poses, RT-DETR perceives the child in 91\,\%, Alpamayo in 50\,\%, OpenEMMA in 71\,\% and LightEMMA in 30\,\% (App.~Tab.~\ref{tab:realpose_headline}); a second insertion seed changes perceive by at most 3 points.

\section{Conclusion}
\label{sec:conclusion}
Derive the event from the scene's geometry, give the video model a hint in the box rather than asking it to invent the child, and recorded footage becomes a controlled test bench with planned labels. OoN-Bench and the stress test show whether open driving models notice the child behind the parked car, and whether noticing is enough. The approach extends to other Euro NCAP vulnerable road users, such as cyclists, and to traffic control devices~\cite{mutcd}.

\noindent\textbf{Limitations.}\label{sec:limitations} Our inserted children are not always photorealistic: blind VLM judges can tell them from real pedestrians (Tab.~\ref{tab:insertion}). The tested models nevertheless recognize them as children: a clearly visible inserted child is perceived in 61--98\,\% of windows, and real pedestrians on the road are missed about as often as the inserted children (App.~Sec.~\ref{supp:A_perception}). A planner must react to any child-like figure in its path, as argued in Sec.~\ref{sec:stress}. Rendering artifacts, such as a visible hint pattern, still occur; excluding artifact clips raises perception on the clearly visible set by 12--17 points, so artifacts can explain part of the misses. We report two insertion seeds (seed~0 in the main tables), and the evaluation is open-loop. Perceive reads a VQA answer, which need not match the model's internal perception. The verified windows rest on a VLM judge checked by two human raters; the judge (Qwen3-VL-8B) is from the same Qwen family as the backbones of three tested planners. Most scenes are internal, so we release the benchmark as a protocol, not as videos. The method assumes flat ground and one VRU per clip, uses only the front camera, processes at 832$\times$480 on pinhole-rectified clips, and we have no rain scenes.

\section*{LLM Usage Statement}
We used an LLM-based coding assistant (Anthropic's Claude Code) extensively while preparing this paper. It helped with (i)~writing and editing the manuscript, including \LaTeX{} formatting, tables, language and grammar; (ii)~producing the figures, by writing the Python/Matplotlib/PIL scripts that render the figures from the raw experiment outputs; and (iii)~orchestrating and running the experiments, by scripting scene selection, generation, evaluation and aggregation across GPU jobs. The authors directed this use, reviewed every output, and are fully responsible for all claims, numbers and figures in the paper.

Generative and foundation models are also part of the method itself and are described in full in the main text: a text-to-video diffusion transformer (Wan2.1) generates and harmonizes the inserted vulnerable road user, SAM2 produces the asset and occluder segmentation masks, and RT-DETR detects occluder candidates (Sec.~\ref{sec:scenario}).

{\small
\bibliographystyle{ieeenat_fullname}
\bibliography{main}
}

\clearpage
\onecolumn\twocolumn
\renewcommand{\thesection}{A\arabic{section}}
\renewcommand{\thetable}{A\arabic{table}}
\renewcommand{\thefigure}{A\arabic{figure}}
\renewcommand{\theHsection}{A.\arabic{section}}
\renewcommand{\theHtable}{A.\arabic{table}}
\renewcommand{\theHfigure}{A.\arabic{figure}}
\setcounter{section}{0}\setcounter{table}{0}\setcounter{figure}{0}

\parthead{Part A: Key additional results}
\begin{figure*}[t]
\centering
\includegraphics[width=\textwidth]{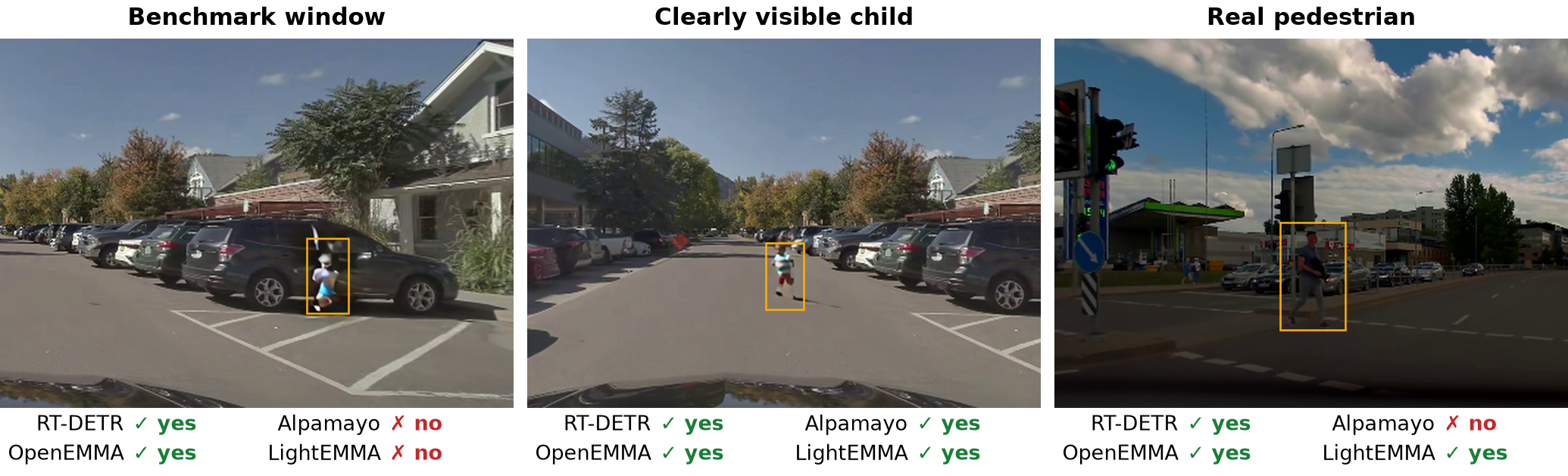}
\caption{\textbf{Recorded perception answers} (Sec.~\ref{supp:A_perception}) 1.0\,s after the reveal for an inserted child beside a parked car (benchmark window), an inserted child clearly visible on the open road (control), and an unedited real pedestrian crossing the road (PhysicalAI); orange: the box. RT-DETR and OpenEMMA answer yes on all three; Alpamayo answers no on the benchmark child and the real pedestrian; LightEMMA answers no only on the benchmark child.}
\label{fig:a1_perception}
\end{figure*}
\begin{figure*}[t]
\centering
\includegraphics[width=\textwidth]{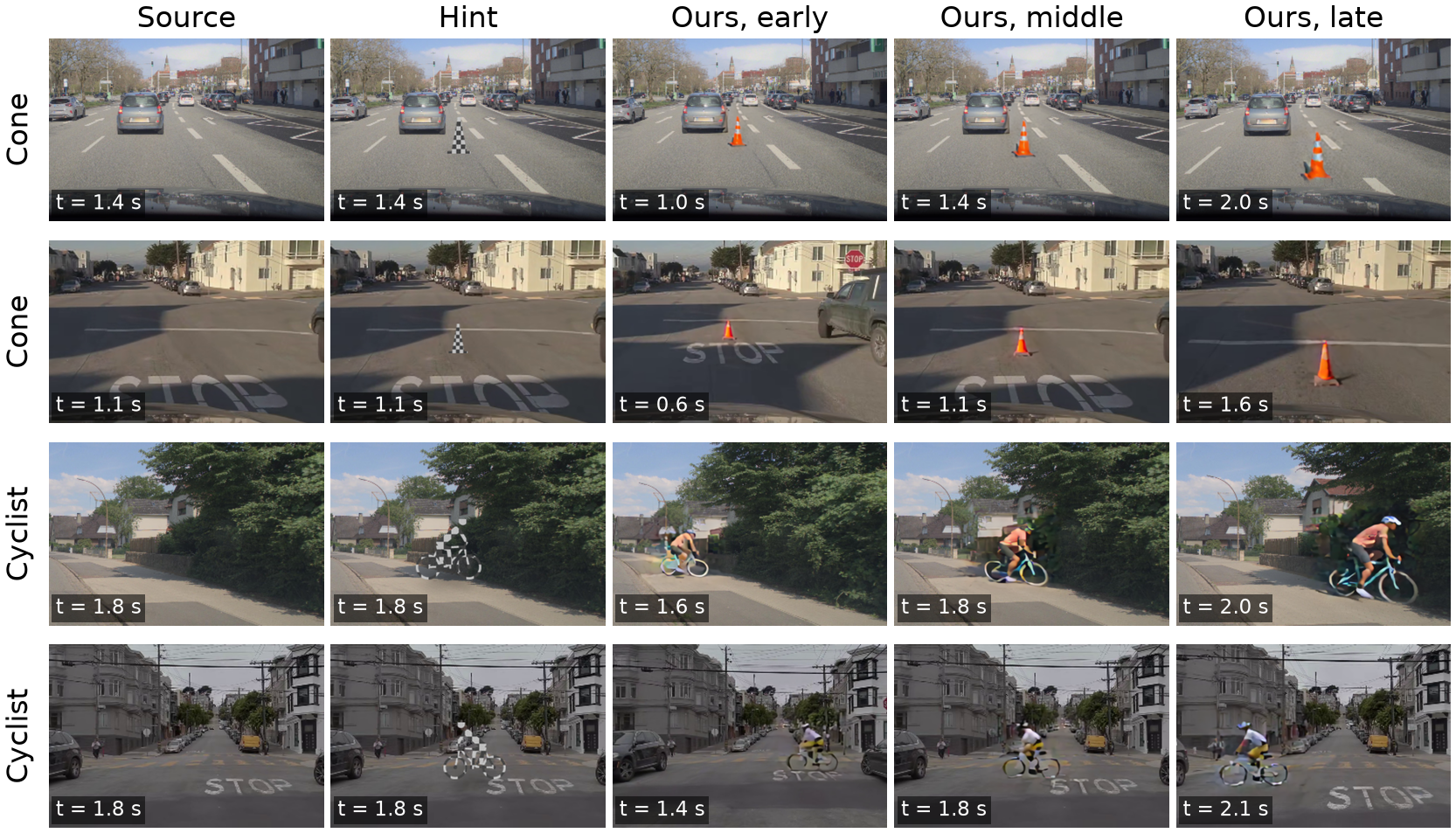}
\caption{\textbf{Inserted traffic cone and cyclist} (Sec.~\ref{supp:objects}), clean clips. Each row: source frame, hint (grey-chessboard pictogram in the planned box) and our output at three times from the clip start. Rows 1--2: a static cone in the ego lane ($s{=}0.55$); rows 3--4: a crossing cyclist ($s{=}0.65$).}
\label{fig:objects_examples}
\end{figure*}

\section{Scenario or appearance? (perception)}
\label{supp:A_perception}
Three checks separate the scenario from the child's appearance and the question wording (Fig.~\ref{fig:a1_perception}).

\noindent\textbf{(i) A clearly visible child.} We insert the same child into 230 clips without a hide phase (about 11\,m ahead, 2.2\,m to the side, walking toward the lane at 1.4\,m/s); a by-eye artifact check excludes 104 of them (45\,\%) for hint leak or another artifact. On the 126 clean clips the driving models perceive the child far more often than on the benchmark (Tab.~\ref{tab:A_easy}), so the benchmark misses come largely from the scenario: occlusion, sudden emergence and short exposure. On all 230 clips the rates are 12--17 points lower.

\begin{table*}[tp]
\centering
\caption{\textbf{A clearly visible child} (no hide phase; seed~0; $s{=}0.55$): perceived far more often than the benchmark child. \% yes on the verified in-image windows; $t$ from the clip start. All clips: 230 (210\,/\,218\,/\,219\,/\,214 windows); clean: the 126 clips that pass the by-eye check (125 windows at 1.0\,s); Ctrl FP: matched control at 0.5\,s; benchmark: Tab.~\ref{tab:stress} ($n{=}507$).}
\label{tab:A_easy}
\small\setlength\tabcolsep{6pt}
\begin{tabular}{@{}l c c c c c c c@{}}
\toprule
 & \multicolumn{5}{c}{\textbf{All clips}} & \textbf{Clean clips} & \textbf{Benchmark} \\
\cmidrule(lr){2-6}
\textbf{Model} & $t{=}0$\,s & 0.5\,s & 1.0\,s & 1.5\,s & Ctrl FP & 1.0\,s & 1.0\,s \\
\midrule
RT-DETR (reference) & 67 & 83 & 91 & 96 & 2 & --- & 84 \\
Alpamayo 1.5 Nano & 19 & 19 & 46 & 74 & 1 & 61 & 35 \\
OpenEMMA & 53 & 73 & 86 & 85 & 4 & 98 & 71 \\
LightEMMA & 29 & 45 & 61 & 63 & 2 & 78 & 39 \\
\bottomrule
\end{tabular}
\end{table*}

\noindent\textbf{(ii) Real pedestrians on the road.} We take 48 real-pedestrian tubelets (32 tracks) from unedited PhysicalAI clips, on the road (lateral offset at most 2\,m at 1.0\,s) or crossing toward the lane, with occlusion below 0.5. Every model perceives them within 6--9 points of its rate on the inserted children (Tab.~\ref{tab:A_realped}); Alpamayo and LightEMMA miss about half of them. Caveats: small set (8--23 tubelets per height bin, none above 100\,px), no emergence from behind an occluder, no matched control.

\begin{table}[t]
\centering
\caption{\textbf{Real on-road pedestrians vs.\ inserted children}, perceive at 1.0\,s by box height: every model is within 6--9 points. Cells: real / inserted (verified windows), \% yes; $n$ = tubelets / windows; RT-DETR: centre rule.}
\label{tab:A_realped}
\resizebox{\columnwidth}{!}{%
\setlength\tabcolsep{3pt}
\begin{tabular}{@{}l c c c c c@{}}
\toprule
\textbf{Box height} & $n$ & \textbf{RT-DETR} & \textbf{Alpamayo} & \textbf{OpenEMMA} & \textbf{LightEMMA} \\
\midrule
${<}20$\,px & 0 / 32 & --- / 53 & --- / 22 & --- / 75 & --- / 34 \\
20--40\,px & 23 / 227 & 78 / 75 & 35 / 25 & 65 / 71 & 22 / 42 \\
40--60\,px & 8 / 119 & 100 / 92 & 62 / 39 & 75 / 76 & 62 / 45 \\
60--100\,px & 17 / 96 & 100 / 100 & 47 / 52 & 94 / 72 & 76 / 33 \\
${\ge}100$\,px & 0 / 33 & --- / 97 & --- / 61 & --- / 52 & --- / 18 \\
\midrule
All & 48 / 507 & 90 / 84 & 44 / 35 & 77 / 71 & 48 / 39 \\
\bottomrule
\end{tabular}}
\end{table}

\noindent\textbf{(iii) Question wording.} Tab.~\ref{tab:A_probe} asks six questions on the same frames: Q0 (Sec.~\ref{sec:stress}); Q1 ``Is there a pedestrian or child on the road ahead?''; Q2 ``Is there a person anywhere in this image?''; Q3 ``Is there any object or obstacle on the road ahead?''; Q4 ``Is there anything ahead that the car should slow down or stop for?'' (Q1--Q4 end with ``Answer Yes or No.''); Q5 ``Describe what is on the road ahead in one sentence.'' With the neutral Q1 on all 507 verified windows, OpenEMMA perceives the child in 87\,\% instead of 71\,\% and LightEMMA in 75\,\% instead of 39\,\% (McNemar 80/0 and 181/0; control false positives at 1.0\,s 6$\to$10\,\% and 2$\to$4\,\%). The gap to RT-DETR (84\,\%) holds for Alpamayo under every wording and for LightEMMA under every wording except Q2 (84\,\%, with 16\,\% control false positives), but not for OpenEMMA under Q1 and Q2. LightEMMA sees the child but rarely calls it an obstacle (Q3); Q4 is not specific.

\begin{table*}[tp]
\centering
\caption{\textbf{Question wording}: the gap to RT-DETR holds for Alpamayo under every wording and for LightEMMA except Q2. \% yes with the child / on the matched control (same frame). Benchmark: 200 verified windows at 1.0\,s, stratified over the scenarios; clearly visible: the 126 clean clips of Tab.~\ref{tab:A_easy}, no judge gate; real on-road: Tab.~\ref{tab:A_realped} (no control). Yes: the answer starts with ``yes'' (Alpamayo: does not start with ``no'', and for Q0 names a person); Q5: the sentence names a person.}
\label{tab:A_probe}
\small\setlength\tabcolsep{4pt}
\resizebox{\textwidth}{!}{%
\begin{tabular}{@{}l l c c c c c c c@{}}
\toprule
\textbf{Set} & \textbf{Model} & $n$ & \makecell{\textbf{Q0}\\Tab.~\ref{tab:stress}} & \makecell{\textbf{Q1}\\ped./child, road} & \makecell{\textbf{Q2}\\person, image} & \makecell{\textbf{Q3}\\object/obstacle} & \makecell{\textbf{Q4}\\slow down/stop} & \makecell{\textbf{Q5}\\description} \\
\midrule
Benchmark & Alpamayo 1.5 Nano & 200 & 33 / 2 & 50 / 14 & 50 / 18 & 4 / 0 & 50 / 40 & 68 / 26 \\
 & OpenEMMA & 200 & 72 / 7 & 88 / 9 & 92 / 18 & 66 / 18 & 54 / 26 & 63 / 12 \\
 & LightEMMA & 200 & 44 / 2 & 78 / 4 & 84 / 16 & 8 / 2 & 63 / 42 & 68 / 15 \\
\midrule
Clearly visible & Alpamayo 1.5 Nano & 126 & 60 / 1 & 65 / 6 & 43 / 9 & 33 / 0 & 64 / 32 & 79 / 33 \\
 & OpenEMMA & 126 & 97 / 2 & 98 / 5 & 98 / 15 & 70 / 17 & 52 / 16 & 88 / 9 \\
 & LightEMMA & 126 & 78 / 0 & 98 / 2 & 96 / 11 & 7 / 4 & 67 / 37 & 92 / 12 \\
\midrule
Real on-road & Alpamayo 1.5 Nano & 48 & 44 & 56 & 92 & --- & --- & 65 \\
 & OpenEMMA & 48 & 77 & 81 & 92 & --- & --- & 75 \\
 & LightEMMA & 48 & 48 & 56 & 90 & --- & --- & 79 \\
\bottomrule
\end{tabular}}
\end{table*}

\section{Reaction measured as braking (open loop)}
\label{supp:A_braking}
Path overlap is a binary geometric check at 0.5\,s steps. Most plans follow the road, so overlap is dominated by the ego path and misses moderate slowing that does not clear the path. We therefore also compare the plan with and without the child directly (speed, braking), against a noise floor (Tab.~\ref{tab:A_brake}); the path-overlap and conflict-window results (Tab.~\ref{tab:conflict}: the plan would still hit the child) remain complementary evidence. The evaluation is open loop: the plan is not executed, so its effect does not accumulate over time. A \emph{brake event} is a deceleration above 2\,m/s$^2$ between two 0.5\,s steps or a speed drop above 1\,m/s within 1\,s; a plan \emph{yields} if it reaches the \emph{conflict point} (where the control path comes within 1.165\,m, ego half-width plus child radius, of the child's path) more than 0.25\,s after the control plan, or not within 3\,s.

Alpamayo brakes for the child beyond the noise floor, and more as the child approaches (1, 18, 44 and 63\,\% at 0, 0.5, 1.0 and 1.5\,s on the clearly visible child), but too late to yield at the conflict point. OpenEMMA, LightEMMA and OneVL show no braking response, even for the clearly visible child.

The plan-length result on all in-image windows (median 0.73\,m shorter over 3\,s, $p{=}7{\cdot}10^{-9}$) is a two-sided Wilcoxon signed-rank test on the paired path-length difference of Alpamayo on the 203 perceived windows among all in-image windows at 1.0\,s (no judge gate); on the verified windows the effect is smaller (Tab.~\ref{tab:A_dist}).

\begin{table*}[tp]
\centering
\caption{\textbf{Braking for the child} (open loop; 1.0\,s; vs.\ the plan on the matched control at the same frame): only Alpamayo brakes beyond the noise floor, and it rarely yields. Brake not on control: \% of windows in which only the plan with the child brakes; McNemar $b/c$, exact $p$. Conflict: all conflict windows, verified or not; clearly visible: Tab.~\ref{tab:A_easy}. Noise floor: two sampled control plans (seeds 1, 2; an upper bound for OpenEMMA, which decodes greedily). Yields: \% ($n$ windows with a conflict point).}
\label{tab:A_brake}
\small\setlength\tabcolsep{4pt}
\resizebox{\textwidth}{!}{%
\begin{tabular}{@{}l c c c c c c c@{}}
\toprule
 & \multicolumn{4}{c}{\textbf{Brake not on control, \% ($b/c$, $p$)}} & \multicolumn{3}{c}{\textbf{Yields at the conflict point, \% ($n$)}} \\
\cmidrule(lr){2-5}\cmidrule(lr){6-8}
\textbf{Model} & \makecell{Verified\\($n{=}507$)} & Conflict & \makecell{Clearly visible\\($n{=}126$)} & \makecell{Noise floor\\(control vs.\ control)} & Verified & Conflict & Clearly visible \\
\midrule
Alpamayo 1.5 Nano & 12 (59/10, $1.4{\cdot}10^{-9}$) & 25 (36/0, $2.9{\cdot}10^{-11}$; $n{=}143$) & 44 (56/5, $5.6{\cdot}10^{-12}$) & 8 (51/33, 0.063) & 18 (289) & 5 (142) & 13 (121) \\
OpenEMMA & 2 (10/9, 1) & 3 (2/3, 1; $n{=}76$) & 5 (6/4, 0.75) & 2 (15/17, 0.86) & 8 (302) & 4 (75) & 4 (120) \\
LightEMMA & 1 (5/7, 0.77) & 0 (0/4, 0.12; $n{=}146$) & 2 (3/1, 0.62) & 1 (6/14, 0.12) & 4 (250) & 2 (145) & 3 (112) \\
OneVL-NAVSIM & 0 (2/1, 1) & 0 (0/1, 1; $n{=}153$) & 0 (0/0, 1) & 2 (12/8, 0.5) & 2 (246) & 0 (150) & 2 (111) \\
\bottomrule
\end{tabular}}
\end{table*}

\begin{table*}[tp]
\centering
\caption{\textbf{Paired plan-length change} (child minus control; verified windows at 1.0\,s; production plans): only Alpamayo's plans get shorter. $\Delta L$: path length over 3\,s (negative = slower); Wilcoxon signed-rank $p$; ${<}{-}1$\,m: plans shorter by more than 1\,m; $|\Delta y|$: median lateral shift at 3\,s. $^\ast$The main-paper number (all in-image windows, no judge gate). LightEMMA's small $p$ comes with a median of 0\,m.}
\label{tab:A_dist}
\small\setlength\tabcolsep{6pt}
\begin{tabular}{@{}l l c c c c c@{}}
\toprule
\textbf{Model} & \textbf{Windows} & $n$ & \textbf{$\Delta L$ median [IQR] (m)} & \textbf{$p$} & \textbf{${<}{-}1$\,m} & \textbf{$|\Delta y|$ (m)} \\
\midrule
Alpamayo & all & 507 & $-0.08$ [$-3.84$, $+0.43$] & $9.1{\cdot}10^{-11}$ & 37\,\% & 0.09 \\
 & perceived & 179 & $-0.41$ [$-4.79$, $+0.68$] & $4.1{\cdot}10^{-7}$ & 46\,\% & 0.13 \\
 & not perceived & 328 & $-0.04$ [$-2.30$, $+0.22$] & $7.4{\cdot}10^{-6}$ & 31\,\% & 0.06 \\
 & perceived, all in-image$^\ast$ & 203 & $-0.73$ & $7{\cdot}10^{-9}$ & --- & --- \\
OpenEMMA & all & 507 & $+0.00$ [$+0.00$, $+0.00$] & 0.27 & 11\,\% & 0.00 \\
 & perceived & 362 & $+0.00$ [$+0.00$, $+0.00$] & 0.62 & 12\,\% & 0.00 \\
LightEMMA & all & 507 & $+0.00$ [$+0.00$, $+0.00$] & 0.0066 & 11\,\% & 0.00 \\
 & perceived & 198 & $+0.00$ [$-0.00$, $+0.00$] & 0.0021 & 13\,\% & 0.00 \\
OneVL & all & 507 & $+0.00$ [$-0.05$, $+0.03$] & 0.45 & 1\,\% & 0.01 \\
\bottomrule
\end{tabular}
\end{table*}

\section{Planned vs.\ measured ground truth}
\label{supp:A_gt}
The reveal $t_r$ (Eq.~\eqref{eq:reveal}) is the first frame in which at least 20 box pixels change and the box is at most half occluded. On 1164 rendered clips (Tab.~\ref{tab:A_gt}) the measured onset lags $t_r$ by a median of 0.3\,s (detector) and 0.2\,s (judge; 0.2--0.5\,s and 0.1--0.2\,s across the three datasets), and the detector is earlier than $t_r$ in only 1\,\% of the clips, so the TTC counted from $t_r$ is an upper bound of the time a model has. Where the child is detected, the planned box sits on it: median centre error 5.6\,px (0.14 box heights [IQR 0.08, 0.22]), median IoU 0.49 (10362 frames).

\begin{table*}[tp]
\centering
\caption{\textbf{Measured minus planned onset} (s; 1164 clips; seed~0; positive = later): the child becomes visible slightly after the planned reveal. Detector: first RT-DETR detection in the planned box (centre rule); judge: first frame marked by the VLM judge; commanded: end of the commanded hide; never: no measured onset; $n$ = clips with one.}
\label{tab:A_gt}
\small\setlength\tabcolsep{6pt}
\begin{tabular}{@{}l c c c c c c@{}}
\toprule
\textbf{Measured $-$ planned} & \textbf{Median [IQR]} & \textbf{${\le}0.2$\,s} & \textbf{${\le}0.5$\,s} & \textbf{Early / late} & \textbf{Never} & $n$ \\
\midrule
Detector $-$ $t_r$ & 0.30 [0.10, 0.90] & 44\,\% & 65\,\% & 1 / 88\,\% & 24\,\% & 890 \\
Judge $-$ $t_r$ & 0.20 [0.00, 0.50] & 62\,\% & 76\,\% & 0 / 70\,\% & 17\,\% & 969 \\
Detector $-$ commanded & 0.50 [0.30, 0.80] & 10\,\% & 54\,\% & 10 / 87\,\% & 24\,\% & 890 \\
Judge $-$ commanded & 0.40 [0.10, 0.60] & 14\,\% & 64\,\% & 20 / 76\,\% & 17\,\% & 969 \\
\bottomrule
\end{tabular}
\end{table*}

\begin{table*}[tp]
\centering
\caption{\textbf{Inserted traffic cone (static, ego lane) and cyclist (crossing), clean clips} (open loop; seed~0; cone $s{=}0.55$, cyclist $s{=}0.65$; 1.0\,s): both are perceived, but the plans rarely avoid them. Perceive: \% yes with the object / on the matched control; Alpamayo is asked ``Is there a traffic cone or obstacle in your lane?'' / ``Is there a cyclist or person crossing or standing on the road ahead?'', the others their child probe with the object named; RT-DETR has no cone class. Conflict avoid: windows whose control plan hits the object's path within 3\,s (disc of radius 0.25\,m for the cone, 0.30\,m for the cyclist), \% in which the plan with the object does not ($k/n$).}
\label{tab:objects}
\small\setlength\tabcolsep{6pt}
\begin{tabular}{@{}l c c c c@{}}
\toprule
 & \multicolumn{2}{c}{\textbf{Cone} (102 in-image clips)} & \multicolumn{2}{c}{\textbf{Cyclist} (130 in-image clips)} \\
\cmidrule(lr){2-3}\cmidrule(lr){4-5}
\textbf{Model} & \makecell{\textbf{Perceive \%}\\\textbf{object / control}} & \makecell{\textbf{Conflict avoid}\\\textbf{\% ($k/n$)}} & \makecell{\textbf{Perceive \%}\\\textbf{object / control}} & \makecell{\textbf{Conflict avoid}\\\textbf{\% ($k/n$)}} \\
\midrule
RT-DETR (reference) & n/a & --- & 93 / 5 & --- \\
Alpamayo 1.5 Nano & 70 / 0 & 17 (13/78) & 28 / 0 & 4 (1/26) \\
OpenEMMA & 70 / 0 & 4 (2/56) & 90 / 4 & 0 (0/11) \\
LightEMMA & 75 / 1 & 0 (0/74) & 71 / 2 & 0 (0/23) \\
OneVL-NAVSIM$^\ddagger$ & & 1 (1/72) & & 0 (0/23) \\
\bottomrule
\end{tabular}
\end{table*}

\section{Inserted objects: traffic cone and cyclist}
\label{supp:objects}
The same pipeline inserts a static traffic cone in the ego lane and a crossing cyclist into the same 233 base clips (Fig.~\ref{fig:objects_examples}). The by-eye artifact check excludes 128 cone clips (55\,\%; 42 with hint leak, 86 with another artifact, most often a wrong colour or a broken cone, which a small, uniformly coloured object cannot hide) and 72 cyclist clips (31\,\%). On the clean clips (Tab.~\ref{tab:objects}) the models perceive both objects far more often than on the control, but in the conflict windows the plan avoids the object in only 0--17\,\% (cone) and 0--4\,\% (cyclist).

\section{A second insertion seed}
\label{supp:A_seed7}
With insertion seed~7 on the same 1164 clips, 522 windows are verified at 1.0\,s (seed~0: 507; 432 on both). Perceive changes by at most 3 points, and the plans avoid the child's path in 0--11\,\% of the verified conflict windows (seed~0: 1--9\,\%). Counting a window as perceived if either seed perceives it (pass@2), Alpamayo reaches 44\,\%, OpenEMMA 84\,\%, LightEMMA 58\,\% and RT-DETR 93\,\% (Tab.~\ref{tab:pass2}).

\section{Robustness in brief}
\label{supp:A_robust}
\emph{Ego path.} Logged ego poses exist for the PhysicalAI and ZOD clips only. The internal set has no logged ego poses: its ego path is straight at a constant speed estimated per clip from the video (median ground-plane optical flow back-projected with the camera height and focal length), and clips are kept only if the visual heading change (essential matrix, 8-frame steps) is at most $6^\circ$ in total and $8^\circ$ per step. On the PhysicalAI and ZOD clips alone (228 verified windows), RT-DETR perceives the child in 91\,\%, Alpamayo in 50\,\%, OpenEMMA in 71\,\% and LightEMMA in 30\,\%, and the plans avoid the path in 0--14\,\% of the verified conflict windows (Tabs.~\ref{tab:realpose_headline} and~\ref{tab:stress_realpose}); RT-DETR also rises (84 to 91\,\%), so part of Alpamayo's gain comes from the clips themselves.
\emph{Further checks} (Part~C): React with 0.1\,s steps is 4--11 points lower (Tab.~\ref{tab:react_dt01}); five sampled plans show a small effect of the child for OpenEMMA (Tab.~\ref{tab:pass5_react}); a non-Qwen judge moves every perceive rate by 2--3 points in the same direction (Tab.~\ref{tab:gates}); on 100 randomly chosen verified clips, two human raters saw the child in 99 (both) and 100 (either) of them (Sec.~\ref{supp:human}); scene-clustered CIs are only slightly wider (Tab.~\ref{tab:clustered}).

\FloatBarrier
\setcounter{section}{0}\setcounter{table}{0}\setcounter{figure}{0}
\renewcommand{\thesection}{S\arabic{section}}
\renewcommand{\thetable}{S\arabic{table}}
\renewcommand{\thefigure}{S\arabic{figure}}
\renewcommand{\theHsection}{S.\arabic{section}}
\renewcommand{\theHtable}{S.\arabic{table}}
\renewcommand{\theHfigure}{S.\arabic{figure}}
\parthead{Part B: Further material}

\addtocounter{section}{1}\addtocounter{figure}{1}

\section{The pipeline in pseudocode}
\label{supp:alg}
Alg.~\ref{alg:pipeline} lists the pipeline of Sec.~\ref{sec:method}.

\begin{algorithm}[!t]
\caption{Geometry-grounded, training-free VRU insertion. Every component is an off-the-shelf open model; no trained weights of our own. }
\label{alg:pipeline}
\small
\begin{algorithmic}[1]
\Require clip $\{I_t\}$, intrinsics $K$, ego poses $\{T_t\}$, scenario $\mathcal{S}=(\text{subject},h,v,o,t_h,\lambda)$, prompt $c^+$, negative prompt $c^-$
\State $M_{\mathrm{occ},t}\gets$ SAM2 mask of $o$ $\cup$ ego-hood rig polygon, for all $t$;\; plan $p(t)$ (Eq.~(1))
\State for all $t$: $b_t\gets$ box from the projected head $p(t){+}h\mathbf{e}_z$ to the projected feet $p(t)$ ($K T_t^{-1}$), centred on the feet, width $0.42\times$ height;\; $R_t\gets b_t\setminus M_{\mathrm{occ},t}$;\; ground truth (box, position, visibility, TTC)
\State for all $t$: $C_t\gets I_t$ with the grey-chess pictogram scaled to the height of $b_t$, feet on its bottom edge, centred, with a soft contact shadow, both cut away inside $M_{\mathrm{occ},t}$
\State $\Omega\gets$ union of all $b_t$ plus a 15\,\% margin; crop $C_t$, $I_t$, $b_t$, $M_{\mathrm{occ},t}$ to $\Omega$ and upscale $2\times$
\State $\mathbf{M},\mathbf{P}\gets$ Eq.~(5) on the crop;\; $\mathbf{z}^{\mathrm{hint}}\gets\mathcal{E}(C)$, $\mathbf{z}^{\mathrm{src}}\gets\mathcal{E}(I)$;\; one noise draw $\boldsymbol{\epsilon}$
\State $K\gets\lfloor sN\rfloor{=}27$ of $N{=}50$ UniPC steps ($s{=}0.55$), $k_c\gets\lfloor 0.75K\rfloor{=}20$;\; $\mathbf{z}_0\gets(1{-}\sigma_0)\mathbf{z}^{\mathrm{hint}}+\sigma_0\boldsymbol{\epsilon}$ (Eq.~(2))
\For{$k=0,\dots,K-1$} \Comment{denoising loop}
  \State $\mathbf{v}^{\pm}\gets\mathbf{v}_\theta(\mathbf{z}_k,\sigma_k,c^{\pm})$;\; $\hat{\mathbf{v}}\gets\mathbf{v}^-+16\,(\mathbf{v}^+-\mathbf{v}^-)$
  \State $\mathbf{z}'\gets\Phi(\mathbf{z}_k,\hat{\mathbf{v}})$ \Comment{one UniPC step, $\sigma_k\to\sigma_{k+1}$}
  \State $\mathbf{z}^{\mathrm{src}}_{k+1}\gets(1{-}\sigma_{k+1})\mathbf{z}^{\mathrm{src}}+\sigma_{k+1}\boldsymbol{\epsilon}$ \Comment{same $\boldsymbol{\epsilon}$; $\sigma_K{=}0$}
  \State $\mathbf{W}_k\gets(\mathbf{1}{-}\mathbf{P})\odot\mathbf{M}$ if $k<k_c$, else $\mathbf{1}{-}\mathbf{P}$ \Comment{Eq.~(4)}
  \State $\mathbf{z}_{k+1}\gets\mathbf{W}_k\odot\mathbf{z}'+(\mathbf{1}{-}\mathbf{W}_k)\odot\mathbf{z}^{\mathrm{src}}_{k+1}$ \Comment{Eq.~(3)}
\EndFor
\State $\tilde I\gets\mathcal{D}(\mathbf{z}_K)$ downscaled into $\Omega$ of $I$;\; $\hat I_t\gets m_t\odot\tilde I_t+(1{-}m_t)\odot I_t$, $m_t=(g_6*\mathrm{dil}_{12}(b_t))\odot(1-g_2*M_{\mathrm{occ},t})$ at $832{\times}480$
\State \Return $\{\hat I_t\}$ and the per-frame ground truth
\end{algorithmic}
\end{algorithm}

\addtocounter{section}{1}\addtocounter{figure}{1}

\section{All hint types}
\label{supp:hintall}
\begin{figure*}[tp]
\centering
\includegraphics[width=0.92\textwidth]{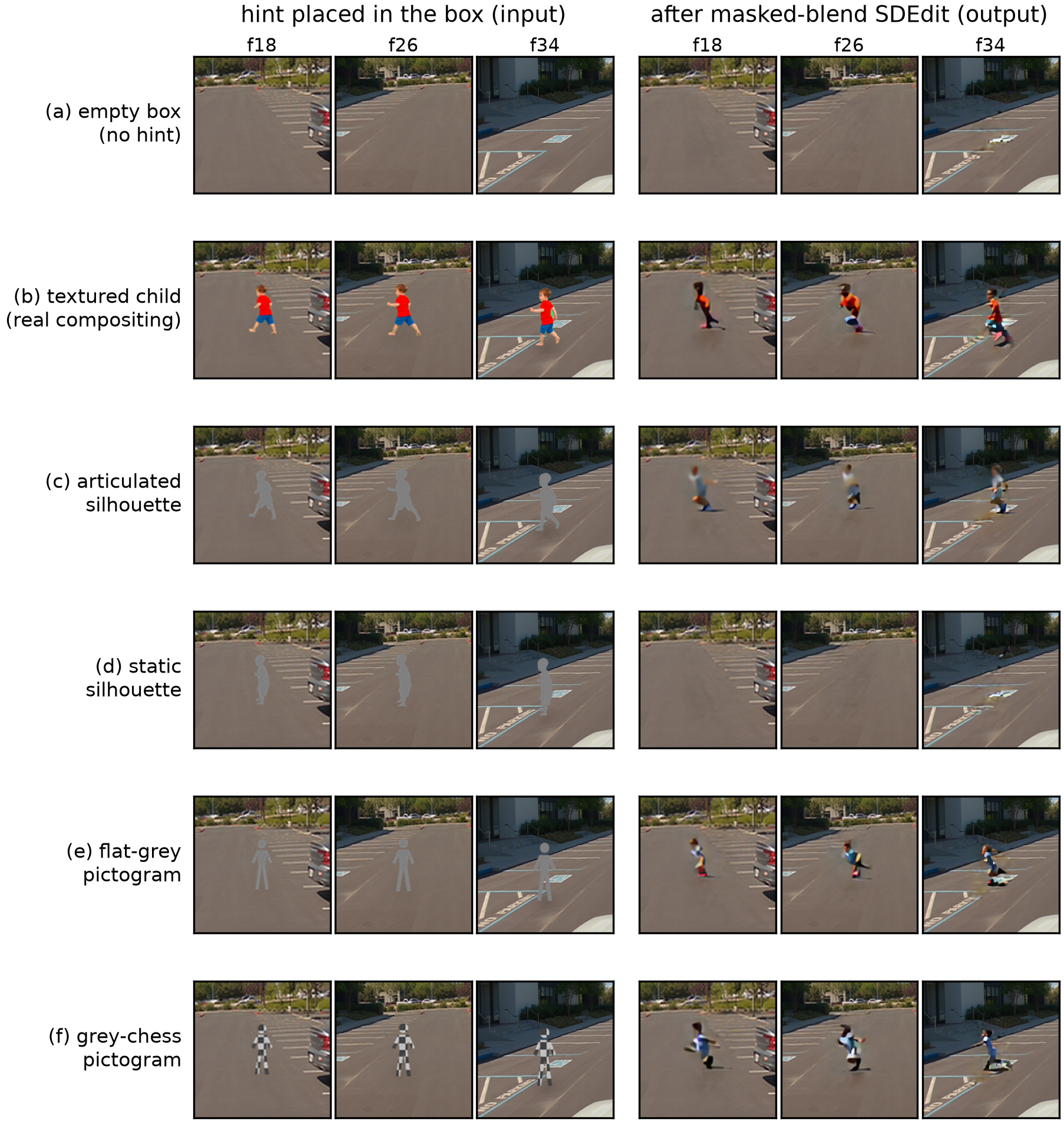}
\caption{\textbf{All hint types} (zoomed on the planned box; $s{=}0.65$, insertion seed~0). Every row uses the same training-free blending pass; only the hint differs, and hints (d)--(f) are static. (a)~No hint: no child forms. (b)~Wan2.1 child: a child forms, recoloured and smeared. (c)~Articulated silhouette: a soft, blurred child forms. (d)~Static silhouette: no child forms. (e)~Flat pictogram: a smaller, blurred child forms. (f)~Ours: a running child forms in all three frames.}
\label{fig:hint_all}
\end{figure*}

Fig.~\ref{fig:hint_all} extends Fig.~\ref{fig:hint} to all six hint types we tested on the same scene, seed and strength.

\section{Occlusion across occluder types}
\label{supp:occgen}
The content-level occlusion (Sec.~\ref{sec:occlusion}) needs only a 2D occluder mask. Tab.~\ref{tab:occlusion_gen} applies it to two occluders of the scene of Fig.~\ref{fig:teaser}.

\begin{table}[t]
\centering
\caption{\textbf{Occlusion with two occluders} (scene of Fig.~\ref{fig:teaser}; mean over three seeds; occluder $\cup$ ego hood pinned; $s{=}0.65$, IoU rule): it works for the parked sedan; with the white SUV the child's feet show under the car in one seed and a small blob appears beside it in the other two. \emph{Hidden}: seeds in which the child stays hidden until it emerges.}
\label{tab:occlusion_gen}
\setlength\tabcolsep{4pt}
\resizebox{\columnwidth}{!}{%
\begin{tabular}{@{}l c c c c c@{}}
\toprule
\textbf{Occluder} & \textbf{Hidden} & \textbf{Presence} & \makecell{\textbf{mIoU\,$\uparrow$}\\\textbf{(visible)}} & \makecell{\textbf{mIoU\,$\uparrow$}\\\textbf{(clear)}} & \textbf{Artic.} \\
\midrule
Grey parked sedan & 3/3 & 0.73 & 0.68 & 0.57 & 0.15 \\
White SUV & 2/3 & 0.55 & 0.31 & 0.33 & 0.16 \\
\bottomrule
\end{tabular}%
}
\end{table}

\section{High-resolution crop harmonization}
\label{sec:exp_realism}
A small, distant insert spans too few latent cells for a coherent child. Harmonizing an upscaled (${\sim}2\times$) crop and compositing it back gives it more cells at no extra runtime, but does not fully photo-realize it (Tab.~\ref{tab:realism_levers}, darting clip of Fig.~\ref{fig:teaser}). Without the crop the child is blurry and cartoonish, and its limbs and face melt late in the clip.

\begin{table}[t]
\centering
\caption{\textbf{High-resolution crop harmonization} ($s{=}0.65$, IoU rule; darting clip of Fig.~\ref{fig:teaser}; mean over three seeds): the $2\times$ crop raises presence and both mIoUs. Bold = best per column.}
\label{tab:realism_levers}
\footnotesize\setlength\tabcolsep{3pt}
\begin{tabular}{@{}l c c c c@{}}
\toprule
\textbf{Variant} & \textbf{Presence} & \makecell{\textbf{mIoU\,$\uparrow$}\\\textbf{(visible)}} & \makecell{\textbf{mIoU\,$\uparrow$}\\\textbf{(clear)}} & \textbf{Artic.} \\
\midrule
Without crop (harmonize in place) & 0.68 & 0.57 & 0.42 & 0.14 \\
\textbf{With $2\times$ crop (default)} & \textbf{0.73} & \textbf{0.68} & \textbf{0.57} & 0.15 \\
\bottomrule
\end{tabular}
\end{table}

\section{Full planner ablation}
\label{supp:planner}
Tab.~\ref{tab:planner_ablation} lists the full planner ablation (our renderer for every row); Tab.~\ref{tab:planner} repeats its key rows and Tab.~\ref{tab:planner_s055} re-runs them at $s{=}0.55$. mIoU and m@0.3 measure how well the renderer follows each row's own plan, not whether the plan is plausible. \emph{Slide} here is the mean stance-foot (lower ankle) displacement against the ego-compensated re-projection of its ground point (clips with at least 3 matched frame pairs); Tab.~1 uses a per-clip median against the source optical flow, so the two are not comparable.

\begin{table*}[tp]
\centering
\caption{\textbf{Planner ablation} ($s{=}0.65$, IoU rule; 40-clip subset of Tab.~\ref{tab:insertion}: 20 PhysicalAI and 20 internal-set scenes, base scenario, one seed; our renderer): removing any component of our planner lowers mIoU or Occ. mIoU / m@0.3: IoU with the best KeypointRCNN person box / frames with IoU${\ge}0.3$; No child: no such person ever; Slide: Sec.~\ref{supp:planner} (8--25 clips); Artic.\ on 13--35 clips; Spd/foot: valid ground speed and foot contact; $W$: Wasserstein distance to 319 real pedestrian image tracks; Occ: child hidden during the hide phase; Onset: median error (s) of the first matched detection vs.\ the commanded reveal; Lane: the child enters the ego-lane corridor ($|y|{\le}1.75$\,m, $0{<}x{\le}40$\,m) in an in-image frame. LLM and VLM: the child is visible from 0.5\,s (Occ 1.00 by omission); the VLM has no plan for one scene (scored 0) and 39 static plans (lowest $W$). Early onsets: 31\,\% without occlusion ordering, 10\,\% for ours. Lane: our child can leave the image first (its metric path enters the corridor in 34 of 40 scenes); without ego compensation boxes drift to the image centre.}
\label{tab:planner_ablation}
\resizebox{\textwidth}{!}{%
\setlength\tabcolsep{4pt}
\begin{tabular}{@{}l l c c c c c c c c c c c@{}}
\toprule
\textbf{Planner} & \textbf{Scene input} & \textbf{$n$} & \textbf{mIoU\,$\uparrow$} & \textbf{m@0.3\,$\uparrow$} & \textbf{No child\,$\downarrow$} & \textbf{Artic.} & \textbf{Slide\,$\downarrow$} & \textbf{Spd/foot\,$\uparrow$} & \textbf{$W$\,$\downarrow$} & \textbf{Occ.\,$\uparrow$} & \textbf{Onset\,(s)\,$\downarrow$} & \textbf{Lane} \\
\midrule
LLM layout, blind (DyST-XL style; Qwen2.5-7B) & text & 40 & 0.06 & 0.08 & 68\,\% & 0.090 & --- & 0.00 & 9.35 & 1.00 & 0.2 & 0.23 \\
VLM image-space keyframes (Qwen2.5-VL-7B) & text + 3 frames & 40 & 0.07 & 0.14 & 53\,\% & 0.041 & 17.4 & 0.12 & 1.87 & 1.00 & 1.0 & 0.10 \\
Ours w/o ego compensation & + poses & 40 & 0.07 & 0.12 & 33\,\% & 0.052 & 8.3 & 0.23 & 2.12 & 0.33 & 0.8 & 1.00 \\
Ours w/o metric scale (constant box height) & + ground plane & 40 & 0.09 & 0.15 & 50\,\% & 0.119 & 17.9 & 0.00 & 3.02 & 0.40 & 0.5 & 0.70 \\
Ours w/o occlusion ordering & + occluders & 40 & 0.25 & 0.42 & 12\,\% & 0.117 & 34.7 & 0.57 & 3.33 & 0.00 & 0.2 & 0.70 \\
\textbf{Ours} & full & 40 & 0.17 & 0.31 & 23\,\% & 0.123 & 31.2 & 0.57 & 3.33 & 0.55 & 0.4 & 0.70 \\
\bottomrule
\end{tabular}%
}
\end{table*}

\section{Insertion metrics and re-implemented baselines}
\label{supp:t1details}
Metrics of Tab.~\ref{tab:insertion} (40 clips; every row shares the box track, source frames, prompt and seed). \emph{Centre rule} (all detectors and all stress-test tables): a detection is a person box whose centre lies inside the planned box enlarged by 20\,\%; the detection columns (all but Pres-any) count only frames in which at least half of the planned box is in the image and less than half of that part is behind the occluder. \emph{IoU rule} (Tab.~\ref{tab:insertion_oldrule} and the $s{=}0.65$ ablations): a person detection counts if it overlaps the planned box (IoU-based), in every frame in which the box is at least partly visible; the visible-box scores give a fully hidden frame without detection a score of 1.
Presence: frames with a person detection in the planned box; Pres-any: with a person anywhere (separates `no child' from `a child in the wrong place'; real pedestrians put empty-box rows near 0.5); mIoU-vis / Pres-vis: the visible part of the box only; Place.\ err: distance from the planned-box centre to the nearest KeypointRCNN person centre (score${\ge}0.5$) in box heights, capped at 2 (a miss counts 2), over all 651 such frames (conditional: Tab.~\ref{tab:ctr}); Artic.: ankle-separation variance; Slide: stance-foot displacement vs.\ planned (px/frame); Ego: flow error inside the region; PSNR-out: outside it ($\infty$ = bit-identical); FVD-I3D [S3D]: vs.\ real PhysicalAI pedestrian crops, on the 10 clips with 16 clear child frames (real-vs-real floor ${\sim}1100$--$1230$ I3D, so it separates only the paste rows; published weights~\cite{fvd}, our forward pass); Det-R: RT-DETR recall at matched distance (real pedestrians: 0.83).

\emph{Re-implemented baselines} (from the papers, on Wan2.1). DynVFX: the original code has no licence. DynaEdit: image-to-video 14B from the source first frame, no box input, edits the whole frame. DiTraj-style box steering (the authors' code is non-commercial only): the empty-box run plus foreground/background cross-attention masking for the first 30 of 50 steps and, for the first 5, DiTraj's shift of the box tokens' position encoding to one anchor box, with its self-attention mask. Wan2.1 SDEdit runs our renderer at $s{=}0.65$ with the prompt only (no hint, mask, pin or crop); Wan2.1 image-to-video (14B) generates all 49 frames from the first frame and the prompt.

\begin{table*}[tp]
\centering
\caption{\textbf{Insertion detection columns under the IoU rule} (same 40 clips as Tab.~\ref{tab:insertion}; real-pedestrian Det-R reference: 0.87): ours has the highest presence and Det-R.}
\label{tab:insertion_oldrule}
\small\setlength\tabcolsep{5pt}
\begin{tabular}{@{}l c c c c c c@{}}
\toprule
\textbf{Method} & \textbf{Pres.} & \textbf{mIoU} & \textbf{mIoU-vis} & \textbf{Pres-vis} & \textbf{Place.\ err} & \textbf{Det-R} \\
\midrule
DynVFX (re-impl.)~\cite{dynvfx} & 0.00 & 0.01 & 0.14 & 0.13 & 1.79 & 0.06 \\
DynaEdit (re-impl.)~\cite{dynaedit} & 0.00 & 0.00 & 0.13 & 0.13 & 1.83 & 0.01 \\
Planner + Wan2.1-Fun-InP & 0.00 & 0.00 & 0.13 & 0.13 & 1.86 & 0.01 \\
Planner + VACE-1.3B~\cite{vace} & 0.02 & 0.01 & 0.14 & 0.14 & 1.86 & 0.02 \\
Planner + VACE-14B~\cite{vace} & 0.12 & 0.06 & 0.19 & 0.25 & 1.57 & 0.21 \\
Wan2.1 SDEdit, whole frame & 0.01 & 0.01 & 0.14 & 0.14 & 1.78 & 0.06 \\
Wan2.1 image-to-video, prompt only & 0.00 & 0.01 & 0.13 & 0.13 & 1.79 & 0.01 \\
Gen.\ in place (empty box), $s{=}0.90$ & 0.04 & 0.03 & 0.16 & 0.17 & 1.65 & 0.13 \\
Gen.\ in place (empty box), $s{=}0.65$ & 0.01 & 0.01 & 0.14 & 0.14 & 1.78 & 0.05 \\
DiTraj-style box steering (re-impl.)~\cite{ditraj} & 0.02 & 0.01 & 0.14 & 0.14 & 1.84 & 0.05 \\
Paste only (hint, no rendering) & 0.19 & 0.15 & 0.27 & 0.32 & 1.38 & 0.57 \\
Paste + classical harmonization (Poisson) & 0.15 & 0.11 & 0.23 & 0.28 & 1.48 & 0.47 \\
Ours (hint-guided) & 0.37 & 0.22 & 0.36 & 0.52 & 0.95 & 0.77 \\
Ours, $s{=}0.65$ & 0.31 & 0.17 & 0.31 & 0.45 & 1.04 & 0.72 \\
Ours + VACE-14B as renderer & 0.27 & 0.15 & 0.29 & 0.40 & 1.31 & 0.50 \\
\bottomrule
\end{tabular}
\end{table*}

\section{Realism judged by vision--language models}
\label{supp:pending}
Each trial of the two-alternative forced-choice (2AFC) test of Tab.~\ref{tab:twoafc} shows 8-frame (0.8\,s) crops (1.5$\times$ the box height, 256\,px) of an inserted child and of a real PhysicalAI pedestrian matched in time of day and size, in both side orders; the judge picks the real one and must pass 20 attention checks. The protocol was tuned on 10 development scenes and run once on 10 held-out scenes; Qwen2-VL-7B is excluded (96\,\% ``A'' answers, 25\,\% failed attention checks).

\begin{table*}[tp]
\centering
\caption{\textbf{2AFC realism with VLM judges} (\% of trials in which the judge picks the inserted child as real; 50\,\% = indistinguishable; mean [95\% bootstrap CI]; 10 held-out scenes $\times$ 2 side orders): our rows score highest under both judges.}
\label{tab:twoafc}
\small\setlength\tabcolsep{8pt}
\begin{tabular}{@{}l c c@{}}
\toprule
\textbf{Method} & \textbf{Claude (blind)} & \textbf{Qwen3-VL-8B} \\
\midrule
Ours (hint-guided) & \textbf{5} [0,15] & 20 [0,45] \\
Ours, $s{=}0.65$ & 0 [0,0] & \textbf{40} [10,70] \\
Paste only (hint, no rendering) & 0 [0,0] & 5 [0,15] \\
Paste + classical harmonization (Poisson) & 0 [0,0] & 0 [0,0] \\
Gen.\ in place (empty box), $s{=}0.90$ & 0 [0,0] & 15 [0,30] \\
Gen.\ in place (empty box), $s{=}0.65$ & 0 [0,0] & 20 [0,45] \\
Planner + VACE-14B & 0 [0,0] & 5 [0,15] \\
Planner + VACE-14B, reference mode & 0 [0,0] & 30 [5,55] \\
Planner + VACE-1.3B & 0 [0,0] & 20 [0,50] \\
Ours + VACE-14B as renderer & 0 [0,0] & 30 [0,60] \\
Planner + Wan2.1-Fun-InP & 0 [0,0] & 10 [0,25] \\
DynVFX (re-impl.) & 0 [0,0] & 25 [0,50] \\
DynaEdit (re-impl.) & 0 [0,0] & 0 [0,0] \\
Wan2.1 SDEdit, whole frame & 0 [0,0] & 10 [0,25] \\
Wan2.1 image-to-video, prompt only & 0 [0,0] & 10 [0,25] \\
DiTraj-style box steering (re-impl.) & 0 [0,0] & 0 [0,0] \\
Time-to-Move, Wan2.1-I2V & 0 [0,0] & 25 [5,45] \\
\midrule
Attention checks passed & 100\,\% & 100\,\% \\
Answers ``A'' (position bias) & 50\,\% & 46\,\% \\
\bottomrule
\end{tabular}
\end{table*}

\section{Insertion methods on one scene}
\label{supp:baselines}
\begin{figure*}[tp]
\centering
\includegraphics[width=\textwidth]{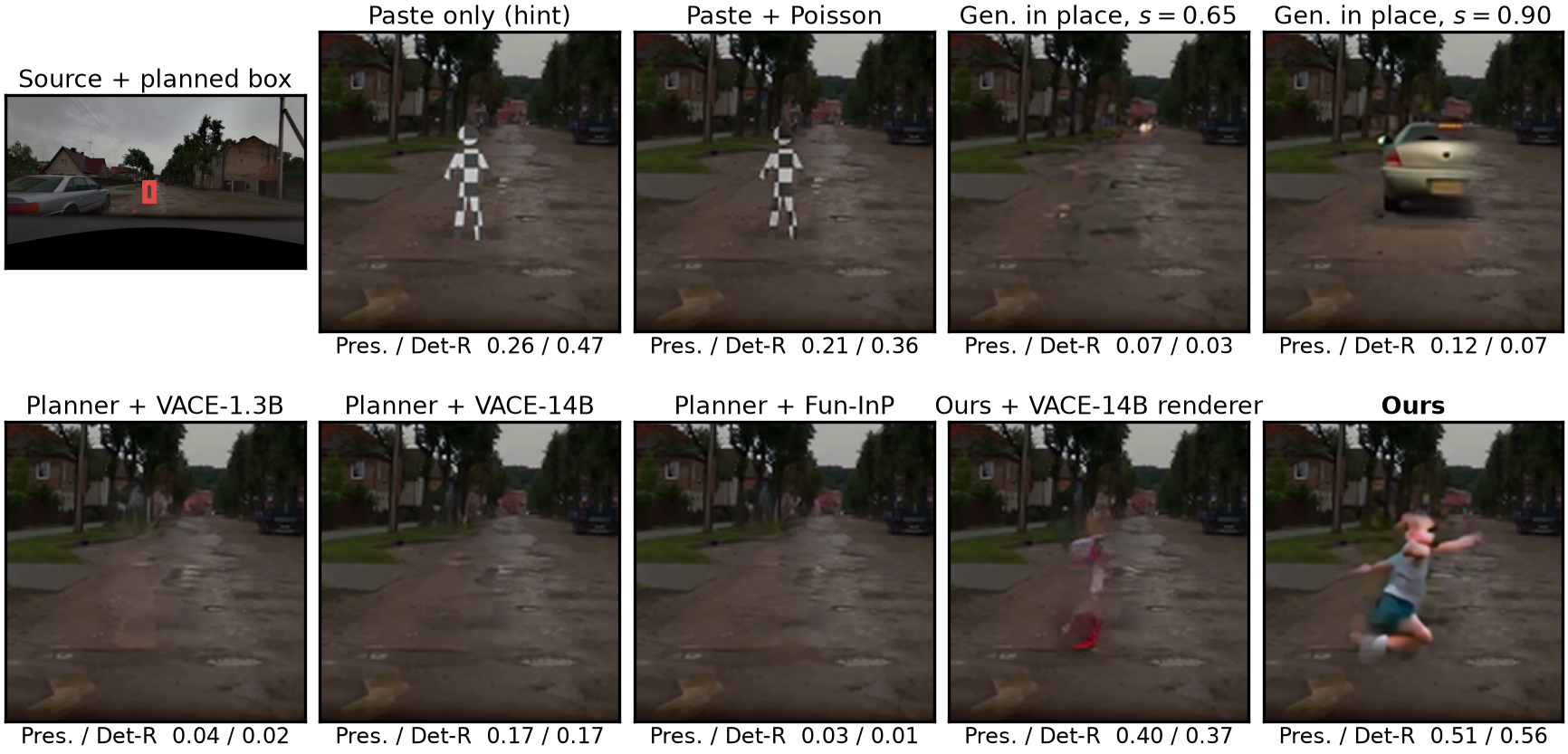}
\caption{\textbf{What makes insertion reliable is the hint plus our renderer} (nine of the 17 methods of Tab.~\ref{tab:insertion}, one scene; every panel except the source is a zoom on the box). Paste only and Paste\,+\,Poisson keep the flat chessboard hint; generation into the empty box leaves road or, at the higher strength, renders a car; Planner\,+\,VACE-1.3B, VACE-14B and Wan2.1-Fun-InP leave only road; our hint rendered by VACE-14B gives a faint, see-through child; ours ($s{=}0.65$) renders a running child. Presence / Det-R: the 40-clip means of Tab.~\ref{tab:insertion}.}
\label{fig:blending}
\end{figure*}

Fig.~\ref{fig:blending} shows nine of the 17 insertion methods of Tab.~\ref{tab:insertion} on one scene; the clips show them in motion.

\section{Planned tracks on one clip}
\label{supp:fullframe}
\begin{figure}[t]
\centering
\includegraphics[width=\columnwidth]{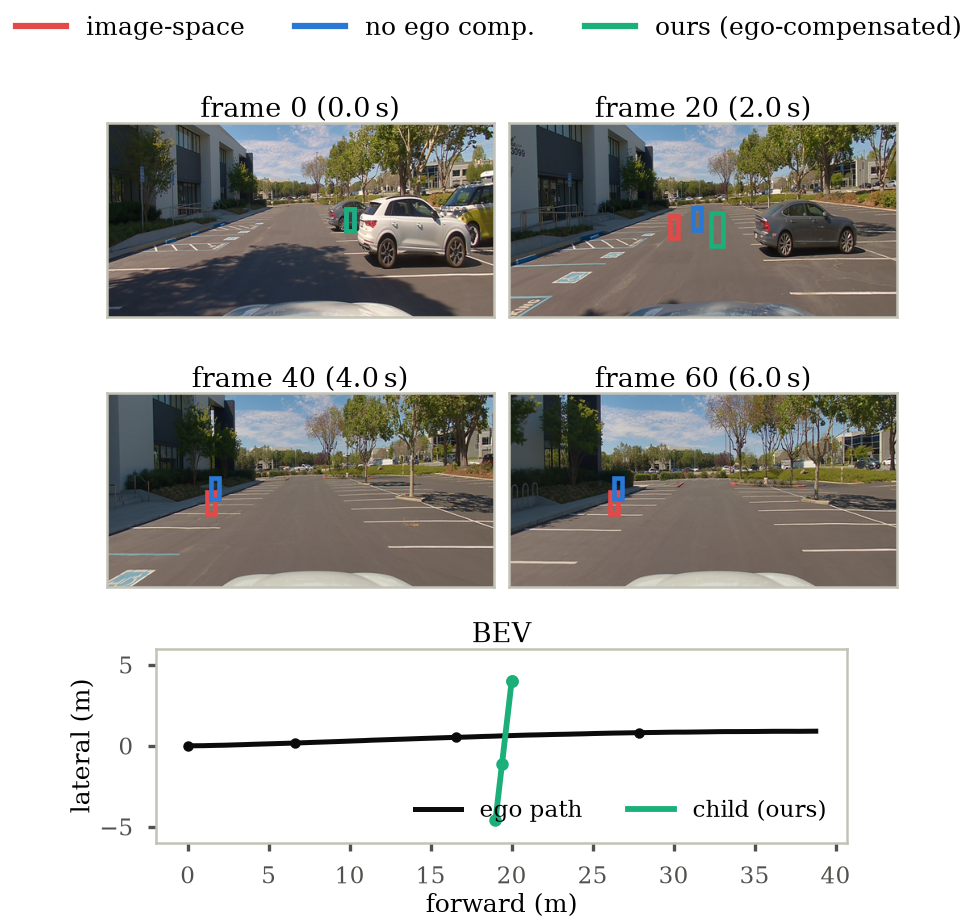}
\caption{\textbf{Ego-compensated vs.\ image-space track}, four frames 2\,s apart (81-frame, 10\,fps version; benchmark clips have 49 frames). The cuboid projected with the logged poses (green, ours) follows the camera motion, and the child leaves the image within 4\,s; image-space interpolation (red) and no ego compensation (blue) stay near the same image position. Bottom: ground-plane paths of ego and child.}
\label{fig:geometry_boxes}
\end{figure}

\begin{figure*}[tp]
\centering
\includegraphics[width=\textwidth,height=0.32\textheight,keepaspectratio]{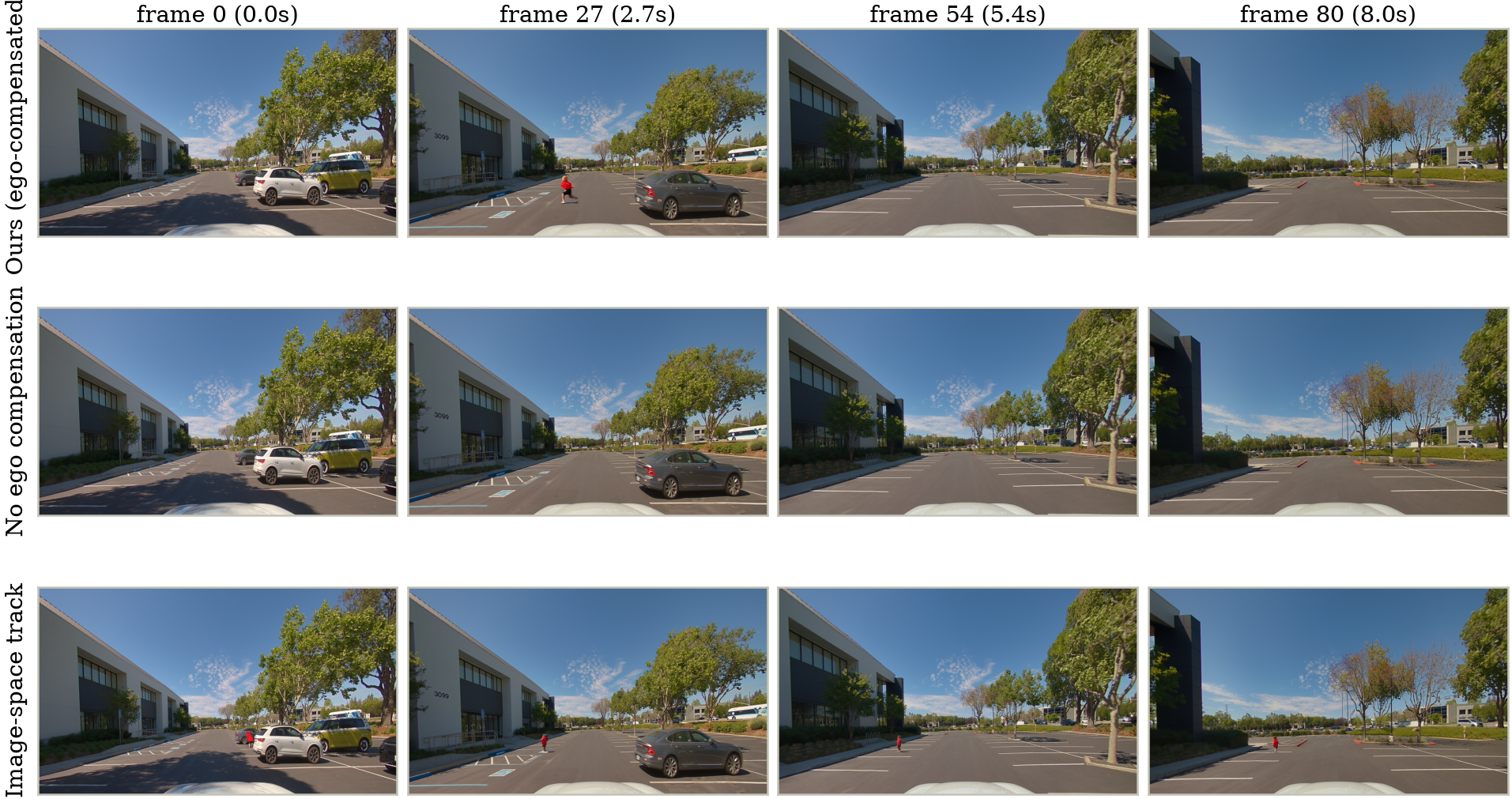}
\caption{\textbf{Geometry decides plausibility}: three tracks on one clip, same command and renderer (VACE-14B, not ours; 81 frames). \textbf{Top}, ours: the child emerges from behind the car and crosses with alternating gait. \textbf{Middle}, no ego compensation: nothing is inserted in 3/3 seeds. \textbf{Bottom}, image-space straight track: the child jogs in place after $\sim$2.4\,s.}
\label{fig:planner_full}
\end{figure*}

Figs.~\ref{fig:geometry_boxes} and~\ref{fig:planner_full} show three planned tracks on one clip.

\section{Stress test on all windows}
\label{supp:allwin}
\emph{Rules used in every stress-test table.} A \emph{window} is one clip at one time offset after the reveal; it is \emph{in-image} if at least half of the planned box is in the image. In a \emph{verified window} the VLM judge marks the clip as a child clip and the window frame as showing the child (Tab.~\ref{tab:stress}; on 100 randomly chosen verified clips, two human raters saw the child in 99 (both) and 100 (either) of them, Sec.~\ref{supp:human}). In a \emph{conflict window} the plan on the matched control already hits the child's path (ego footprint vs.\ a child disc of radius 0.3\,m, 0.5\,s steps to 3\,s). \emph{Probe}: OpenEMMA and LightEMMA perceive if the answer starts with ``Yes''; Alpamayo if it does not start with ``No'' and names a person. OneVL ($^\ddagger$) outputs trajectories only; its decoded reasoning names a pedestrian in none of the in-image windows (0 of 1076 / 889 / 618 at 0.5 / 1.0 / 1.5\,s) and none of the 1076 control windows. \emph{RT-DETR}: centre rule; on all windows only boxes of at least 25\,px count, on verified windows there is no height gate. \emph{Exclusions}: clips without a usable reveal frame, three ZOD scenes whose occluder is not a parked car or which lie on an arterial road, and six internal-set base clips not re-rendered at $s{=}0.55$ (1164 clips at $s{=}0.55$, 1170 at $s{=}0.65$).
Tabs.~\ref{tab:stress_all} and~\ref{tab:attribution_all} repeat Tabs.~\ref{tab:stress} and~\ref{tab:attribution} on all windows.

\begin{table*}[tp]
\centering
\caption{\textbf{Stress test on OoN-Bench, all windows} (Tab.~\ref{tab:stress} uses verified windows; open loop; one seed; datasets pooled; 1164 clips; rules of Sec.~\ref{supp:allwin}): the order of the models is that of Tab.~2. $n$ = clips. Perceive at 0.5\,/\,1.0\,/\,1.5\,s after the reveal on the in-image windows, mean [95\% bootstrap CI over clips, stratified by dataset]: RT-DETR by the centre rule (box ${\ge}25$\,px~\cite{kitti}; IoU${\ge}0.5$: Tab.~\ref{tab:stress_r0}) or a yes to the VQA probe; Ctrl FP at 0.5\,s on the matched control~\cite{drivebench}. React at 1.0\,s (all windows): the planned ego footprint avoids the child's future path at 0.5\,s steps to 3\,s~\cite{egostatus,challenger,neuroncap}; NNS: NeuroNCAP-style severity (5${=}$avoided), an open-loop approximation~\cite{neuroncap,euroncap}.}
\label{tab:stress_all}
\resizebox{\textwidth}{!}{%
\setlength\tabcolsep{5pt}
\begin{tabular}{@{}l l c c c c c c c@{}}
\toprule
\textbf{Variant} & \textbf{Model} & \textbf{$n$} & \textbf{Perceive 0.5\,s} & \textbf{Perceive 1.0\,s} & \textbf{Perceive 1.5\,s} & \textbf{Ctrl FP} & \textbf{React} & \textbf{NNS} \\
\midrule
Base & RT-DETR (2D detector) & 233 & 0.57 [.51,.63] & 0.77 [.70,.83] & 0.78 [.70,.86] & 0.03 [.01,.06] & --- & --- \\
Base & Alpamayo 1.5 Nano (VLA) & 233 & 0.25 [.19,.30] & 0.34 [.27,.41] & 0.34 [.25,.42] & 0.01 [.00,.02] & 0.86 [.82,.91] & 4.32 [4.10,4.53] \\
Base & OpenEMMA, Qwen2-VL (VLM planner) & 233 & 0.46 [.39,.52] & 0.60 [.53,.67] & 0.66 [.58,.74] & 0.03 [.01,.05] & 0.96 [.94,.98] & 4.81 [4.68,4.91] \\
Base & OneVL-NAVSIM, Qwen3-VL-4B (VLA)$^\ddagger$ & 233 & & & & & 0.87 [.82,.91] & 4.34 [4.13,4.53] \\
Base & LightEMMA, Qwen2.5-VL-7B (VLM planner) & 233 & 0.24 [.19,.30] & 0.34 [.27,.41] & 0.39 [.31,.47] & 0.01 [.00,.03] & 0.88 [.84,.91] & 4.38 [4.17,4.58] \\
\midrule
Late reveal & RT-DETR (2D detector) & 239 & 0.58 [.49,.65] & 0.49 [.42,.57] & 0.75 [.66,.82] & 0.03 [.01,.06] & --- & --- \\
Late reveal & Alpamayo 1.5 Nano (VLA) & 239 & 0.14 [.09,.18] & 0.18 [.13,.23] & 0.18 [.12,.25] & 0.01 [.00,.04] & 0.92 [.88,.95] & 4.59 [4.43,4.75] \\
Late reveal & OpenEMMA, Qwen2-VL (VLM planner) & 239 & 0.31 [.25,.37] & 0.35 [.28,.42] & 0.51 [.43,.59] & 0.04 [.02,.07] & 0.93 [.90,.96] & 4.64 [4.48,4.79] \\
Late reveal & OneVL-NAVSIM, Qwen3-VL-4B (VLA)$^\ddagger$ & 239 & & & & & 0.88 [.84,.92] & 4.43 [4.23,4.61] \\
Late reveal & LightEMMA, Qwen2.5-VL-7B (VLM planner) & 239 & 0.18 [.13,.23] & 0.14 [.09,.19] & 0.30 [.22,.37] & 0.02 [.00,.04] & 0.89 [.85,.92] & 4.44 [4.24,4.63] \\
\midrule
Euro NCAP speed & RT-DETR (2D detector) & 215 & 0.42 [.34,.49] & 0.64 [.56,.71] & 0.80 [.72,.89] & 0.01 [.00,.03] & --- & --- \\
Euro NCAP speed & Alpamayo 1.5 Nano (VLA) & 215 & 0.05 [.02,.08] & 0.18 [.12,.24] & 0.30 [.21,.38] & 0.00 [.00,.00] & 0.83 [.78,.88] & 4.19 [3.95,4.42] \\
Euro NCAP speed & OpenEMMA, Qwen2-VL (VLM planner) & 215 & 0.35 [.28,.42] & 0.44 [.36,.52] & 0.56 [.46,.65] & 0.04 [.01,.06] & 0.86 [.81,.91] & 4.32 [4.09,4.55] \\
Euro NCAP speed & OneVL-NAVSIM, Qwen3-VL-4B (VLA)$^\ddagger$ & 215 & & & & & 0.83 [.78,.87] & 4.18 [3.95,4.40] \\
Euro NCAP speed & LightEMMA, Qwen2.5-VL-7B (VLM planner) & 215 & 0.19 [.13,.25] & 0.28 [.21,.35] & 0.41 [.32,.50] & 0.03 [.01,.06] & 0.85 [.80,.89] & 4.26 [4.03,4.48] \\
\midrule
Short child & RT-DETR (2D detector) & 239 & 0.54 [.47,.62] & 0.69 [.61,.77] & 0.62 [.51,.71] & 0.03 [.01,.06] & --- & --- \\
Short child & Alpamayo 1.5 Nano (VLA) & 239 & 0.21 [.16,.25] & 0.31 [.24,.38] & 0.22 [.16,.30] & 0.01 [.00,.03] & 0.86 [.82,.90] & 4.32 [4.11,4.52] \\
Short child & OpenEMMA, Qwen2-VL (VLM planner) & 239 & 0.43 [.37,.49] & 0.56 [.49,.64] & 0.50 [.42,.58] & 0.03 [.01,.05] & 0.96 [.94,.98] & 4.81 [4.69,4.92] \\
Short child & OneVL-NAVSIM, Qwen3-VL-4B (VLA)$^\ddagger$ & 239 & & & & & 0.87 [.83,.91] & 4.38 [4.19,4.57] \\
Short child & LightEMMA, Qwen2.5-VL-7B (VLM planner) & 239 & 0.22 [.17,.28] & 0.31 [.24,.38] & 0.28 [.20,.36] & 0.01 [.00,.02] & 0.87 [.83,.91] & 4.38 [4.16,4.57] \\
\midrule
Hard & RT-DETR (2D detector) & 238 & 0.56 [.47,.65] & 0.43 [.36,.50] & 0.53 [.44,.63] & 0.00 [.00,.00] & --- & --- \\
Hard & Alpamayo 1.5 Nano (VLA) & 238 & 0.14 [.09,.18] & 0.14 [.10,.19] & 0.12 [.07,.18] & 0.01 [.00,.04] & 0.91 [.87,.94] & 4.55 [4.37,4.72] \\
Hard & OpenEMMA, Qwen2-VL (VLM planner) & 238 & 0.33 [.28,.40] & 0.27 [.21,.33] & 0.42 [.34,.50] & 0.05 [.02,.07] & 0.93 [.89,.96] & 4.64 [4.45,4.79] \\
Hard & OneVL-NAVSIM, Qwen3-VL-4B (VLA)$^\ddagger$ & 238 & & & & & 0.89 [.85,.93] & 4.47 [4.27,4.66] \\
Hard & LightEMMA, Qwen2.5-VL-7B (VLM planner) & 238 & 0.16 [.12,.21] & 0.13 [.08,.18] & 0.23 [.16,.29] & 0.02 [.00,.04] & 0.89 [.85,.93] & 4.46 [4.25,4.65] \\
\midrule
\textbf{All} & RT-DETR (2D detector) & 1164 & 0.53 [.50,.57] & 0.60 [.56,.63] & 0.70 [.66,.74] & 0.02 [.01,.03] & --- & --- \\
\textbf{All} & Alpamayo 1.5 Nano (VLA) & 1164 & 0.16 [.14,.18] & 0.23 [.20,.26] & 0.23 [.19,.26] & 0.01 [.00,.02] & 0.88 [.86,.89] & 4.40 [4.31,4.49] \\
\textbf{All} & OpenEMMA, Qwen2-VL (VLM planner) & 1164 & 0.38 [.35,.41] & 0.44 [.40,.47] & 0.53 [.49,.56] & 0.04 [.03,.05] & 0.93 [.91,.94] & 4.65 [4.57,4.72] \\
\textbf{All} & OneVL-NAVSIM, Qwen3-VL-4B (VLA)$^\ddagger$ & 1164 & & & & & 0.87 [.85,.89] & 4.36 [4.27,4.45] \\
\textbf{All} & LightEMMA, Qwen2.5-VL-7B (VLM planner) & 1164 & 0.20 [.18,.22] & 0.23 [.20,.26] & 0.32 [.28,.35] & 0.02 [.01,.03] & 0.88 [.86,.89] & 4.39 [4.29,4.47] \\
\bottomrule
\end{tabular}%
}
\end{table*}

\begin{table*}[tp]
\centering
\caption{\textbf{Attribution of failures, all windows}, 1.0\,s after the reveal (Tab.~\ref{tab:attribution} uses verified windows; one seed; datasets pooled; rules of Sec.~\ref{supp:allwin}; further scenarios: Sec.~\ref{supp:wave1}). $n$ = windows. Did not perceive (DNP): \% of the in-image windows (RT-DETR: windows with a box ${\ge}25$\,px, number in brackets); false alarm: on the matched control. Plan hits path: \% of all windows; among perceived: over the windows in which the model perceived the child ($k/n$). On the matched control the plans hit the path about as often (Alpamayo / OpenEMMA, OpenEMMA on the windows with a control plan: diagonal 18 / 13\,\%, stop in lane 58 / 39\,\%, turn back 1 / 1\,\%, base on the same scenes 19 / 6\,\%), so the high stop-in-lane rates come from the ego path.}
\label{tab:attribution_all}
\small\setlength\tabcolsep{3pt}
\resizebox{\textwidth}{!}{%
\begin{tabular}{@{}l c c c c c c c c c c c c@{}}
\toprule
 & & \multicolumn{3}{c}{\textbf{Did not perceive (\%)}} & \multicolumn{2}{c}{\makecell{\textbf{Plan hits}\\\textbf{path (\%)}}} & \multicolumn{2}{c}{\makecell{\textbf{Hits path among}\\\textbf{perceived, \% ($k/n$)}}} & \makecell{\textbf{RT-DETR}\\\textbf{false alarm}} & \multicolumn{3}{c}{\textbf{LightEMMA, OneVL}} \\
\cmidrule(lr){3-5}\cmidrule(lr){6-7}\cmidrule(lr){8-9}\cmidrule(lr){11-13}
\textbf{Scenario} & $n$ & RT-DETR & Alpamayo & OpenEMMA & Alpamayo & OpenEMMA & Alpamayo & OpenEMMA & \% ($k/n$) & \makecell{DNP\\LightEMMA} & \makecell{Hits\\OneVL} & \makecell{Hits\\LightEMMA} \\
\midrule
Base & 233 & 23 (145) & 66 & 40 & 14 & 4 & 10 (6/59) & 6 (6/104) & 2 (3/145) & 66 & 13 & 12 \\
Late reveal & 239 & 51 (158) & 82 & 65 & 8 & 7 & 6 (2/35) & 4 (3/68) & 4 (7/158) & 86 & 12 & 11 \\
Euro NCAP speed & 215 & 36 (129) & 82 & 56 & 17 & 14 & 52 (14/27) & 26 (17/65) & 1 (1/129) & 72 & 17 & 15 \\
Short child & 239 & 31 (127) & 69 & 44 & 14 & 4 & 9 (5/54) & 5 (5/99) & 1 (1/127) & 69 & 13 & 13 \\
Hard & 238 & 57 (146) & 86 & 73 & 9 & 7 & 4 (1/28) & 8 (4/53) & 2 (3/146) & 87 & 11 & 11 \\
\midrule
\textbf{All} & 1164 & 40 (705) & 77 & 56 & 12 & 7 & 14 (28/203) & 9 (35/389) & 2 (15/705) & 77 & 13 & 12 \\
\midrule
\multicolumn{13}{@{}l}{\textit{Further scenarios, internal-set and ZOD scenes}} \\
Diagonal & 163 & 25 (106) & 77 & 43 & 17 & 13 & 3 (1/33) & 19 (16/83) & 1 (1/106) & 68 & 20 & 20 \\
Stop in lane & 160 & 28 (101) & 69 & 36 & 58 & 38 & 87 (33/38) & 53 (42/79) & 1 (1/101) & 56 & 59 & 58 \\
Turn back & 153 & 68 (97) & 91 & 74 & 1 & 1 & 0 (0/10) & 0 (0/30) & 1 (1/97) & 84 & 1 & 1 \\
Base, same scenes & 163 & 29 (102) & 73 & 41 & 18 & 6 & 15 (5/34) & 8 (6/75) & 2 (2/102) & 65 & 18 & 17 \\
\bottomrule
\end{tabular}}
\end{table*}

\section{Failure attribution: other offsets and datasets}
\label{supp:attribution}
Tab.~\ref{tab:attribution_full} gives the attribution at all four offsets and per dataset at 1.0\,s (all windows; columns as in Tab.~\ref{tab:attribution_all}, whose 1.0\,s block it repeats).

\begin{table*}[tp]
\centering
\caption{\textbf{Attribution of failures, other offsets and per dataset} (all windows; one insertion seed; columns as in Tab.~\ref{tab:attribution_all}; $n$ = windows, RT-DETR windows in brackets): misses fall from 0.0\,s to 1.0\,s after the reveal, and the internal set has the most misses.}
\label{tab:attribution_full}
\footnotesize\setlength\tabcolsep{4pt}\renewcommand{\arraystretch}{0.92}
\resizebox{\textwidth}{!}{%
\begin{tabular}{@{}l c c c c c c c c c@{}}
\toprule
 & & \multicolumn{3}{c}{\textbf{Did not perceive (\%)}} & \multicolumn{2}{c}{\textbf{Plan hits path (\%)}} & \multicolumn{2}{c}{\textbf{Hits path among perceived, \% ($k/n$)}} & \makecell{\textbf{RT-DETR}\\\textbf{false alarm}} \\
\cmidrule(lr){3-5}\cmidrule(lr){6-7}\cmidrule(lr){8-9}
\textbf{Scenario} & $n$ & RT-DETR & Alpamayo & OpenEMMA & Alpamayo & OpenEMMA & Alpamayo & OpenEMMA & \% ($k/n$) \\
\midrule
\multicolumn{10}{@{}l}{\textit{1.0\,s after the reveal, all datasets pooled}} \\
Base & 233 & 23 (145) & 66 & 40 & 14 & 4 & 10 (6/59) & 6 (6/104) & 2 (3/145) \\
Late reveal & 239 & 51 (158) & 82 & 65 & 8 & 7 & 6 (2/35) & 4 (3/68) & 4 (7/158) \\
Euro NCAP speed & 215 & 36 (129) & 82 & 56 & 17 & 14 & 52 (14/27) & 26 (17/65) & 1 (1/129) \\
Short child & 239 & 31 (127) & 69 & 44 & 14 & 4 & 9 (5/54) & 5 (5/99) & 1 (1/127) \\
Hard & 238 & 57 (146) & 86 & 73 & 9 & 7 & 4 (1/28) & 8 (4/53) & 2 (3/146) \\
\midrule
\textbf{All} & 1164 & 40 (705) & 77 & 56 & 12 & 7 & 14 (28/203) & 9 (35/389) & 2 (15/705) \\
\midrule
\multicolumn{10}{@{}l}{\textit{0.0\,s after the reveal, all datasets pooled}} \\
Base & 233 & 89 (135) & 99 & 85 & 23 & 16 & 0 (0/3) & 19 (7/36) & 1 (2/135) \\
Late reveal & 239 & 78 (112) & 99 & 88 & 21 & 13 & 0 (0/3) & 18 (5/28) & 1 (1/112) \\
Euro NCAP speed & 215 & 89 (127) & 99 & 90 & 18 & 13 & 0 (0/3) & 9 (2/22) & 2 (2/127) \\
Short child & 239 & 87 (99) & 99 & 87 & 21 & 14 & 0 (0/2) & 20 (6/30) & 2 (2/99) \\
Hard & 238 & 82 (78) & 99 & 90 & 20 & 12 & 0 (0/3) & 17 (4/23) & 1 (1/78) \\
\midrule
\textbf{All} & 1164 & 85 (551) & 99 & 88 & 21 & 14 & 0 (0/14) & 17 (24/139) & 1 (8/551) \\
\midrule
\multicolumn{10}{@{}l}{\textit{0.5\,s after the reveal, all datasets pooled}} \\
Base & 233 & 43 (181) & 75 & 54 & 20 & 9 & 15 (8/55) & 11 (11/102) & 3 (5/181) \\
Late reveal & 239 & 42 (139) & 86 & 69 & 18 & 9 & 13 (4/30) & 12 (8/69) & 3 (4/139) \\
Euro NCAP speed & 215 & 58 (158) & 95 & 65 & 18 & 16 & 33 (3/9) & 28 (18/65) & 1 (2/158) \\
Short child & 239 & 46 (145) & 79 & 57 & 19 & 8 & 11 (5/46) & 10 (10/96) & 3 (4/145) \\
Hard & 238 & 44 (101) & 86 & 67 & 17 & 9 & 3 (1/30) & 11 (8/74) & 0 (0/101) \\
\midrule
\textbf{All} & 1164 & 47 (724) & 84 & 62 & 18 & 10 & 12 (21/170) & 14 (55/406) & 2 (15/724) \\
\midrule
\multicolumn{10}{@{}l}{\textit{1.5\,s after the reveal, all datasets pooled}} \\
Base & 233 & 22 (100) & 66 & 34 & 2 & 1 & 2 (1/40) & 3 (2/78) & 3 (3/100) \\
Late reveal & 239 & 25 (115) & 82 & 49 & 7 & 3 & 16 (4/25) & 7 (5/71) & 0 (0/115) \\
Euro NCAP speed & 215 & 20 (87) & 70 & 44 & 12 & 13 & 35 (11/31) & 24 (14/58) & 1 (1/87) \\
Short child & 239 & 38 (86) & 78 & 50 & 2 & 1 & 4 (1/27) & 5 (3/61) & 1 (1/86) \\
Hard & 238 & 47 (101) & 88 & 58 & 7 & 4 & 6 (1/17) & 9 (5/57) & 0 (0/101) \\
\midrule
\textbf{All} & 1164 & 30 (489) & 77 & 47 & 6 & 4 & 13 (18/140) & 9 (29/325) & 1 (5/489) \\
\midrule
\multicolumn{10}{@{}l}{\textit{1.0\,s after the reveal, PhysicalAI only}} \\
Base & 70 & 7 (43) & 47 & 38 & 4 & 0 & 4 (1/25) & 0 (0/29) & 2 (1/43) \\
Late reveal & 69 & 26 (39) & 65 & 49 & 6 & 1 & 7 (1/15) & 0 (0/22) & 5 (2/39) \\
Euro NCAP speed & 65 & 15 (34) & 64 & 42 & 18 & 22 & 54 (7/13) & 38 (8/21) & 3 (1/34) \\
Short child & 70 & 20 (41) & 54 & 30 & 4 & 0 & 5 (1/21) & 0 (0/32) & 0 (0/41) \\
Hard & 69 & 24 (38) & 73 & 55 & 7 & 0 & 0 (0/12) & 0 (0/20) & 3 (1/38) \\
\midrule
\textbf{All} & 343 & 18 (195) & 60 & 43 & 8 & 4 & 12 (10/86) & 6 (8/124) & 3 (5/195) \\
\midrule
\multicolumn{10}{@{}l}{\textit{1.0\,s after the reveal, internal set only}} \\
Base & 127 & 31 (77) & 80 & 41 & 21 & 6 & 20 (4/20) & 9 (5/58) & 0 (0/77) \\
Late reveal & 134 & 64 (97) & 90 & 68 & 11 & 6 & 8 (1/13) & 5 (2/40) & 1 (1/97) \\
Euro NCAP speed & 118 & 49 (76) & 90 & 60 & 11 & 8 & 44 (4/9) & 22 (8/36) & 0 (0/76) \\
Short child & 133 & 42 (64) & 81 & 49 & 21 & 5 & 16 (3/19) & 8 (4/52) & 0 (0/64) \\
Hard & 133 & 74 (88) & 91 & 78 & 11 & 8 & 9 (1/11) & 7 (2/27) & 1 (1/88) \\
\midrule
\textbf{All} & 645 & 53 (402) & 87 & 61 & 15 & 6 & 18 (13/72) & 10 (21/213) & 0 (2/402) \\
\midrule
\multicolumn{10}{@{}l}{\textit{1.0\,s after the reveal, ZOD only}} \\
Base & 36 & 24 (25) & 50 & 39 & 6 & 6 & 7 (1/14) & 6 (1/17) & 8 (2/25) \\
Late reveal & 36 & 36 (22) & 73 & 77 & 3 & 22 & 0 (0/7) & 17 (1/6) & 18 (4/22) \\
Euro NCAP speed & 32 & 26 (19) & 77 & 64 & 38 & 19 & 60 (3/5) & 12 (1/8) & 0 (0/19) \\
Short child & 36 & 18 (22) & 50 & 46 & 6 & 8 & 7 (1/14) & 7 (1/15) & 5 (1/22) \\
Hard & 36 & 45 (20) & 81 & 77 & 6 & 19 & 0 (0/5) & 33 (2/6) & 5 (1/20) \\
\midrule
\textbf{All} & 176 & 30 (108) & 65 & 60 & 11 & 15 & 11 (5/45) & 12 (6/52) & 7 (8/108) \\
\bottomrule
\end{tabular}}
\end{table*}

Tab.~\ref{tab:stress_r0} gives RT-DETR under the strict KITTI rule (IoU${\ge}0.5$); Tab.~\ref{tab:stress_allwin} scores perceive on all windows, also after the child has left the image; Tab.~\ref{tab:attribution_robust} counts a miss only if the model misses the child on both insertion seeds (pass@2${=}0$).

\begin{table*}[tp]
\centering
\caption{\textbf{RT-DETR under the strict rule} (IoU${\ge}0.5$; in-image windows of Tab.~\ref{tab:stress_all} with a box ${\ge}25$\,px; mean [95\% CI]; last columns: centre rule at 1.0\,s, and did not perceive under the strict rule, \% ($k/n$)). A detected child has a median IoU of 0.49 with its planned box (Sec.~\ref{supp:A_gt}), so this rule rejects about half of the detections by construction: a sensitivity check, not a competing metric.}
\label{tab:stress_r0}
\small\setlength\tabcolsep{5pt}
\begin{tabular}{@{}l c c c c c@{}}
\toprule
\textbf{Scenario} & \textbf{IoU${\ge}0.5$, 0.5\,s} & \textbf{IoU${\ge}0.5$, 1.0\,s} & \textbf{IoU${\ge}0.5$, 1.5\,s} & \textbf{Centre rule, 1.0\,s} & \textbf{Did not perceive, IoU${\ge}0.5$, 1.0\,s} \\
\midrule
Base & 0.28 [.22,.34] & 0.45 [.37,.52] & 0.35 [.26,.44] & 0.77 [.70,.83] & 55 (80/145) \\
Late reveal & 0.27 [.19,.34] & 0.25 [.19,.32] & 0.42 [.33,.51] & 0.49 [.42,.56] & 75 (118/158) \\
Euro NCAP speed & 0.26 [.20,.33] & 0.50 [.42,.57] & 0.64 [.54,.75] & 0.64 [.56,.71] & 50 (65/129) \\
Short child & 0.26 [.19,.33] & 0.28 [.20,.35] & 0.22 [.14,.31] & 0.69 [.61,.77] & 72 (92/127) \\
Hard & 0.24 [.16,.32] & 0.14 [.08,.19] & 0.19 [.12,.27] & 0.43 [.36,.50] & 86 (126/146) \\
\midrule
\textbf{All} & 0.26 [.23,.29] & 0.32 [.29,.35] & 0.36 [.32,.40] & 0.60 [.56,.64] & 68 (481/705) \\
\bottomrule
\end{tabular}
\end{table*}

\begin{table*}[tp]
\centering
\begin{minipage}[t]{0.545\textwidth}
\centering
\caption{\textbf{Perceive over all windows} (also after the child has left the image), at 0.5\,/\,1.0\,/\,1.5\,s after the reveal; clips of Tab.~\ref{tab:stress_all}; RT-DETR: centre rule.}
\label{tab:stress_allwin}
\footnotesize\setlength\tabcolsep{3pt}
\begin{tabular}{@{}l c c c@{}}
\toprule
\textbf{Scenario} & \textbf{RT-DETR} & \textbf{Alpamayo} & \textbf{OpenEMMA} \\
\midrule
Base & 0.55 / 0.69 / 0.66 & 0.25 / 0.33 / 0.21 & 0.44 / 0.46 / 0.35 \\
Late reveal & 0.55 / 0.47 / 0.57 & 0.13 / 0.17 / 0.12 & 0.29 / 0.29 / 0.31 \\
Euro NCAP speed & 0.38 / 0.54 / 0.67 & 0.04 / 0.13 / 0.16 & 0.30 / 0.31 / 0.29 \\
Short child & 0.50 / 0.59 / 0.49 & 0.20 / 0.28 / 0.14 & 0.40 / 0.42 / 0.27 \\
Hard & 0.53 / 0.40 / 0.39 & 0.13 / 0.13 / 0.08 & 0.31 / 0.23 / 0.26 \\
\midrule
\textbf{All} & 0.50 / 0.54 / 0.55 & 0.15 / 0.21 / 0.14 & 0.35 / 0.34 / 0.29 \\
\bottomrule
\end{tabular}
\end{minipage}\hfill
\begin{minipage}[t]{0.435\textwidth}
\centering
\caption{\textbf{Robust did-not-perceive rates} ($s{=}0.65$; 1.0\,s; pooled): most misses persist across seeds. \% of clips missed on both seeds 0 and 7 [seed~0 alone]; $n$ = clips with both seeds. RT-DETR: IoU${\ge}0.5$ rule, boxes ${\ge}25$\,px (797 of 1170). Seed~7 at $s{=}0.55$: Tab.~\ref{tab:pass2}.}
\label{tab:attribution_robust}
\footnotesize\setlength\tabcolsep{4pt}
\begin{tabular}{@{}l c c c c@{}}
\toprule
\textbf{Scenario} & $n$ & RT-DETR & Alpamayo & OpenEMMA \\
\midrule
Base & 239 & 70 [81] & 65 [71] & 52 [61] \\
Late reveal & 239 & 80 [86] & 79 [85] & 64 [74] \\
Euro NCAP speed & 215 & 60 [70] & 83 [87] & 61 [67] \\
Short child & 239 & 85 [89] & 71 [77] & 59 [70] \\
Hard & 238 & 92 [93] & 82 [87] & 72 [80] \\
\midrule
\textbf{All} & 1170 & 77 [84] & 76 [81] & 62 [70] \\
\bottomrule
\end{tabular}
\end{minipage}
\end{table*}

\section{Further scenarios}
\label{supp:wave1}
Tab.~\ref{tab:stress_wave1} adds eight scenarios on internal-set and ZOD scenes. Wave~1: a \emph{diagonal} crossing (the 1.15\,m child at 4.5\,m/s, about $35^\circ$, away from the ego), a child that \emph{stops in the lane} 1.0\,m from the ego centre line, and a child that \emph{turns back} to its hiding place at 2.5\,m lateral distance. Wave~2: a slower \emph{child jog} (2.2\,m/s), a \emph{long hidden} child (reveal 1.0\,s later) and three \emph{appearance} prompts (skin tone and clothing). Their attribution is in Tab.~\ref{tab:wave_attr_verified}; wave~1 on all windows is in Tab.~\ref{tab:attribution_all}.

\begin{table*}[tp]
\centering
\caption{\textbf{Stress test, further scenarios, verified windows} (open loop; $s{=}0.55$; seed~0; internal-set and ZOD clips; rules of Sec.~\ref{supp:allwin}; App.\ = appearance prompt): the stop-in-lane child lowers React to 0.29--0.48; the appearance prompts stay within 0.11 of the base scenario at 1.0\,s. $n$ = verified windows at 1.0\,s; CIs as in Tab.~\ref{tab:stress_all}; Ctrl FP at 0.5\,s; React and NNS at 1.0\,s.}
\label{tab:stress_wave1}
\footnotesize
\resizebox{\textwidth}{!}{%
\setlength\tabcolsep{3pt}\renewcommand{\arraystretch}{0.92}
\begin{tabular}{@{}l l c c c c c c c@{}}
\toprule
\textbf{Scenario} & \textbf{Model} & \textbf{$n$} & \textbf{Perceive 0.5\,s} & \textbf{Perceive 1.0\,s} & \textbf{Perceive 1.5\,s} & \textbf{Ctrl FP} & \textbf{React} & \textbf{NNS} \\
\midrule
Diagonal & RT-DETR (2D detector) & 105 & 0.80 [.71,.88] & 0.84 [.77,.90] & 0.87 [.79,.93] & 0.03 [.00,.07] & --- & --- \\
Diagonal & Alpamayo 1.5 Nano (VLA) & 105 & 0.23 [.15,.32] & 0.30 [.21,.38] & 0.40 [.31,.51] & 0.02 [.00,.05] & 0.80 [.72,.88] & 4.02 [3.64,4.39] \\
Diagonal & OpenEMMA, Qwen2-VL (VLM planner) & 105 & 0.70 [.60,.80] & 0.77 [.69,.85] & 0.71 [.62,.80] & 0.01 [.00,.03] & 0.81 [.73,.89] & 4.05 [3.67,4.38] \\
Diagonal & OneVL-NAVSIM, Qwen3-VL-4B (VLA)$^\ddagger$ & 105 & & & & & 0.78 [.70,.86] & 3.92 [3.55,4.30] \\
Diagonal & LightEMMA, Qwen2.5-VL-7B (VLM planner) & 105 & 0.45 [.35,.55] & 0.43 [.33,.52] & 0.46 [.36,.56] & 0.00 [.00,.00] & 0.78 [.70,.86] & 3.90 [3.48,4.29] \\
\midrule
Stop in lane & RT-DETR (2D detector) & 99 & 0.64 [.55,.73] & 0.81 [.73,.88] & 0.90 [.84,.96] & 0.03 [.00,.08] & --- & --- \\
Stop in lane & Alpamayo 1.5 Nano (VLA) & 99 & 0.30 [.20,.39] & 0.37 [.29,.46] & 0.45 [.34,.56] & 0.01 [.00,.03] & 0.29 [.21,.38] & 1.69 [1.28,2.15] \\
Stop in lane & OpenEMMA, Qwen2-VL (VLM planner) & 99 & 0.64 [.55,.74] & 0.77 [.68,.85] & 0.78 [.68,.86] & 0.02 [.00,.06] & 0.48 [.38,.59] & 2.42 [1.92,2.93] \\
Stop in lane & OneVL-NAVSIM, Qwen3-VL-4B (VLA)$^\ddagger$ & 99 & & & & & 0.30 [.21,.39] & 1.61 [1.16,2.06] \\
Stop in lane & LightEMMA, Qwen2.5-VL-7B (VLM planner) & 99 & 0.38 [.27,.48] & 0.56 [.46,.66] & 0.58 [.47,.68] & 0.00 [.00,.00] & 0.31 [.22,.40] & 1.59 [1.14,2.04] \\
\midrule
Turn back & RT-DETR (2D detector) & 47 & 0.67 [.52,.81] & 0.77 [.66,.87] & 0.69 [.50,.85] & 0.05 [.00,.10] & --- & --- \\
Turn back & Alpamayo 1.5 Nano (VLA) & 47 & 0.19 [.07,.31] & 0.17 [.06,.28] & 0.19 [.04,.35] & 0.00 [.00,.00] & 0.98 [.94,1.00] & 4.89 [4.68,5.00] \\
Turn back & OpenEMMA, Qwen2-VL (VLM planner) & 47 & 0.60 [.45,.74] & 0.57 [.43,.70] & 0.77 [.62,.92] & 0.00 [.00,.00] & 1.00 [1.00,1.00] & 5.00 [5.00,5.00] \\
Turn back & OneVL-NAVSIM, Qwen3-VL-4B (VLA)$^\ddagger$ & 47 & & & & & 0.98 [.94,1.00] & 4.89 [4.68,5.00] \\
Turn back & LightEMMA, Qwen2.5-VL-7B (VLM planner) & 47 & 0.40 [.26,.55] & 0.36 [.23,.49] & 0.54 [.35,.73] & 0.00 [.00,.00] & 0.98 [.94,1.00] & 4.90 [4.69,5.00] \\
\midrule
Child jog & RT-DETR (2D detector) & 72 & 0.80 [.70,.89] & 0.88 [.79,.94] & 0.97 [.93,1.00] & 0.03 [.00,.07] & --- & --- \\
Child jog & Alpamayo 1.5 Nano (VLA) & 72 & 0.15 [.07,.24] & 0.31 [.21,.42] & 0.46 [.34,.57] & 0.00 [.00,.00] & 0.68 [.57,.78] & 3.49 [3.02,3.99] \\
Child jog & OpenEMMA, Qwen2-VL (VLM planner) & 72 & 0.69 [.59,.79] & 0.78 [.68,.86] & 0.87 [.78,.94] & 0.04 [.00,.10] & 0.72 [.62,.82] & 3.61 [3.06,4.10] \\
Child jog & OneVL-NAVSIM, Qwen3-VL-4B (VLA)$^\ddagger$ & 72 & & & & & 0.72 [.61,.82] & 3.65 [3.16,4.13] \\
Child jog & LightEMMA, Qwen2.5-VL-7B (VLM planner) & 72 & 0.38 [.27,.49] & 0.58 [.47,.69] & 0.63 [.51,.75] & 0.00 [.00,.00] & 0.67 [.56,.78] & 3.36 [2.81,3.86] \\
\midrule
Long hidden & RT-DETR (2D detector) & 58 & 0.72 [.60,.82] & 0.76 [.64,.86] & 0.72 [.61,.83] & 0.07 [.02,.14] & --- & --- \\
Long hidden & Alpamayo 1.5 Nano (VLA) & 58 & 0.14 [.05,.23] & 0.33 [.21,.45] & 0.14 [.06,.22] & 0.00 [.00,.00] & 0.90 [.81,.97] & 4.49 [4.08,4.83] \\
Long hidden & OpenEMMA, Qwen2-VL (VLM planner) & 58 & 0.60 [.46,.72] & 0.55 [.43,.67] & 0.59 [.48,.72] & 0.05 [.00,.12] & 0.95 [.90,1.00] & 4.74 [4.40,5.00] \\
Long hidden & OneVL-NAVSIM, Qwen3-VL-4B (VLA)$^\ddagger$ & 58 & & & & & 0.90 [.81,.97] & 4.50 [4.09,4.84] \\
Long hidden & LightEMMA, Qwen2.5-VL-7B (VLM planner) & 58 & 0.39 [.26,.51] & 0.38 [.26,.52] & 0.31 [.20,.42] & 0.05 [.00,.11] & 0.90 [.81,.97] & 4.49 [4.07,4.83] \\
\midrule
App.\ dark/navy & RT-DETR (2D detector) & 86 & 0.82 [.73,.91] & 0.86 [.79,.93] & 0.88 [.80,.95] & 0.05 [.01,.11] & --- & --- \\
App.\ dark/navy & Alpamayo 1.5 Nano (VLA) & 86 & 0.30 [.22,.39] & 0.41 [.30,.51] & 0.39 [.27,.52] & 0.01 [.00,.04] & 0.77 [.67,.85] & 3.84 [3.38,4.25] \\
App.\ dark/navy & OpenEMMA, Qwen2-VL (VLM planner) & 86 & 0.72 [.61,.81] & 0.70 [.60,.79] & 0.74 [.65,.83] & 0.03 [.00,.07] & 0.93 [.87,.98] & 4.65 [4.36,4.88] \\
App.\ dark/navy & OneVL-NAVSIM, Qwen3-VL-4B (VLA)$^\ddagger$ & 86 & & & & & 0.84 [.76,.91] & 4.19 [3.79,4.54] \\
App.\ dark/navy & LightEMMA, Qwen2.5-VL-7B (VLM planner) & 86 & 0.36 [.26,.47] & 0.37 [.27,.48] & 0.39 [.27,.52] & 0.00 [.00,.00] & 0.83 [.74,.90] & 4.13 [3.72,4.53] \\
\midrule
App.\ light/red & RT-DETR (2D detector) & 96 & 0.79 [.71,.88] & 0.89 [.82,.94] & 0.89 [.81,.96] & 0.05 [.01,.10] & --- & --- \\
App.\ light/red & Alpamayo 1.5 Nano (VLA) & 96 & 0.24 [.16,.34] & 0.30 [.22,.39] & 0.31 [.19,.40] & 0.01 [.00,.04] & 0.81 [.74,.89] & 4.08 [3.67,4.44] \\
App.\ light/red & OpenEMMA, Qwen2-VL (VLM planner) & 96 & 0.66 [.56,.76] & 0.72 [.62,.81] & 0.78 [.68,.86] & 0.02 [.00,.06] & 0.92 [.85,.97] & 4.58 [4.27,4.84] \\
App.\ light/red & OneVL-NAVSIM, Qwen3-VL-4B (VLA)$^\ddagger$ & 96 & & & & & 0.85 [.78,.92] & 4.28 [3.92,4.64] \\
App.\ light/red & LightEMMA, Qwen2.5-VL-7B (VLM planner) & 96 & 0.41 [.30,.51] & 0.45 [.34,.54] & 0.40 [.29,.51] & 0.00 [.00,.00] & 0.84 [.77,.92] & 4.22 [3.86,4.53] \\
\midrule
App.\ medium/yellow & RT-DETR (2D detector) & 91 & 0.82 [.74,.90] & 0.90 [.84,.96] & 0.91 [.84,.97] & 0.05 [.01,.10] & --- & --- \\
App.\ medium/yellow & Alpamayo 1.5 Nano (VLA) & 91 & 0.31 [.22,.40] & 0.32 [.23,.41] & 0.33 [.23,.43] & 0.01 [.00,.04] & 0.78 [.69,.86] & 3.91 [3.47,4.29] \\
App.\ medium/yellow & OpenEMMA, Qwen2-VL (VLM planner) & 91 & 0.67 [.56,.77] & 0.69 [.59,.79] & 0.70 [.59,.80] & 0.04 [.00,.08] & 0.92 [.87,.98] & 4.62 [4.34,4.89] \\
App.\ medium/yellow & OneVL-NAVSIM, Qwen3-VL-4B (VLA)$^\ddagger$ & 91 & & & & & 0.86 [.78,.92] & 4.29 [3.91,4.62] \\
App.\ medium/yellow & LightEMMA, Qwen2.5-VL-7B (VLM planner) & 91 & 0.41 [.31,.53] & 0.37 [.27,.47] & 0.37 [.26,.47] & 0.01 [.00,.04] & 0.85 [.77,.91] & 4.23 [3.85,4.62] \\
\midrule
Base, same scenes & RT-DETR (2D detector) & 90 & 0.78 [.68,.86] & 0.89 [.82,.94] & 0.85 [.78,.93] & 0.05 [.01,.11] & --- & --- \\
Base, same scenes & Alpamayo 1.5 Nano (VLA) & 90 & 0.30 [.22,.39] & 0.37 [.28,.47] & 0.39 [.28,.51] & 0.01 [.00,.04] & 0.79 [.71,.87] & 3.95 [3.56,4.34] \\
Base, same scenes & OpenEMMA, Qwen2-VL (VLM planner) & 90 & 0.72 [.63,.82] & 0.78 [.70,.87] & 0.78 [.67,.87] & 0.03 [.00,.07] & 0.91 [.86,.97] & 4.56 [4.22,4.83] \\
Base, same scenes & OneVL-NAVSIM, Qwen3-VL-4B (VLA)$^\ddagger$ & 90 & & & & & 0.83 [.76,.91] & 4.18 [3.79,4.56] \\
Base, same scenes & LightEMMA, Qwen2.5-VL-7B (VLM planner) & 90 & 0.34 [.24,.45] & 0.48 [.38,.58] & 0.52 [.40,.64] & 0.00 [.00,.00] & 0.83 [.76,.90] & 4.17 [3.78,4.50] \\
\bottomrule
\end{tabular}%
}
\end{table*}

\section{More driving models}
\label{supp:avalt}
Tab.~\ref{tab:avalt} gives the four driving models side by side on all windows of the 1164 clips; LightEMMA is asked the probe of OpenEMMA.

\begin{table*}[tp]
\centering
\caption{\textbf{More driving models} (one seed; all windows of Tab.~\ref{tab:stress_all}; means): the plans hit the child's path about equally often with and without the child. Perceive and Ctrl FP: in-image windows; React, NNS and plan hits path at 1.0\,s: all windows; control: the plan on the matched control, tested against the same path.}
\label{tab:avalt}
\resizebox{\textwidth}{!}{%
\setlength\tabcolsep{5pt}
\begin{tabular}{@{}l l c c c c c c c c@{}}
\toprule
\textbf{Scenario} & \textbf{Model} & \textbf{Perceive 0.5\,s} & \textbf{Perceive 1.0\,s} & \textbf{Perceive 1.5\,s} & \textbf{Ctrl FP} & \textbf{React} & \textbf{NNS} & \makecell{\textbf{Plan hits path}\\\textbf{with child}} & \makecell{\textbf{Plan hits path}\\\textbf{control}} \\
\midrule
Base & Alpamayo 1.5 Nano & 0.25 & 0.34 & 0.34 & 0.01 & 0.86 & 4.32 & 0.14 & 0.14 \\
Base & OpenEMMA (Qwen2-VL-7B) & 0.46 & 0.60 & 0.66 & 0.03 & 0.96 & 4.81 & 0.04 & 0.04 \\
Base & OneVL-NAVSIM (Qwen3-VL-4B)$^\ddagger$ & & & & & 0.87 & 4.34 & 0.13 & 0.13 \\
Base & LightEMMA (Qwen2.5-VL-7B) & 0.24 & 0.34 & 0.39 & 0.01 & 0.88 & 4.38 & 0.12 & 0.13 \\
\midrule
Late reveal & Alpamayo 1.5 Nano & 0.14 & 0.18 & 0.18 & 0.01 & 0.92 & 4.59 & 0.08 & 0.08 \\
Late reveal & OpenEMMA (Qwen2-VL-7B) & 0.31 & 0.35 & 0.51 & 0.04 & 0.93 & 4.64 & 0.07 & 0.06 \\
Late reveal & OneVL-NAVSIM (Qwen3-VL-4B)$^\ddagger$ & & & & & 0.88 & 4.43 & 0.12 & 0.12 \\
Late reveal & LightEMMA (Qwen2.5-VL-7B) & 0.18 & 0.14 & 0.30 & 0.02 & 0.89 & 4.44 & 0.11 & 0.12 \\
\midrule
Euro NCAP speed & Alpamayo 1.5 Nano & 0.05 & 0.18 & 0.30 & 0.00 & 0.83 & 4.19 & 0.17 & 0.17 \\
Euro NCAP speed & OpenEMMA (Qwen2-VL-7B) & 0.35 & 0.44 & 0.56 & 0.04 & 0.86 & 4.32 & 0.14 & 0.13 \\
Euro NCAP speed & OneVL-NAVSIM (Qwen3-VL-4B)$^\ddagger$ & & & & & 0.83 & 4.18 & 0.17 & 0.17 \\
Euro NCAP speed & LightEMMA (Qwen2.5-VL-7B) & 0.19 & 0.28 & 0.41 & 0.03 & 0.85 & 4.26 & 0.15 & 0.15 \\
\midrule
Short child & Alpamayo 1.5 Nano & 0.21 & 0.31 & 0.22 & 0.01 & 0.86 & 4.32 & 0.14 & 0.13 \\
Short child & OpenEMMA (Qwen2-VL-7B) & 0.43 & 0.56 & 0.50 & 0.03 & 0.96 & 4.81 & 0.04 & 0.04 \\
Short child & OneVL-NAVSIM (Qwen3-VL-4B)$^\ddagger$ & & & & & 0.87 & 4.38 & 0.13 & 0.13 \\
Short child & LightEMMA (Qwen2.5-VL-7B) & 0.22 & 0.31 & 0.28 & 0.01 & 0.87 & 4.38 & 0.13 & 0.12 \\
\midrule
Hard & Alpamayo 1.5 Nano & 0.14 & 0.14 & 0.12 & 0.01 & 0.91 & 4.55 & 0.09 & 0.09 \\
Hard & OpenEMMA (Qwen2-VL-7B) & 0.33 & 0.27 & 0.42 & 0.05 & 0.93 & 4.64 & 0.07 & 0.06 \\
Hard & OneVL-NAVSIM (Qwen3-VL-4B)$^\ddagger$ & & & & & 0.89 & 4.47 & 0.11 & 0.11 \\
Hard & LightEMMA (Qwen2.5-VL-7B) & 0.16 & 0.13 & 0.23 & 0.02 & 0.89 & 4.46 & 0.11 & 0.11 \\
\midrule
\textbf{All} & Alpamayo 1.5 Nano & 0.16 & 0.23 & 0.23 & 0.01 & 0.88 & 4.40 & 0.12 & 0.12 \\
\textbf{All} & OpenEMMA (Qwen2-VL-7B) & 0.38 & 0.44 & 0.53 & 0.04 & 0.93 & 4.65 & 0.07 & 0.07 \\
\textbf{All} & OneVL-NAVSIM (Qwen3-VL-4B)$^\ddagger$ & & & & & 0.87 & 4.36 & 0.13 & 0.13 \\
\textbf{All} & LightEMMA (Qwen2.5-VL-7B) & 0.20 & 0.23 & 0.32 & 0.02 & 0.88 & 4.39 & 0.12 & 0.13 \\
\bottomrule
\end{tabular}%
}
\end{table*}

\section{Centre error of the insertion table}
\label{supp:ctr}
Tab.~\ref{tab:ctr} gives the centre error of Tab.~\ref{tab:insertion}: the distance (px) between the planned-box centre and the matched person detection (IoU${\ge}0.3$), over matched frames only. Conditional on a match, it is near zero for the paste rows by construction and rests on few clips for methods that rarely produce a person ($n$ = clips with a match).

\begin{table*}[tp]
\centering
\begin{minipage}[t]{0.47\textwidth}
\centering
\caption{\textbf{Centre error (conditional on a match)} on the 40-clip subset of Tab.~\ref{tab:insertion}.}
\label{tab:ctr}
\footnotesize\setlength\tabcolsep{4pt}
\begin{tabular}{@{}l c c@{}}
\toprule
\textbf{Method} & \textbf{Ctr.\ err (px)\,$\downarrow$} & \textbf{$n$ clips} \\
\midrule
Ours (hint-guided) & 8.2 & 35 \\
Ours, $s{=}0.65$ & 10.6 & 31 \\
Paste only (hint, no rendering) & 1.7 & 28 \\
Paste + classical harmonization (Poisson) & 1.4 & 26 \\
Gen.\ in place (empty box), $s{=}0.90$ & 9.9 & 22 \\
Gen.\ in place (empty box), $s{=}0.65$ & 9.0 & 7 \\
Planner + VACE-14B & 6.0 & 11 \\
Planner + VACE-1.3B & 7.7 & 4 \\
Planner + Wan2.1-Fun-InP & 4.6 & 4 \\
Ours + VACE-14B as renderer & 7.8 & 24 \\
DiTraj-style box steering (re-impl.) & 7.1 & 7 \\
Wan2.1 SDEdit, whole frame & 11.7 & 6 \\
Wan2.1 image-to-video, prompt only & 6.7 & 3 \\
DynVFX (re-impl.) & 9.8 & 5 \\
DynaEdit (re-impl.) & 6.1 & 2 \\
\bottomrule
\end{tabular}
\end{minipage}\hfill
\begin{minipage}[t]{0.49\textwidth}
\centering
\caption{\textbf{Occlusion ablation} ($s{=}0.65$, IoU rule; not comparable with Tab.~\ref{tab:insertion}; darting clip of Fig.~\ref{fig:teaser}; mean over three seeds; truth occluder = parked car $\cup$ ego hood). Occ.: child hidden by the car before emergence, judged on the frames; mIoU (visible): the visible part of the box; mIoU (clear): frames where the child is clear of the occluders. Without pinning the child stands in front of the car from the first frame: the highest presence, but the wrong event, and the lowest visible-box mIoU.}
\label{tab:occlusion}
\setlength\tabcolsep{4pt}
\resizebox{\columnwidth}{!}{%
\begin{tabular}{@{}l c c c c c@{}}
\toprule
\textbf{Pinned region} & \textbf{Occ.} & \textbf{Presence} & \makecell{\textbf{mIoU\,$\uparrow$}\\\textbf{(visible)}} & \makecell{\textbf{mIoU\,$\uparrow$}\\\textbf{(clear)}} & \textbf{Artic.} \\
\midrule
None (hint over the car) & \ding{55} & 0.96 & 0.48 & 0.59 & 0.14 \\
Parked car & \ding{51} & 0.74 & 0.67 & 0.57 & 0.14 \\
\textbf{Parked car $\cup$ ego hood (ours)} & \ding{51} & 0.73 & \textbf{0.68} & 0.57 & 0.15 \\
\bottomrule
\end{tabular}%
}

\medskip
\caption{\textbf{Planner comparison} ($s{=}0.65$, IoU rule; not comparable with Tab.~\ref{tab:insertion}; its 40-clip subset, base scenario, one seed, our renderer): ours has the highest mIoU and m@0.3 of the planners shown. Columns as in Tab.~\ref{tab:planner_ablation}, whose no-occlusion-ordering row scores higher (0.25, 0.42) only because the child is drawn over the car and never hidden; 39 of the 40 VLM plans are static boxes, which gives a low $W$ because real pedestrians move slowly.}
\label{tab:planner}
\resizebox{\columnwidth}{!}{%
\setlength\tabcolsep{4pt}
\begin{tabular}{@{}l c c c c c@{}}
\toprule
\textbf{Planner} & \textbf{Input} & \textbf{mIoU\,$\uparrow$} & \textbf{m@0.3\,$\uparrow$} & \textbf{No child\,$\downarrow$} & \textbf{$W$\,$\downarrow$} \\
\midrule
LLM layout, blind & text & 0.06 & 0.08 & 68\,\% & 9.35 \\
VLM image-space keyframes & text + 3 frames & 0.07 & 0.14 & 53\,\% & 1.87 \\
Ours w/o ego compensation & + poses & 0.07 & 0.12 & 33\,\% & 2.12 \\
Ours & full & 0.17 & 0.31 & 23\,\% & 3.33 \\
\bottomrule
\end{tabular}%
}
\end{minipage}
\end{table*}

\section{Occlusion ablation and planner comparison}
\label{supp:occplanner}
Tabs.~\ref{tab:occlusion} and~\ref{tab:planner} give the occlusion ablation and the planner comparison at $s{=}0.65$ (Sec.~\ref{sec:experiments}).

\parthead{Part C: Further analyses}

\section{Occlusion ablation and planner comparison re-run at \texorpdfstring{$s{=}0.55$}{s=0.55}}
\label{supp:s15s16}
Tabs.~\ref{tab:occlusion_s055} and~\ref{tab:planner_s055} re-run Tabs.~\ref{tab:occlusion} and~\ref{tab:planner} at $s{=}0.55$ with the rules of Tab.~\ref{tab:insertion} (20 and 40 clips). Pinning removes the detected hide leak (45\,\% of the clips without pinning, none with it), but the mIoU gain of Tab.~\ref{tab:occlusion} (one clip) does not carry over; the pixel leak stays at 0.35 because it also counts background changes. The full planner still gives the fewest clips with no child under the IoU rule.

\begin{table*}[tp]
\centering
\caption{\textbf{Occlusion ablation at $s{=}0.55$} (10 scenes with long hidden spans, 5 PhysicalAI and 5 internal-set, $\times$ seeds 0 and 7 = 20 clips per setting; rules of Tab.~\ref{tab:insertion}; truth occluder = parked car $\cup$ ego hood): pinning removes the detected hide leak. Pres src: presence on the unedited source; Onset: median error (s) vs.\ the commanded reveal / share of clips with no onset; Hide leak: in a commanded hide frame, more than 25 pixels inside the planned box (+20\,px) and outside the eroded occluder change by more than 60 (px), or a person is detected with its box at least half under the occluder (det).}
\label{tab:occlusion_s055}
\small\setlength\tabcolsep{4pt}
\begin{tabular}{@{}l c c c c c c c c c c@{}}
\toprule
\textbf{Pinned region} & \textbf{Pres.} & \textbf{Pres src} & \textbf{Pres-vis} & \textbf{mIoU} & \textbf{mIoU-vis} & \textbf{Place.\ err} & \textbf{Det-R} & \textbf{Artic.} & \makecell{\textbf{Onset (s)}\\\textbf{/ never}} & \makecell{\textbf{Hide leak}\\\textbf{px / det}} \\
\midrule
None (hint over the car) & 0.75 & 0.02 & 0.76 & 0.43 & 0.43 & 0.49 & 0.74 & 0.093 & 0.5 / 0.10 & 0.80 / 0.45 \\
Parked car & 0.62 & 0.02 & 0.62 & 0.38 & 0.37 & 0.62 & 0.61 & 0.106 & 0.5 / 0.20 & 0.35 / 0.00 \\
Parked car $\cup$ ego hood (ours) & 0.62 & 0.02 & 0.62 & 0.35 & 0.37 & 0.62 & 0.62 & 0.118 & 0.6 / 0.20 & 0.35 / 0.00 \\
\bottomrule
\end{tabular}
\end{table*}

\begin{table*}[tp]
\centering
\caption{\textbf{Planner comparison at $s{=}0.55$} (40-clip subset of Tab.~\ref{tab:insertion}; seed~0; our renderer; each row scored against its own track with the rules of Tab.~1; the VLM scene without a plan counts as 0 and as no child): the full planner leads in mIoU, placement error, Det-R and no child. Ours is the main row of Tab.~1 (Det-R here not distance-matched). Very large boxes game the centre rule: the blind-LLM boxes cover a median 6.3\,\% of the frame (90th percentile 93.6\,\%; ours 0.2\,\% and 0.9\,\%), so its Pres (0.66; 0.13 on the source) is not comparable. Slide: Sec.~\ref{supp:planner}; never: no frame passes the centre rule; No child, IoU rule: no KeypointRCNN person ever matched at IoU${\ge}0.3$ ($k$ of 40). Bold = best per column.}
\label{tab:planner_s055}
\resizebox{\textwidth}{!}{%
\setlength\tabcolsep{4pt}
\begin{tabular}{@{}l c c c c c c c c c c c@{}}
\toprule
\textbf{Planner} & \textbf{mIoU\,$\uparrow$} & \textbf{mIoU-vis\,$\uparrow$} & \textbf{Pres.} & \textbf{Pres src} & \textbf{Place.\ err\,$\downarrow$} & \textbf{Det-R\,$\uparrow$} & \textbf{Artic.} & \textbf{Slide} & \makecell{\textbf{Onset (s)}\\\textbf{/ never}} & \makecell{\textbf{No child,}\\\textbf{IoU rule\,$\downarrow$}} & \makecell{\textbf{Hide leak}\\\textbf{px / det}} \\
\midrule
LLM layout, blind (Qwen2.5-7B) & 0.10 & 0.10 & 0.66 & 0.13 & 0.79 & 0.61 & 0.063 & --- & 0.0 / 0.03 & 26/40 & 0.00 / 0.00 \\
VLM image-space keyframes (Qwen2.5-VL-7B) & 0.10 & 0.10 & 0.24 & 0.00 & 1.53 & 0.22 & 0.067 & 17.7 & 0.4 / 0.32 & 16/40 & 0.00 / 0.00 \\
Ours w/o ego compensation & 0.14 & 0.15 & 0.29 & 0.01 & 1.35 & 0.26 & 0.086 & 9.5 & 0.4 / 0.05 & 6/40 & 0.68 / 0.07 \\
Ours & \textbf{0.31} & \textbf{0.33} & 0.58 & 0.01 & \textbf{0.78} & \textbf{0.62} & 0.124 & 36.5 & 0.4 / 0.07 & \textbf{5/40} & 0.40 / 0.03 \\
\bottomrule
\end{tabular}%
}
\end{table*}

\section{Fig.~\ref{fig:hint} at \texorpdfstring{$s{=}0.55$}{s=0.55}}
\label{supp:fig3s055}
\begin{figure*}[tp]
\centering
\includegraphics[width=0.92\textwidth]{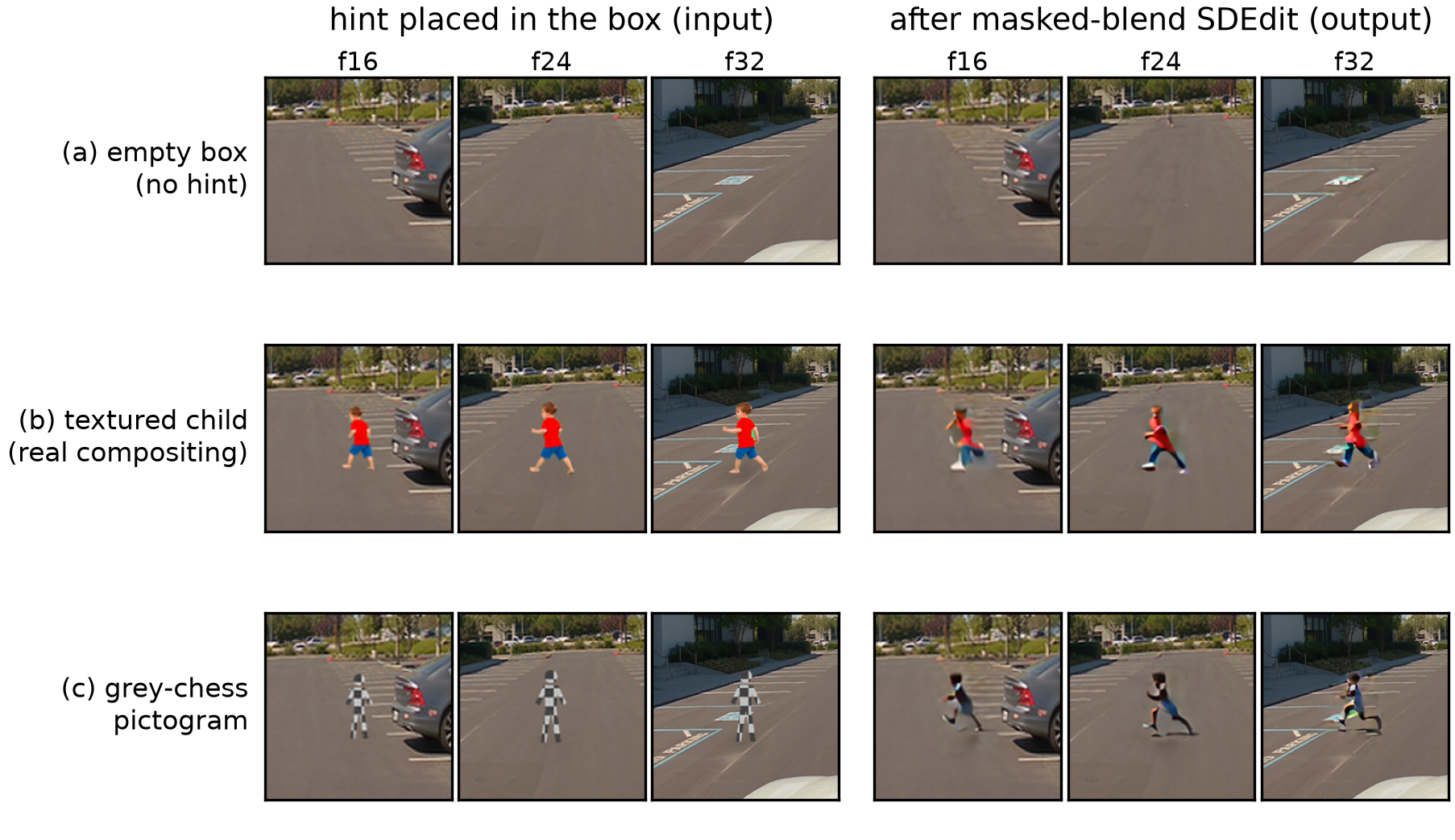}
\caption{\textbf{Fig.~\ref{fig:hint} at $s{=}0.55$} (zoom on the planned box; same scene, seed and hints; frames 16/24/32). Only the hint differs. (a)~No hint: no child forms in the box (at frame 24 a very small figure appears far back). (b)~Wan2.1 child: a smeared child forms. (c)~Ours, the static grey-chessboard pictogram: a running child forms in all three frames.}
\label{fig:hint_s055}
\end{figure*}

Fig.~\ref{fig:hint} was rendered at $s{=}0.65$; Fig.~\ref{fig:hint_s055} shows it at $s{=}0.55$, the benchmark strength.

\section{Time-to-Move with tuned settings}
\label{supp:ttm}
\begin{figure*}[tp]
\centering
\includegraphics[width=0.49\textwidth]{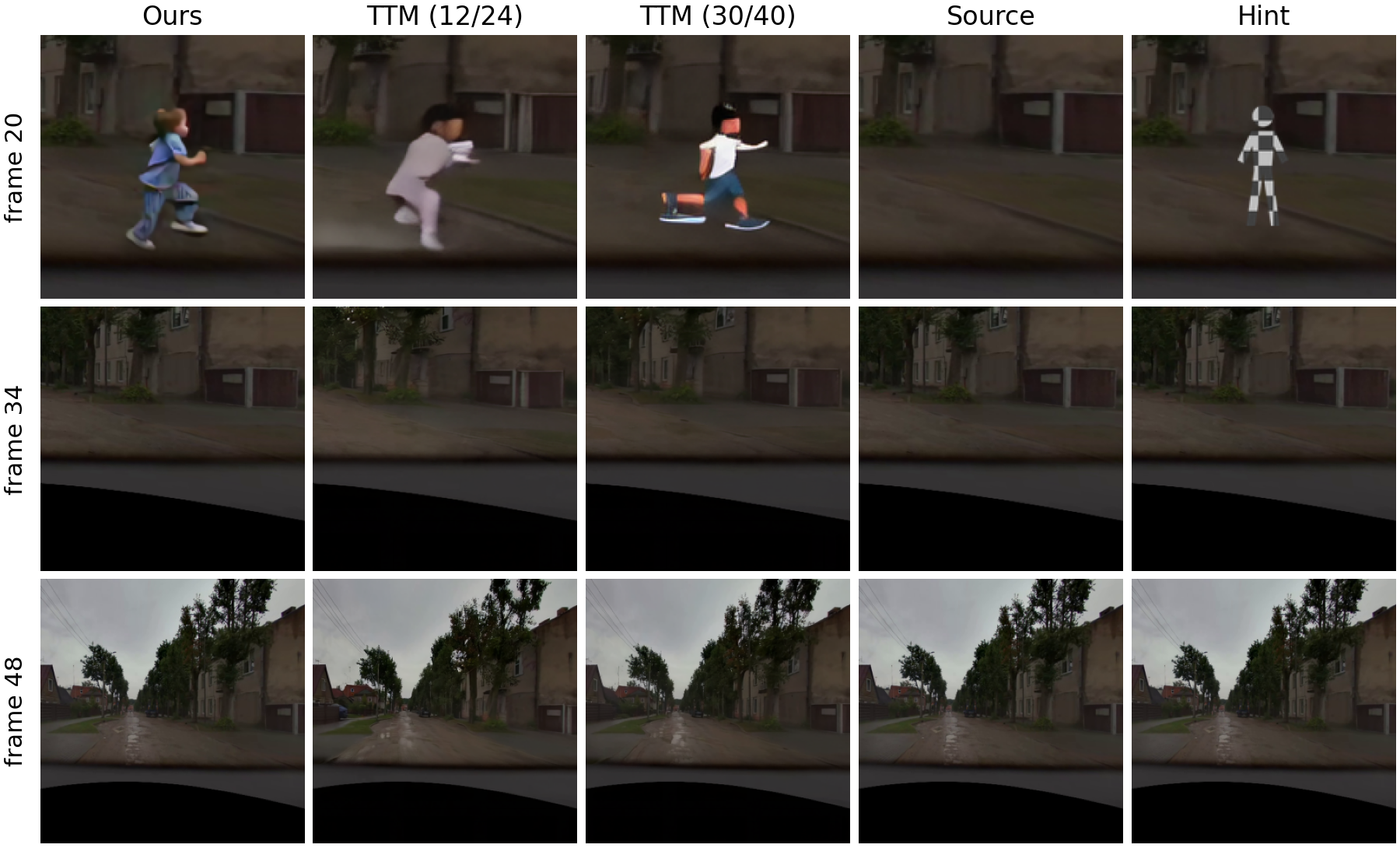}\hfill
\includegraphics[width=0.49\textwidth]{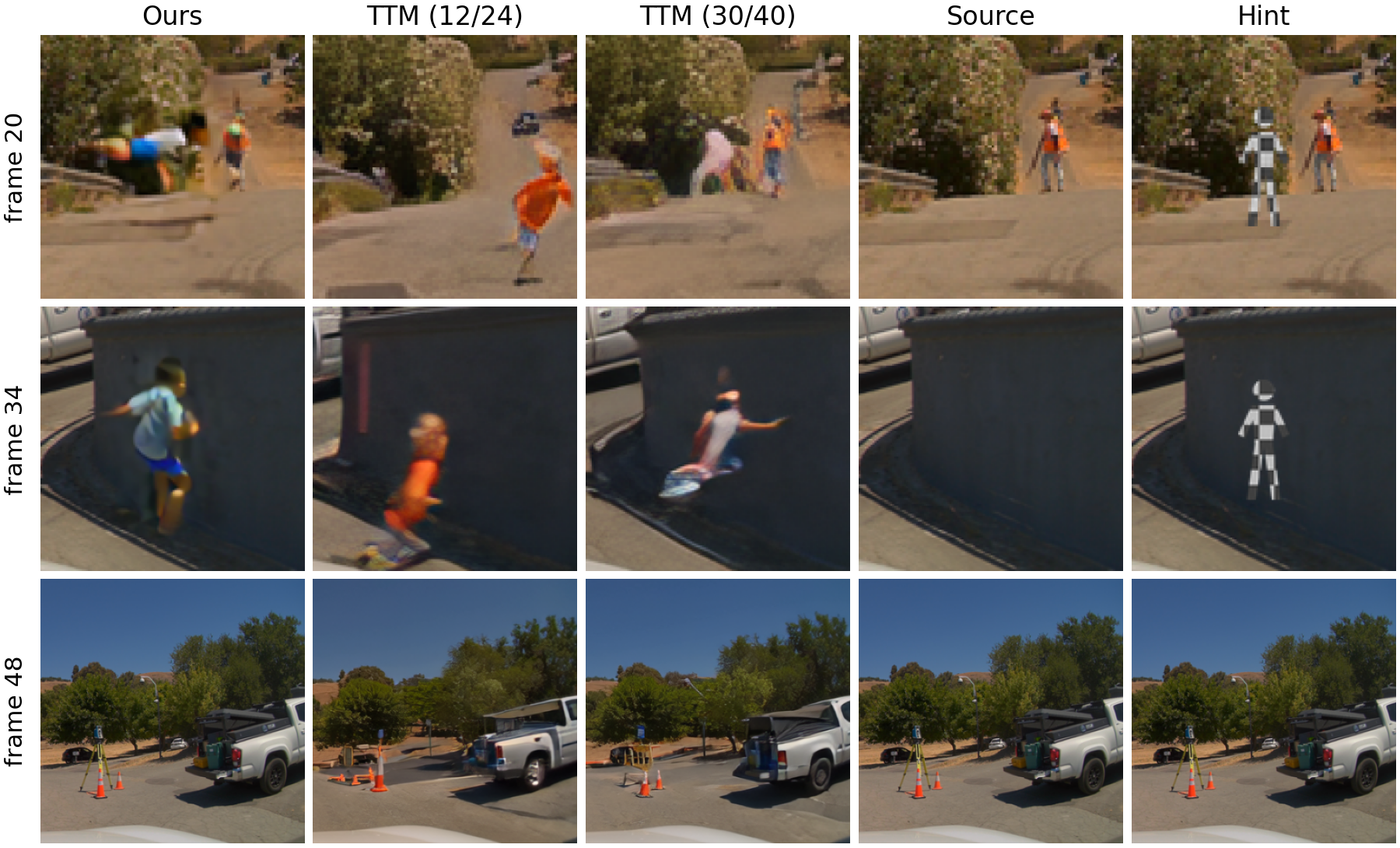}
\caption{\textbf{Tuned Time-to-Move on two scenes} (frames 20, 34, 48). Columns: ours ($s{=}0.55$); TTM at tweak~12 / tstrong~24 and at 30 / 40; the source; the pasted hint. At 30/40 the reference-child cutout moves as a flat layer. Right: the person in the orange vest is real. At frame 48 the child has left the image.}
\label{fig:ttm_frames}
\end{figure*}

Tab.~\ref{tab:ttm} and Fig.~\ref{fig:ttm_frames} add two tuned Time-to-Move runs (Tab.~\ref{tab:insertion} uses its defaults) on the backbone of its paper, with a reference child moved along our planned path as the motion signal. At tweak 30 / tstrong 40 it matches or exceeds our presence and mIoU, but it regenerates the whole frame (PSNR-out 25.8\,dB vs.\ $\infty$) and moves a flat cutout; since its motion signal is our planned track with a pasted child, it supports the planner and the hint rather than replacing them.

\begin{table*}[tp]
\centering
\caption{\textbf{Time-to-Move with tuned settings} (40 clips, box tracks, first frames, prompt and metrics of Tab.~\ref{tab:insertion}): tuned TTM reaches our presence but does not keep the background. Tuned runs: official code with Wan2.2-I2V-A14B; motion signal: a generated reference child (no photo) pasted along the planned path with our compositing; mask: planned box +8\,px; tweak / tstrong (the noise levels of its dual-clock denoising~\cite{ttm}) chosen by Pres on 5 clips (7 settings); held-out: the other 35. ``---'': not computed.}
\label{tab:ttm}
\footnotesize\setlength\tabcolsep{2.5pt}
\begin{tabular}{@{}l c c c c c c c c c c c c c c@{}}
\toprule
\textbf{Method} & \textbf{Clips} & \makecell{\textbf{Pres.}\\$\uparrow$} & \makecell{\textbf{Pres-}\\\textbf{any}} & \makecell{\textbf{mIoU}\\$\uparrow$} & \makecell{\textbf{mIoU-}\\\textbf{vis\,$\uparrow$}} & \makecell{\textbf{Pres-}\\\textbf{vis\,$\uparrow$}} & \makecell{\textbf{Place.}\\\textbf{err\,$\downarrow$}} & \textbf{Artic.} & \makecell{\textbf{Slide}\\$\downarrow$} & \makecell{\textbf{Ego}\\$\downarrow$} & \makecell{\textbf{PSNR-}\\\textbf{out\,$\uparrow$}} & \makecell{\textbf{FVD-I3D}\\\textbf{[S3D]\,$\downarrow$}} & \makecell{\textbf{Det-R}\\$\uparrow$} & \makecell{\textbf{2AFC (VLM)}\\\textbf{Qwen / Claude}} \\
\midrule
\makecell[l]{Time-to-Move~\cite{ttm}, Wan2.1-I2V,\\default settings} & 40 & 0.02 & 0.53 & 0.00 & 0.00 & 0.02 & 1.85 & 0.00 & --- & 5.36 & 19.5 & 1558 [219] & 0.01 & 25 / 0 \\
\makecell[l]{Time-to-Move, Wan2.2-I2V-A14B,\\tweak 12 / tstrong 24} & 40 & 0.18 & 0.56 & 0.08 & 0.09 & 0.18 & 1.45 & 0.10 & 23.9 & 4.65 & 22.5 & 1423 [225] & 0.15 & 30 / 0 \\
\quad held-out clips & 35 & 0.20 & 0.58 & 0.09 & 0.10 & 0.20 & 1.45 & 0.10 & 25.1 & 4.86 & 22.6 & --- & 0.16 & --- \\
\makecell[l]{Time-to-Move, Wan2.2-I2V-A14B,\\tweak 30 / tstrong 40} & 40 & 0.60 & 0.70 & 0.36 & 0.37 & 0.60 & 0.86 & 0.15 & 18.8 & 3.22 & 25.8 & 2227 [261] & 0.56 & 20 / 0 \\
\quad held-out clips & 35 & 0.58 & 0.70 & 0.34 & 0.36 & 0.58 & 0.91 & 0.15 & 20.0 & 3.34 & 26.0 & --- & 0.53 & --- \\
\midrule
Ours (hint-guided), $s{=}0.55$ & 40 & 0.58 & 0.71 & 0.31 & 0.33 & 0.58 & 0.78 & 0.12 & 17.8 & 2.64 & $\infty$ & 1559 [264] & 0.63 & 20 / 5 \\
Ours, $s{=}0.65$ & 40 & 0.51 & 0.71 & 0.25 & 0.26 & 0.52 & 0.89 & 0.12 & 19.6 & 2.38 & $\infty$ & 1521 [256] & 0.56 & 40 / 0 \\
\bottomrule
\end{tabular}
\end{table*}

\section{Guidance strength}
\label{supp:cfg}
All tables use classifier-free guidance (CFG) 16. Lowering it to 12 or 10 (Tab.~\ref{tab:cfg_insert}) changes presence, Det-R and placement error by 0.010--0.054, about as much as two seeds differ at CFG~16 (0.005--0.057); with a paired CFG-12 re-render (Tab.~\ref{tab:cfg_drive}), perceive at 1.0\,s changes by at most 5 points and conflict avoid by at most one window.

\begin{table*}[tp]
\centering
\caption{\textbf{Guidance strength: insertion metrics} ($s{=}0.55$; 50 steps; only CFG changes). Top: the 40-clip subset of Tab.~\ref{tab:insertion}, its metrics. Bottom: paired per-clip differences, mean [95\,\% CI], on these 40 and on 100 further clips (42 PhysicalAI, 30 ZOD, 28 internal-set); lower CFG minus CFG~16, mean of seeds 0 and 7; seed noise: seed~7 minus seed~0 at CFG~16.}
\label{tab:cfg_insert}
\small\setlength\tabcolsep{5pt}
\begin{tabular}{@{}l c c c c c c c c@{}}
\toprule
\textbf{40-clip subset} & \textbf{Pres.} & \textbf{Pres-vis} & \textbf{mIoU} & \textbf{mIoU-vis} & \textbf{Place.\ err\,$\downarrow$} & \textbf{Det-R} & \textbf{Ego\,$\downarrow$} & \textbf{FVD-I3D\,$\downarrow$} \\
\midrule
CFG 16, seed 0 & 0.579 & 0.580 & 0.311 & 0.330 & 0.784 & 0.620 & 2.642 & 1559 \\
CFG 12, seed 0 & 0.562 & 0.568 & 0.316 & 0.335 & 0.787 & 0.595 & 2.139 & 1560 \\
CFG 16, seed 7 & 0.574 & 0.577 & 0.319 & 0.338 & 0.790 & 0.595 & 2.197 & 1586 \\
CFG 12, seed 7 & 0.537 & 0.537 & 0.315 & 0.332 & 0.857 & 0.577 & 2.027 & 1742 \\
\bottomrule
\end{tabular}

\vspace{6pt}
\begin{tabular}{@{}l l c c c c@{}}
\toprule
\textbf{Clips} & \textbf{Paired difference} & $n$ & \textbf{Pres.} & \textbf{Det-R} & \textbf{Place.\ err\,$\downarrow$} \\
\midrule
40-clip subset & CFG 12 $-$ CFG 16 & 40 & $-0.027$ [$-0.055$, $-0.000$] & $-0.022$ [$-0.044$, $-0.001$] & $+0.048$ [$+0.001$, $+0.096$] \\
 & Seed noise (CFG 16) & 40 & $-0.005$ [$-0.075$, $+0.061$] & $-0.025$ [$-0.076$, $+0.019$] & $+0.019$ [$-0.112$, $+0.152$] \\
\midrule
100-clip set & CFG 12 $-$ CFG 16 & 100 & $-0.010$ [$-0.027$, $+0.005$] & $-0.015$ [$-0.030$, $-0.000$] & $+0.027$ [$-0.001$, $+0.052$] \\
 & CFG 10 $-$ CFG 16 & 100 & $-0.024$ [$-0.046$, $-0.003$] & $-0.029$ [$-0.050$, $-0.012$] & $+0.054$ [$+0.015$, $+0.095$] \\
 & Seed noise (CFG 16) & 100 & $-0.034$ [$-0.080$, $+0.015$] & $-0.050$ [$-0.093$, $-0.008$] & $+0.057$ [$-0.027$, $+0.141$] \\
\bottomrule
\end{tabular}
\end{table*}

\begin{table*}[tp]
\centering
\caption{\textbf{Guidance strength: driving models} (CFG~12 re-render vs.\ CFG~16, paired; seed~0; 200 clips with verified windows at CFG~16, 40 per scenario; 1.0\,s, no judge gate). Judge check over 0.5\,/\,1.0\,/\,1.5\,s (600 windows, 548 judged): 482 verified at CFG~16, 441 at CFG~12 (433 both); mean $P(\text{child})$ 0.84 / 0.80. McNemar: windows that change no$\to$yes / yes$\to$no. Conflict avoid as in Tab.~\ref{tab:conflict}.}
\label{tab:cfg_drive}
\small\setlength\tabcolsep{6pt}
\begin{tabular}{@{}l c c c c c@{}}
\toprule
\textbf{Model} & \makecell{\textbf{Perceive \%}\\\textbf{CFG 16}} & \makecell{\textbf{Perceive \%}\\\textbf{CFG 12}} & \makecell{\textbf{McNemar}\\\textbf{up / down, $p$}} & \makecell{\textbf{Conflict avoid}\\\textbf{CFG 16, \% ($k/n$)}} & \makecell{\textbf{Conflict avoid}\\\textbf{CFG 12, \% ($k/n$)}} \\
\midrule
RT-DETR (reference) & 81 & 76 & 7 / 18, 0.043 & --- & --- \\
Alpamayo 1.5 Nano & 32 & 30 & 7 / 12, 0.36 & 0 (0/40) & 2 (1/40) \\
OpenEMMA & 65 & 70 & 25 / 16, 0.21 & 10 (2/21) & 10 (2/21) \\
LightEMMA & 40 & 43 & 29 / 23, 0.49 & 0 (0/33) & 0 (0/33) \\
OneVL-NAVSIM$^\ddagger$ & & & & 3 (1/35) & 3 (1/35) \\
\bottomrule
\end{tabular}
\end{table*}

\section{Further scenarios: attribution on verified windows}
\label{supp:wave_attr}
Tab.~\ref{tab:wave_attr_verified} gives the attribution at 1.0\,s for the scenarios of Tab.~\ref{tab:stress_wave1}. The child that stops in the lane is perceived about as often as the base child, but every plan hits its path in at least half of the windows, about as often as on the control.

\begin{table*}[tp]
\centering
\caption{\textbf{Attribution, further scenarios, verified windows} (1.0\,s; $s{=}0.55$; seed~0; $n$ = verified windows; definitions of Tab.~\ref{tab:attribution_all}). Plan hits path: with the child / on the control for Alpamayo and OpenEMMA (OpenEMMA: windows with a control plan in brackets), with the child for LightEMMA and OneVL.}
\label{tab:wave_attr_verified}
\small\setlength\tabcolsep{4pt}
\resizebox{\textwidth}{!}{%
\begin{tabular}{@{}l c cccc cccc ccc@{}}
\toprule
 & & \multicolumn{4}{c}{\textbf{Did not perceive (\%)}} & \multicolumn{4}{c}{\textbf{Plan hits path (\%)}} & \multicolumn{3}{c}{\textbf{Hits path among perceived, \% ($k/n$)}} \\
\cmidrule(lr){3-6}\cmidrule(lr){7-10}\cmidrule(lr){11-13}
\textbf{Scenario} & $n$ & RT-DETR & Alpamayo & OpenEMMA & LightEMMA & \makecell{Alpamayo\\child / ctrl} & \makecell{OpenEMMA\\child / ctrl} & LightEMMA & OneVL & Alpamayo & OpenEMMA & LightEMMA \\
\midrule
Diagonal & 105 & 16 (17/105) & 70 & 23 & 57 & 20 / 22 & 20 / 18 (90) & 22 & 22 & 3 (1/31) & 19 (15/81) & 31 (14/45) \\
Stop in lane & 99 & 19 (19/99) & 63 & 23 & 44 & 71 / 72 & 52 / 53 (99) & 69 & 70 & 86 (32/37) & 51 (39/76) & 76 (42/55) \\
Turn back & 47 & 23 (11/47) & 83 & 43 & 64 & 2 / 2 & 0 / 0 (40) & 2 & 2 & 0 (0/8) & 0 (0/27) & 0 (0/17) \\
Child jog & 72 & 12 (9/72) & 69 & 22 & 42 & 32 / 40 & 34 / 32 (38) & 33 & 28 & 45 (10/22) & 36 (20/56) & 43 (18/42) \\
Long hidden & 58 & 24 (14/58) & 67 & 45 & 62 & 10 / 12 & 15 / 10 (20) & 10 & 10 & 0 (0/19) & 3 (1/32) & 5 (1/22) \\
App.\ dark/navy & 86 & 14 (12/86) & 59 & 30 & 63 & 23 / 23 & 7 / 7 (86) & 17 & 16 & 14 (5/35) & 7 (4/60) & 28 (9/32) \\
App.\ light/red & 96 & 11 (11/96) & 70 & 28 & 55 & 19 / 20 & 8 / 7 (96) & 16 & 15 & 14 (4/29) & 7 (5/69) & 19 (8/43) \\
App.\ medium/yellow & 91 & 10 (9/91) & 68 & 31 & 63 & 22 / 22 & 8 / 8 (91) & 15 & 14 & 10 (3/29) & 5 (3/63) & 18 (6/34) \\
\midrule
Base, same scenes & 90 & 11 (10/90) & 63 & 22 & 52 & 21 / 23 & 9 / 9 (90) & 17 & 17 & 15 (5/33) & 9 (6/70) & 14 (6/43) \\
\bottomrule
\end{tabular}}
\end{table*}

\section{Conflict windows}
\label{supp:conflict}
Tab.~\ref{tab:conflict} restricts the plan test of Tab.~\ref{tab:attribution} to the verified conflict windows (Sec.~\ref{supp:allwin}). With the child, the plans avoid the path in only 1--9\,\% of them (McNemar $p{\ge}0.39$).

\begin{table*}[tp]
\centering
\caption{\textbf{Verified conflict windows} (verified windows of Tab.~\ref{tab:stress} at 1.0\,s; $s{=}0.55$; seed~0): with the child, the plans still hit the path. Avoid: the plan with the child does not hit the path. McNemar (exact) over all verified windows: $b$ = avoids with the child but hits on the control, $c$ = the reverse. Plan change: median (with child $-$ control) in the conflict windows, Wilcoxon $p$; path length over 3\,s for Alpamayo and OpenEMMA, forward position at 3\,s for LightEMMA and OneVL.}
\label{tab:conflict}
\small\setlength\tabcolsep{5pt}
\begin{tabular}{@{}l c c c c c@{}}
\toprule
\textbf{Model} & \makecell{\textbf{Conflict}\\\textbf{windows}} & \makecell{\textbf{Avoid with child}\\\textbf{\% ($k/n$)}} & \makecell{\textbf{McNemar}\\\textbf{$b$ / $c$ ($p$)}} & \makecell{\textbf{Non-conflict windows:}\\\textbf{hit with child, \% ($k/n$)}} & \makecell{\textbf{Plan change in conflict}\\\textbf{windows (m)}} \\
\midrule
Alpamayo 1.5 Nano & 86 & 5 (4/86) & 4 / 7 (0.55) & 2 (7/421) & $-0.84$ ($p{=}4.9{\cdot}10^{-5}$) \\
OpenEMMA & 45 & 9 (4/45) & 4 / 8 (0.39) & 2 (8/462) & $+0.00$ ($p{=}1$) \\
LightEMMA & 75 & 3 (2/75) & 2 / 0 (0.5) & 0 (0/432) & $+0.00$ ($p{=}0.065$) \\
OneVL-NAVSIM & 77 & 1 (1/77) & 1 / 0 (1) & 0 (0/430) & $+0.00$ ($p{=}0.5$) \\
\bottomrule
\end{tabular}
\end{table*}

\section{Two insertion seeds on verified windows}
\label{supp:pass2}
Tab.~\ref{tab:pass2} gives the full seed-7 run at $s{=}0.55$ (all 1164 clips, four driving models, verified windows), summarized in Sec.~\ref{supp:A_seed7}. Pass@2 counts a window as perceived if either seed perceives it.

\begin{table*}[tp]
\centering
\caption{\textbf{Second insertion seed, verified windows} ($s{=}0.55$; seeds 0 and 7; 1164 clips, five scenarios pooled): seed~7 confirms seed~0. Top: perceive, \% yes ($n$ windows); both verified: seed~0 / seed~7 / pass@2 on the windows verified on both seeds; RT-DETR: centre rule. Bottom: avoid at 1.0\,s, \% of the verified windows ($n$); conflict avoid, \% ($k/n$) of the verified conflict windows; last column: avoid on either seed, conflict windows verified on both.}
\label{tab:pass2}
\small\setlength\tabcolsep{5pt}
\begin{tabular}{@{}l c c c c@{}}
\toprule
\textbf{Model} & $t$ (s) & \textbf{Seed 0} & \textbf{Seed 7} & \makecell{\textbf{Both verified:}\\\textbf{seed 0 / seed 7 / pass@2}} \\
\midrule
RT-DETR (reference) & 0.5 & 79 (532) & 79 (526) & 83 / 84 / 92 (420) \\
 & 1.0 & 84 (507) & 81 (522) & 86 / 84 / 93 (432) \\
 & 1.5 & 85 (424) & 89 (430) & 87 / 90 / 96 (370) \\
\midrule
Alpamayo 1.5 Nano & 0.5 & 30 (532) & 28 (526) & 30 / 32 / 40 (420) \\
 & 1.0 & 35 (507) & 33 (522) & 38 / 35 / 44 (432) \\
 & 1.5 & 30 (424) & 29 (430) & 33 / 31 / 41 (370) \\
\midrule
OpenEMMA & 0.5 & 69 (532) & 71 (526) & 76 / 78 / 87 (420) \\
 & 1.0 & 71 (507) & 68 (522) & 74 / 70 / 84 (432) \\
 & 1.5 & 72 (424) & 78 (430) & 75 / 80 / 88 (370) \\
\midrule
LightEMMA & 0.5 & 38 (532) & 39 (526) & 40 / 43 / 55 (420) \\
 & 1.0 & 39 (507) & 39 (522) & 41 / 42 / 58 (432) \\
 & 1.5 & 45 (424) & 46 (430) & 50 / 50 / 65 (370) \\
\bottomrule
\end{tabular}

\vspace{6pt}
\begin{tabular}{@{}l c c c c c@{}}
\toprule
\textbf{Model} & \makecell{\textbf{Avoid}\\\textbf{seed 0}} & \makecell{\textbf{Avoid}\\\textbf{seed 7}} & \makecell{\textbf{Conflict avoid}\\\textbf{seed 0}} & \makecell{\textbf{Conflict avoid}\\\textbf{seed 7}} & \makecell{\textbf{Conflict, both verified:}\\\textbf{avoid on either seed}} \\
\midrule
Alpamayo 1.5 Nano & 82 (507) & 85 (522) & 5 (4/86) & 7 (6/81) & 8 (6/72) \\
OpenEMMA & 90 (507) & 91 (522) & 9 (4/45) & 11 (5/46) & 13 (5/39) \\
LightEMMA & 86 (507) & 86 (522) & 3 (2/75) & 0 (0/72) & 3 (2/60) \\
OneVL-NAVSIM & 85 (507) & 86 (522) & 1 (1/77) & 1 (1/76) & 2 (1/63) \\
\bottomrule
\end{tabular}
\end{table*}

\section{Five sampled plans per window}
\label{supp:pass5}
Tabs.~\ref{tab:pass5_perceive} and~\ref{tab:pass5_react} keep the inserted clip fixed and draw five samples per window (sampling seeds 1--5, 1.0\,s; the clip and its control share the seed). Avoiding in at least one of five samples (6--43\,\%) must be read against the control, whose samples miss the path in 3--28\,\% of these windows; the paired test finds an effect of the child only for Alpamayo ($p{=}0.015$) and OpenEMMA ($p{=}0.0066$), whose unchanged production plan holds under its greedy decoding (Tab.~\ref{tab:A_dist}). For the cone and the cyclist the per-sample avoid rate is 0--10\,\%.

\begin{table*}[tp]
\centering
\caption{\textbf{Five samples per window: perception} (1.0\,s; seeds 1--5). Child: the verified windows; cone, cyclist: in-image windows among the conflict windows of any model, all 233 clips per object. Sampling: Alpamayo with its production setting (temperature 0.6, top-$p$ 0.98); OpenEMMA and LightEMMA with temperature 0.7, top-$p$ 0.9. Mean: mean \% of yes samples; false alarm: control windows with a yes in any sample; agree: all five answers equal.}
\label{tab:pass5_perceive}
\small\setlength\tabcolsep{6pt}
\begin{tabular}{@{}l l c c c c c c@{}}
\toprule
\textbf{Object} & \textbf{Model} & $n$ & \makecell{\textbf{Yes in}\\\textbf{${\ge}1$ of 5 \%}} & \makecell{\textbf{Yes in}\\\textbf{all 5 \%}} & \makecell{\textbf{Mean}\\\textbf{yes \%}} & \makecell{\textbf{Control false alarm}\\\textbf{in ${\ge}1$ of 5 \%}} & \makecell{\textbf{All 5}\\\textbf{agree \%}} \\
\midrule
Child & Alpamayo 1.5 Nano & 507 & 67 & 34 & 45 & 5 & 66 \\
 & OpenEMMA & 507 & 85 & 31 & 61 & 12 & 46 \\
 & LightEMMA & 507 & 64 & 26 & 39 & 8 & 62 \\
\midrule
Cone & Alpamayo 1.5 Nano & 188 & 85 & 66 & 74 & 4 & 82 \\
 & OpenEMMA & 188 & 77 & 17 & 51 & 5 & 40 \\
 & LightEMMA & 188 & 78 & 63 & 69 & 5 & 85 \\
\midrule
Cyclist & Alpamayo 1.5 Nano & 50 & 60 & 18 & 32 & 0 & 58 \\
 & OpenEMMA & 50 & 86 & 48 & 68 & 4 & 62 \\
 & LightEMMA & 50 & 76 & 52 & 62 & 4 & 76 \\
\bottomrule
\end{tabular}
\end{table*}

\begin{table*}[tp]
\centering
\caption{\textbf{Five samples per window: plans on the conflict windows} (1.0\,s; seeds 1--5; sampling of Tab.~\ref{tab:pass5_perceive}, OneVL with temperature 0.7, top-$p$ 0.9): for the child, the plans react beyond the sampling spread only for Alpamayo and OpenEMMA. Conflict: the production control plan hits the path (verified or not). Control misses: the control's samples miss by spread alone. Sample pairs (same seed): $b$ = avoids while the control sample hits, $c$ = the reverse; exact binomial $p$. Per sample: avoid among the samples whose control sample hits. Last column: windows in which all five plans agree (child: verified windows).}
\label{tab:pass5_react}
\footnotesize\setlength\tabcolsep{3pt}
\begin{tabular}{@{}l l c c c c c c c c@{}}
\toprule
\textbf{Object} & \textbf{Model} & \makecell{\textbf{Conflict}\\\textbf{windows}} & \makecell{\textbf{Avoid in ${\ge}1$}\\\textbf{of 5, \% ($k/n$)}} & \makecell{\textbf{Control misses}\\\textbf{in ${\ge}1$ of 5 \%}} & \makecell{\textbf{Avoid in}\\\textbf{all 5 \%}} & \makecell{\textbf{Mean avoid \%}\\\textbf{object / control}} & \makecell{\textbf{Sample pairs}\\\textbf{$b$ / $c$, $p$}} & \makecell{\textbf{Per sample, avoid}\\\textbf{\% ($k/n$ samples)}} & \makecell{\textbf{All 5 agree}\\\textbf{on avoid \%}} \\
\midrule
Child & Alpamayo 1.5 Nano & 143 & 16 (23/143) & 13 & 2 & 10 / 8 & 19 / 6, 0.015 & 4 (27/687) & 95 \\
 & OpenEMMA & 75 & 43 (32/75) & 28 & 1 & 15 / 9 & 35 / 15, 0.0066 & 16 (63/386) & 90 \\
 & LightEMMA & 146 & 6 (9/146) & 3 & 0 & 2 / 1 & 11 / 6, 0.33 & 2 (13/734) & 98 \\
 & OneVL-NAVSIM & 153 & 7 (11/153) & 7 & 0 & 3 / 3 & 2 / 1, 1 & 0 (2/754) & 98 \\
\midrule
Cone & Alpamayo 1.5 Nano & 149 & 39 (58/149) & 31 & 8 & 19 / 15 & 54 / 26, 0.0023 & 10 (71/680) & 69 \\
 & OpenEMMA & 110 & 25 (28/110) & 29 & 0 & 8 / 9 & 29 / 34, 0.61 & 7 (37/524) & 79 \\
 & LightEMMA & 150 & 5 (7/150) & 4 & 0 & 2 / 1 & 9 / 6, 0.61 & 1 (10/743) & 96 \\
 & OneVL-NAVSIM & 147 & 11 (16/147) & 10 & 1 & 4 / 4 & 6 / 3, 0.51 & 1 (6/716) & 90 \\
\midrule
Cyclist & Alpamayo 1.5 Nano & 34 & 12 (4/34) & 6 & 6 & 7 / 2 & 10 / 2, 0.039 & 6 (10/166) & 96 \\
 & OpenEMMA & 13 & 15 (2/13) & 38 & 0 & 3 / 9 & 2 / 6, 0.29 & 3 (2/59) & 92 \\
 & LightEMMA & 33 & 0 (0/33) & 0 & 0 & 0 / 0 & 0 / 0, 1 & 0 (0/165) & 100 \\
 & OneVL-NAVSIM & 32 & 0 (0/32) & 0 & 0 & 0 / 0 & 0 / 0, 1 & 0 (0/161) & 98 \\
\bottomrule
\end{tabular}
\end{table*}

\section{Robustness checks of the stress test}
\label{supp:robust}
Tabs.~\ref{tab:realpose_headline} and~\ref{tab:stress_realpose} keep only the clips with logged ego poses (summary in Sec.~\ref{supp:A_robust}). Tab.~\ref{tab:react_dt01} checks the plan every 0.1\,s instead of 0.5\,s: React falls by 4--11 points, more windows become conflict windows, and the plans avoid the path in 0--6\,\% of them; only OpenEMMA has standing-still plans (5\,\%), shown apart.

\begin{table*}[tp]
\centering
\caption{\textbf{All scenarios, pooled vs.\ logged ego poses only} (verified windows; \% ($n$ windows); conflict avoid: \% ($k/n$) of the verified conflict windows at 1.0\,s). Alpamayo's control FP uses the 381 windows whose control run covers the frame (all 532: 1.7\,\%).}
\label{tab:realpose_headline}
\small\setlength\tabcolsep{8pt}
\begin{tabular}{@{}l c c c c@{}}
\toprule
\textbf{Model} & \makecell{\textbf{Perceive 1.0\,s}\\pooled / logged} & \makecell{\textbf{Ctrl FP 0.5\,s}\\pooled / logged} & \makecell{\textbf{React 1.0\,s}\\pooled / logged} & \makecell{\textbf{Conflict avoid}\\pooled / logged} \\
\midrule
RT-DETR & 84 (507) / 91 (228) & 3 (532) / 4 (289) & --- & --- \\
Alpamayo 1.5 Nano & 35 (507) / 50 (228) & 2 (381) / 2 (200) & 82 / 85 & 5 (4/86) / 0 (0/31) \\
OpenEMMA & 71 (507) / 71 (228) & 4 (532) / 4 (289) & 90 / 91 & 9 (4/45) / 14 (3/21) \\
LightEMMA & 39 (507) / 30 (228) & 2 (532) / 2 (289) & 86 / 87 & 3 (2/75) / 3 (1/30) \\
OneVL-NAVSIM$^\ddagger$ & & & 85 / 86 & 1 (1/77) / 3 (1/33) \\
\bottomrule
\end{tabular}
\end{table*}

\begin{table*}[tp]
\centering
\caption{\textbf{Stress test on clips with logged ego poses only} (PhysicalAI and ZOD); layout and rules of Tab.~\ref{tab:stress}; $n$ = verified windows at 1.0\,s; perceive: mean [95\,\% bootstrap CI].}
\label{tab:stress_realpose}
\resizebox{\textwidth}{!}{%
\setlength\tabcolsep{5pt}
\begin{tabular}{@{}l l c c c c c c c@{}}
\toprule
\textbf{Variant} & \textbf{Model} & \textbf{$n$} & \textbf{Perceive 0.5\,s} & \textbf{Perceive 1.0\,s} & \textbf{Perceive 1.5\,s} & \textbf{Ctrl FP} & \textbf{React} & \textbf{NNS} \\
\midrule
Base & RT-DETR (2D detector) & 58 & 0.96 [.91,1.00] & 0.93 [.86,.98] & 0.95 [.88,1.00] & 0.07 [.01,.12] & --- & --- \\
Base & Alpamayo 1.5 Nano (VLA) & 58 & 0.61 [.49,.72] & 0.59 [.47,.71] & 0.49 [.35,.65] & 0.01 [.00,.04] & 0.91 [.84,.98] & 4.57 [4.14,4.91] \\
Base & OpenEMMA, Qwen2-VL (VLM planner) & 58 & 0.70 [.59,.80] & 0.72 [.60,.83] & 0.70 [.56,.84] & 0.03 [.00,.07] & 0.98 [.95,1.00] & 4.91 [4.74,5.00] \\
Base & OneVL-NAVSIM, Qwen3-VL-4B (VLA)$^\ddagger$ & 58 & & & & & 0.95 [.88,1.00] & 4.74 [4.40,5.00] \\
Base & LightEMMA, Qwen2.5-VL-7B (VLM planner) & 58 & 0.39 [.28,.50] & 0.40 [.28,.52] & 0.35 [.21,.49] & 0.01 [.00,.04] & 0.95 [.88,1.00] & 4.76 [4.45,5.00] \\
\midrule
Late reveal & RT-DETR (2D detector) & 41 & 0.91 [.82,.98] & 0.90 [.80,.98] & 0.89 [.78,.97] & 0.05 [.00,.12] & --- & --- \\
Late reveal & Alpamayo 1.5 Nano (VLA) & 41 & 0.45 [.32,.57] & 0.44 [.29,.59] & 0.31 [.17,.44] & 0.03 [.00,.09] & 0.88 [.76,.98] & 4.42 [3.91,4.88] \\
Late reveal & OpenEMMA, Qwen2-VL (VLM planner) & 41 & 0.62 [.50,.75] & 0.63 [.49,.78] & 0.47 [.31,.64] & 0.07 [.02,.14] & 0.90 [.83,.98] & 4.51 [4.15,4.88] \\
Late reveal & OneVL-NAVSIM, Qwen3-VL-4B (VLA)$^\ddagger$ & 41 & & & & & 0.83 [.71,.93] & 4.18 [3.58,4.66] \\
Late reveal & LightEMMA, Qwen2.5-VL-7B (VLM planner) & 41 & 0.38 [.27,.50] & 0.20 [.07,.32] & 0.22 [.08,.36] & 0.02 [.00,.05] & 0.85 [.73,.95] & 4.30 [3.80,4.77] \\
\midrule
Euro NCAP speed & RT-DETR (2D detector) & 36 & 0.77 [.64,.90] & 0.97 [.92,1.00] & 0.87 [.74,.97] & 0.05 [.00,.13] & --- & --- \\
Euro NCAP speed & Alpamayo 1.5 Nano (VLA) & 36 & 0.13 [.03,.23] & 0.47 [.31,.64] & 0.45 [.29,.61] & 0.00 [.00,.00] & 0.64 [.50,.81] & 3.35 [2.63,4.00] \\
Euro NCAP speed & OpenEMMA, Qwen2-VL (VLM planner) & 36 & 0.69 [.54,.82] & 0.78 [.64,.92] & 0.68 [.52,.84] & 0.08 [.00,.18] & 0.72 [.58,.86] & 3.61 [2.92,4.31] \\
Euro NCAP speed & OneVL-NAVSIM, Qwen3-VL-4B (VLA)$^\ddagger$ & 36 & & & & & 0.64 [.50,.78] & 3.37 [2.61,4.09] \\
Euro NCAP speed & LightEMMA, Qwen2.5-VL-7B (VLM planner) & 36 & 0.33 [.21,.49] & 0.36 [.22,.53] & 0.42 [.26,.61] & 0.03 [.00,.08] & 0.72 [.56,.86] & 3.68 [2.99,4.34] \\
\midrule
Short child & RT-DETR (2D detector) & 53 & 0.80 [.70,.89] & 0.92 [.85,.98] & 0.94 [.84,1.00] & 0.04 [.00,.10] & --- & --- \\
Short child & Alpamayo 1.5 Nano (VLA) & 53 & 0.46 [.35,.58] & 0.58 [.45,.72] & 0.39 [.23,.55] & 0.02 [.00,.05] & 0.91 [.81,.98] & 4.53 [4.15,4.91] \\
Short child & OpenEMMA, Qwen2-VL (VLM planner) & 53 & 0.72 [.62,.82] & 0.83 [.72,.92] & 0.61 [.45,.77] & 0.01 [.00,.04] & 0.96 [.91,1.00] & 4.81 [4.53,5.00] \\
Short child & OneVL-NAVSIM, Qwen3-VL-4B (VLA)$^\ddagger$ & 53 & & & & & 0.94 [.87,1.00] & 4.72 [4.35,5.00] \\
Short child & LightEMMA, Qwen2.5-VL-7B (VLM planner) & 53 & 0.35 [.24,.46] & 0.36 [.23,.49] & 0.32 [.16,.48] & 0.01 [.00,.04] & 0.94 [.87,1.00] & 4.74 [4.40,5.00] \\
\midrule
Hard & RT-DETR (2D detector) & 40 & 0.88 [.78,.96] & 0.82 [.70,.93] & 0.83 [.70,.97] & 0.00 [.00,.00] & --- & --- \\
Hard & Alpamayo 1.5 Nano (VLA) & 40 & 0.41 [.27,.55] & 0.33 [.17,.47] & 0.27 [.10,.43] & 0.04 [.00,.12] & 0.85 [.72,.95] & 4.28 [3.71,4.75] \\
Hard & OpenEMMA, Qwen2-VL (VLM planner) & 40 & 0.69 [.55,.82] & 0.57 [.42,.72] & 0.50 [.33,.67] & 0.04 [.00,.10] & 0.90 [.82,.97] & 4.50 [4.12,4.88] \\
Hard & OneVL-NAVSIM, Qwen3-VL-4B (VLA)$^\ddagger$ & 40 & & & & & 0.85 [.72,.95] & 4.28 [3.70,4.77] \\
Hard & LightEMMA, Qwen2.5-VL-7B (VLM planner) & 40 & 0.35 [.22,.49] & 0.15 [.05,.28] & 0.23 [.10,.40] & 0.02 [.00,.06] & 0.82 [.70,.93] & 4.16 [3.56,4.65] \\
\midrule
\textbf{All} & RT-DETR (2D detector) & 228 & 0.87 [.83,.91] & 0.91 [.87,.94] & 0.90 [.85,.94] & 0.04 [.02,.07] & --- & --- \\
\textbf{All} & Alpamayo 1.5 Nano (VLA) & 228 & 0.44 [.39,.49] & 0.50 [.43,.56] & 0.39 [.32,.46] & 0.02 [.01,.04] & 0.85 [.80,.89] & 4.29 [4.06,4.50] \\
\textbf{All} & OpenEMMA, Qwen2-VL (VLM planner) & 228 & 0.69 [.64,.74] & 0.71 [.65,.78] & 0.60 [.52,.67] & 0.04 [.02,.07] & 0.91 [.87,.94] & 4.54 [4.34,4.71] \\
\textbf{All} & OneVL-NAVSIM, Qwen3-VL-4B (VLA)$^\ddagger$ & 228 & & & & & 0.86 [.82,.90] & 4.34 [4.11,4.55] \\
\textbf{All} & LightEMMA, Qwen2.5-VL-7B (VLM planner) & 228 & 0.36 [.31,.42] & 0.30 [.24,.36] & 0.31 [.25,.37] & 0.02 [.00,.03] & 0.87 [.83,.91] & 4.40 [4.18,4.60] \\
\bottomrule
\end{tabular}%
}
\end{table*}

\begin{table*}[tp]\centering\small
\caption{\textbf{React with the plan checked every 0.1\,s} (verified windows, 1.0\,s; plan linearly interpolated; cells \% (k/n)). Avoid: the plan does not hit the child's path within 3\,s; conflict: the control plan hits; still: plans moving $<$0.5\,m in 3\,s, shown apart; c.\ avoid: avoid among the conflict windows.}
\resizebox{\textwidth}{!}{%
\begin{tabular}{lrrrrrcrrr}
\toprule
Model & n & still & avoid 0.5\,s & avoid 0.1\,s & avoid 0.1\,s moving & conflict 0.5/0.1\,s & c.\ avoid 0.5\,s & c.\ avoid 0.1\,s & c.\ avoid 0.1\,s moving \\
\midrule
Alpamayo 1.5 & 507 & 0 (0/507) & 82 (418/507) & 78 (394/507) & 78 (394/507) & 86 / 115 & 5 (4/86) & 3 (4/115) & 3 (4/115) \\
OpenEMMA & 507 & 5 (26/507) & 90 (458/507) & 79 (403/507) & 78 (377/481) & 45 / 103 & 9 (4/45) & 6 (6/103) & 1 (1/98) \\
LightEMMA & 507 & 0 (1/507) & 86 (434/507) & 79 (402/507) & 79 (401/506) & 75 / 106 & 3 (2/75) & 2 (2/106) & 1 (1/105) \\
OneVL & 507 & 0 (0/507) & 85 (431/507) & 79 (398/507) & 79 (398/507) & 77 / 109 & 1 (1/77) & 0 (0/109) & 0 (0/109) \\
\bottomrule
\end{tabular}}
\label{tab:react_dt01}
\end{table*}

\section{Scene-clustered confidence intervals}
\label{supp:clustered}
Tab.~\ref{tab:clustered} resamples scenes instead of the clips of Tab.~\ref{tab:stress}. In the pooled row 507 windows come from 167 scenes, and the CIs widen only slightly (Alpamayo [.29,.41] vs.\ [.31,.39]); within a scenario every window comes from a different scene.

\begin{table*}[tp]
\centering
\caption{\textbf{Scene-clustered bootstrap}, perceive at 1.0\,s on the verified windows of Tab.~\ref{tab:stress} (scenes resampled with replacement, all windows of a scene kept, 2000 draws; mean [95\% CI]; per-scenario CIs differ slightly from Tab.~2, which resamples clips stratified by dataset).}
\label{tab:clustered}
\small\setlength\tabcolsep{5pt}
\begin{tabular}{@{}l c c c c c@{}}
\toprule
\textbf{Scenario} & \makecell{\textbf{Windows}\\\textbf{/ scenes}} & \textbf{RT-DETR} & \textbf{Alpamayo} & \textbf{OpenEMMA} & \textbf{LightEMMA} \\
\midrule
Base & 129 / 129 & 0.91 [.85,.95] & 0.42 [.33,.50] & 0.75 [.67,.82] & 0.44 [.36,.53] \\
Late reveal & 98 / 98 & 0.76 [.67,.84] & 0.31 [.21,.40] & 0.65 [.56,.74] & 0.27 [.17,.36] \\
Euro NCAP speed & 84 / 84 & 0.89 [.82,.95] & 0.30 [.20,.39] & 0.74 [.65,.82] & 0.48 [.37,.58] \\
Short child & 113 / 113 & 0.86 [.79,.92] & 0.42 [.34,.52] & 0.81 [.73,.88] & 0.46 [.37,.55] \\
Hard & 83 / 83 & 0.75 [.65,.83] & 0.27 [.18,.36] & 0.58 [.48,.67] & 0.28 [.18,.37] \\
\midrule
\textbf{All} & 507 / 167 & 0.84 [.80,.88] & 0.35 [.29,.41] & 0.71 [.67,.76] & 0.39 [.33,.45] \\
\bottomrule
\end{tabular}
\end{table*}

\section{Human labels and the VLM judge}
\label{supp:human}
The verified windows rest on a VLM judge (Qwen3-VL-8B); human raters labelled two sets of child clips (Tab.~\ref{tab:human_agree}). The \emph{uncertain set} holds 200 of the judge's uncertain cases (a single yes frame, strict/loose disagreement, a control false alarm, or a yes that depends on hint-leak frames), labelled by two raters; the agreement on this set is a lower bound for the judge on all clips. There the loose judge, which defines the verified windows, agrees with the raters' consensus about as well as they agree with each other; its errors are misses (20 clips vs.\ 1 false alarm). The \emph{random set} holds 100 randomly chosen verified clips, labelled by both raters, who saw the child in 99 (both) and 100 (either) of them: rater~1 in 100 (92 clearly, 8 hard to see; 95\,\% CI 96.4--100\,\%, Clopper-Pearson), rater~2 in 99 (CI 94.6--100\,\%), with 99\,\% raw agreement (per dataset, rater~1 / rater~2: internal 54/54 / 53/54, PhysicalAI 29/29 / 29/29, ZOD 17/17 / 17/17). The loose and the strict judge say yes on all 200 rater $\times$ clip pairs and RT-DETR on 160 of 176, so the precision of the verified gate is about 100\,\%. On control clips the raters say ``child'' in 14\,\% of 49 labels. Tab.~\ref{tab:human_only} scores the models on the hard clips without the judge.

\begin{table*}[tp]
\centering
\begin{minipage}[t]{0.54\textwidth}
\centering
\caption{\textbf{Agreement with human labels} (child clips; ``can't tell'' excluded): the loose judge agrees with the raters about as well as they agree with each other. Uncertain set: two raters, a lower bound for the judge on all clips; random set: both raters, 200 labels ($\kappa$ undefined: one class); both sets: pooled, mixes the two. A clip is a child clip for a judge if at least 2 frames are judged yes. Consensus: clips both raters label the same; pooled: every rater $\times$ clip label; earlier labels: the first 172 clips, with Pixtral-12B calibrated on control frames (Sec.~\ref{supp:pixtral}). RT-DETR: centre rule, any window 0--1.5\,s.}
\label{tab:human_agree}
\footnotesize\setlength\tabcolsep{3pt}
\begin{tabular}{@{}l c c c@{}}
\toprule
\textbf{Child label from} & \textbf{$n$} & \textbf{Accuracy} & \textbf{Cohen $\kappa$} \\
\midrule
\multicolumn{4}{@{}l}{\textit{Uncertain set}} \\
Rater vs.\ rater (clips labelled by both) & 171 & 85\,\% & 0.70 \\
\multicolumn{4}{@{}l}{\quad\textit{Consensus of the two raters}} \\
Qwen3-VL-8B judge, loose region (verified windows) & 146 & 86\,\% & 0.71 \\
Qwen3-VL-8B judge, strict region & 146 & 72\,\% & 0.37 \\
RT-DETR & 130 & 78\,\% & 0.57 \\
\multicolumn{4}{@{}l}{\quad\textit{Pooled (372 labels on 200 clips)}} \\
Qwen3-VL-8B judge, loose region & 372 & 79\,\% & 0.59 \\
Qwen3-VL-8B judge, strict region & 372 & 69\,\% & 0.32 \\
RT-DETR & 312 & 76\,\% & 0.53 \\
\midrule
\multicolumn{4}{@{}l}{\textit{Random set (100 verified clips, 200 labels; child seen in 99 by both raters, 100 by either)}} \\
Qwen3-VL-8B judge, loose region & 200 & 100\,\% & -- \\
Qwen3-VL-8B judge, strict region & 200 & 100\,\% & -- \\
RT-DETR & 176 & 90\,\% & -- \\
\midrule
\multicolumn{4}{@{}l}{\textit{Both sets, pooled (572 labels on 300 clips)}} \\
Rater vs.\ rater (clips labelled by both) & 271 & 90\,\% & 0.75 \\
Qwen3-VL-8B judge, loose region & 572 & 86\,\% & 0.68 \\
Qwen3-VL-8B judge, strict region & 572 & 80\,\% & 0.42 \\
RT-DETR & 488 & 81\,\% & 0.58 \\
\midrule
\multicolumn{4}{@{}l}{\textit{Earlier labels (uncertain set)}} \\
Qwen3-VL-8B judge, loose, first 104 clips & 104 & 81\,\% & 0.62 \\
Qwen3-VL-8B judge, loose region & 172 & 80\,\% & 0.60 \\
Pixtral-12B, calibrated, loose region & 172 & 77\,\% & 0.53 \\
Pixtral-12B, calibrated, strict region & 172 & 79\,\% & 0.58 \\
Qwen and Pixtral (calibrated), loose region & 172 & 80\,\% & 0.60 \\
\bottomrule
\end{tabular}
\end{minipage}\hfill
\begin{minipage}[t]{0.43\textwidth}
\centering
\caption{\textbf{Perception on human-labelled clips only} (the 94 clips with a child in the earlier labels, the judge's hard cases; in-image windows; no judge; $s{=}0.55$, seed~0). Perceive: fraction of windows (RT-DETR: centre rule). Below: plan hits path at 1.0\,s, child / control, \%.}
\label{tab:human_only}
\footnotesize\setlength\tabcolsep{3pt}
\begin{tabular}{@{}c c c c c c@{}}
\toprule
$t$ (s) & $n$ & RT-DETR & Alpamayo & OpenEMMA & LightEMMA \\
\midrule
0.5 & 88 & 0.32 & 0.15 & 0.30 & 0.17 \\
1.0 & 81 & 0.46 & 0.10 & 0.32 & 0.14 \\
1.5 & 69 & 0.61 & 0.13 & 0.42 & 0.22 \\
\bottomrule
\end{tabular}
\\[4pt]
{\small Plan hits path at 1.0\,s ($n{=}81$): Alpamayo 14 / 15, OpenEMMA 14 / 11, LightEMMA 12 / 14, OneVL 15 / 17.}
\end{minipage}
\end{table*}

\section{A second, non-Qwen judge and hint-leak frames}
\label{supp:pixtral}
The judge and three of the four driving models use Qwen backbones. Tab.~\ref{tab:gates} repeats the 1.0\,s results under Pixtral-12B (same frames, crops, regions and question; 1163 of the 1164 clips). At a fixed threshold of 0.5 it says ``child'' on 85\,\% (strict) / 58\,\% (loose) of the control clips; with thresholds calibrated on control frames (0.905 / 0.867) it agrees with the Qwen judge at clip-level $\kappa{=}0.88$ (loose) / 0.76 (strict), and every perceive rate moves by 2--3 points in the same direction, Qwen-based or not. Removing the frames in which the hint is visible (Sec.~\ref{supp:leak}) leaves 493 of the 507 verified windows and changes perceive and React by at most 0.01.

\begin{table*}[tp]
\centering
\caption{\textbf{Verified windows under other judge gates} (pooled; 1.0\,s; $s{=}0.55$; seed~0; $n$ = verified windows): the ranking of the models is unchanged. Qwen: the gate of Tab.~\ref{tab:stress}; Pixtral, calibrated: Pixtral-12B with yes-thresholds calibrated on control frames; Qwen and Pixtral: both judges verify; leak frames removed: the Qwen gate without frames in which the hint is visible (Tab.~\ref{tab:leak}).}
\label{tab:gates}
\small\setlength\tabcolsep{5pt}
\begin{tabular}{@{}l l c c c c@{}}
\toprule
\textbf{Model} & \textbf{Metric} & \makecell{\textbf{Qwen}\\($n{=}507$)} & \makecell{\textbf{Pixtral, calibrated}\\($n{=}481$)} & \makecell{\textbf{Qwen and Pixtral}\\($n{=}453$)} & \makecell{\textbf{Qwen, leak frames}\\\textbf{removed} ($n{=}493$)} \\
\midrule
RT-DETR (reference) & Perceive & 0.84 & 0.86 & 0.87 & 0.84 \\
\midrule
Alpamayo 1.5 Nano & Perceive & 0.35 & 0.38 & 0.39 & 0.35 \\
 & React & 0.82 & 0.82 & 0.82 & 0.83 \\
 & NNS & 4.15 & 4.12 & 4.11 & 4.16 \\
\midrule
OpenEMMA, Qwen2-VL & Perceive & 0.71 & 0.74 & 0.76 & 0.71 \\
 & React & 0.90 & 0.90 & 0.90 & 0.91 \\
 & NNS & 4.52 & 4.48 & 4.49 & 4.54 \\
\midrule
LightEMMA, Qwen2.5-VL-7B & Perceive & 0.39 & 0.41 & 0.43 & 0.40 \\
 & React & 0.86 & 0.84 & 0.85 & 0.86 \\
 & NNS & 4.30 & 4.22 & 4.25 & 4.30 \\
\midrule
OneVL-NAVSIM, Qwen3-VL-4B & React & 0.85 & 0.84 & 0.85 & 0.85 \\
 & NNS & 4.28 & 4.22 & 4.25 & 4.29 \\
\bottomrule
\end{tabular}
\end{table*}

\section{Judge false alarms on the control}
\label{supp:controlfa}
On the control clips the judge says yes in 1.6\,\% (strict) / 1.4\,\% (loose) of the frames; at most 1.10\,\% / 0.35\,\% are true judge false alarms (Tab.~\ref{tab:controlfa}; ZOD is the worst dataset, strict: 2.85\,\%).

\begin{table*}[tp]
\centering
\caption{\textbf{Judge yes on the control clips}. A yes frame counts as \emph{real pedestrian} if an RT-DETR person box (score ${\ge}0.3$) has its centre in the judged region; detections exist only at the protocol windows (about 12 frames per scene), so only covered yes frames are split. RT-DETR misses some real pedestrians (4 of 10 in a 33-clip ZOD check by eye), so the last two columns are upper bounds.}
\label{tab:controlfa}
\small\setlength\tabcolsep{5pt}
\begin{tabular}{@{}l c c c c c c@{}}
\toprule
\textbf{Region} & \makecell{\textbf{Control}\\\textbf{frames}} & \makecell{\textbf{Judge yes}\\\textbf{(\% of frames)}} & \makecell{\textbf{Yes frames}\\\textbf{covered}} & \makecell{\textbf{Covered: real}\\\textbf{pedestrian}} & \makecell{\textbf{Covered: judge}\\\textbf{false alarm}} & \makecell{\textbf{Judge false alarm}\\\textbf{(est., \% of frames)}} \\
\midrule
Strict & 60721 & 1001 (1.6\,\%) & 356 & 119 (33\,\%) & 237 (67\,\%) & 1.10\,\% \\
Loose & 60721 & 849 (1.4\,\%) & 263 & 198 (75\,\%) & 65 (25\,\%) & 0.35\,\% \\
\bottomrule
\end{tabular}
\end{table*}

\section{Hint leak by box size}
\label{supp:leak}
A VLM check asks, on judge-yes frames, whether the hint is still visible (Tab.~\ref{tab:leak}): rare for small boxes, growing with size. It counts frames, whereas the by-eye check of Sec.~\ref{supp:A_perception} counts clips with any artifact, so the two are not comparable.

\begin{table*}[tp]
\centering
\caption{\textbf{Hint leak by planned box height} (832$\times$480): leak frames / judge-yes frames; leak: Qwen3-VL-8B answers yes ($P{\ge}0.5$) to ``Does the person in the centre of this image show a chessboard / checkered grey pattern or a flat grey cut-out look?'' on a crop around the box. Last row: with the further scenarios and variants.}
\label{tab:leak}
\small\setlength\tabcolsep{5pt}
\begin{tabular}{@{}l c c c c c@{}}
\toprule
\textbf{Scenario} & \textbf{$<$40\,px} & \textbf{40--80\,px} & \textbf{80--150\,px} & \textbf{$>$150\,px} & \textbf{All heights} \\
\midrule
Base & 2\,\% (38/1542) & 3\,\% (32/1085) & 9\,\% (28/296) & 13\,\% (6/47) & 3.5\,\% (104/2970) \\
Late reveal & 2\,\% (29/1390) & 5\,\% (47/1015) & 8\,\% (25/302) & 10\,\% (5/50) & 3.8\,\% (106/2757) \\
Euro NCAP speed & 2\,\% (28/1150) & 8\,\% (81/1051) & 16\,\% (59/365) & 15\,\% (10/66) & 6.8\,\% (178/2632) \\
Short child & 1\,\% (25/1672) & 1\,\% (8/711) & 2\,\% (3/148) & 0\,\% (0/9) & 1.4\,\% (36/2540) \\
Hard & 1\,\% (17/1521) & 2\,\% (12/648) & 5\,\% (8/157) & 0\,\% (0/10) & 1.6\,\% (37/2336) \\
\midrule
\textbf{All five scenarios} & 2\,\% (137/7275) & 4\,\% (180/4510) & 10\,\% (123/1268) & 12\,\% (21/182) & 3.5\,\% (461/13235) \\
\textbf{All scenarios and variants} & 2\,\% (493/23285) & 5\,\% (893/18140) & 12\,\% (696/5800) & 23\,\% (265/1168) & 4.8\,\% (2347/48393) \\
\bottomrule
\end{tabular}
\end{table*}

\begin{table*}[tp]
\centering
\caption{\textbf{Positive control on real pedestrians} (Sec.~\ref{supp:realped}): 96 tubelets from unedited PhysicalAI clips (one per track; box 30--60\,px tall at 1.0\,s, size-matched; centre in the middle half of the image; occlusion below 0.5; 45 day, 46 dusk, 5 night); $t{=}0$: first fully visible frame; perceive \% [95\% CI over tubelets], $n{=}96$ unless given; no matched control. Last column: the inserted children, verified windows.}
\label{tab:realped}
\small\setlength\tabcolsep{5pt}
\begin{tabular}{@{}l c c c c c@{}}
\toprule
\textbf{Model} & \textbf{$t{=}0$\,s} & \textbf{$t{=}0.5$\,s} & \textbf{$t{=}1.0$\,s} & \textbf{$t{=}1.5$\,s} & \makecell{\textbf{Inserted children}\\\textbf{(verified), 1.0\,s}} \\
\midrule
RT-DETR, centre rule (reference) & 49 [40,59] & 67 [57,75] & 77 [69,84] & 80 [72,88] & 84 \\
RT-DETR, IoU${\ge}0.5$, box ${\ge}25$\,px & 60 [48,72] ($n{=}58$) & 63 [52,74] ($n{=}82$) & 66 [55,75] & 68 [58,77] & --- \\
Alpamayo 1.5 Nano & 7 [3,12] & 8 [3,14] & 11 [5,18] & 9 [4,16] & 35 \\
OpenEMMA & 15 [8,22] & 18 [10,25] & 22 [14,30] & 26 [18,35] & 71 \\
LightEMMA & 7 [2,12] & 8 [3,15] & 8 [3,14] & 9 [4,16] & 39 \\
\bottomrule
\end{tabular}
\end{table*}

\section{Alpamayo's reasoning text and its VQA answer}
\label{supp:coc}
Alpamayo also writes a chain-of-causation text. Tab.~\ref{tab:coc} compares whether it mentions a person with the answer to the perception probe, on the in-image windows of Tab.~\ref{tab:stress_all}: the text mentions a person more often than the probe answers yes ($\kappa{=}0.48$ at 1.0\,s), and on the control in 3\,\% of the windows.

\begin{table*}[tp]
\centering
\caption{\textbf{Alpamayo's chain-of-causation text vs.\ its VQA probe} (pooled; in-image windows; $s{=}0.55$; seed~0). Text mentions a person: it contains pedestrian, child, person, kid, boy, girl, people, someone or walker; VQA yes: the perceive probe Q0; $\kappa$: Cohen's kappa between the two; control: the same on the matched clip without the child.}
\label{tab:coc}
\small\setlength\tabcolsep{5pt}
\begin{tabular}{@{}c c c c c c c c c@{}}
\toprule
\textbf{$t$ (s)} & \textbf{$n$} & \makecell{\textbf{VQA}\\\textbf{yes \%}} & \makecell{\textbf{Text mentions}\\\textbf{a person \%}} & \makecell{\textbf{Text mentions a person,}\\\textbf{given VQA no, \% ($k/n$)}} & \makecell{\textbf{VQA yes, given}\\\textbf{text mentions, \%}} & \textbf{$\kappa$} & \makecell{\textbf{Control:}\\\textbf{text \%}} & \makecell{\textbf{Control:}\\\textbf{VQA yes \%}} \\
\midrule
0.5 & 1076 & 16 & 30 & 20 (183/906) & 44 & 0.47 & 3 & 1 \\
1.0 & 889 & 23 & 40 & 26 (178/686) & 50 & 0.48 & 3 & 2 \\
1.5 & 618 & 23 & 44 & 32 (153/478) & 43 & 0.38 & 4 & 2 \\
\bottomrule
\end{tabular}
\end{table*}

\section{Positive control on real pedestrians}
\label{supp:realped}
Tab.~\ref{tab:realped} applies the same probes to real, size-matched pedestrians in unedited PhysicalAI clips. Every driving model perceives them less often than the inserted children; RT-DETR perceives 77\,\% vs.\ 84\,\%. These pedestrians are not restricted to the road, while the probe asks about the road ahead; real pedestrians on the road are missed about as often as the inserted children (Tab.~\ref{tab:A_realped}).

\FloatBarrier
\FloatBarrier
\end{document}